\documentclass[10pt,twocolumn,letterpaper]{article}
\usepackage[pagenumbers]{cvpr}
\usepackage[T1]{fontenc} 

\DeclareRobustCommand{\TC}{\ensuremath{\mathcal{TC}}}
\DeclareRobustCommand{\TP}{\ensuremath{\mathcal{TP}}}
\DeclareRobustCommand{\TChead}{\ensuremath{\boldsymbol{\mathcal{TC}}}}
\DeclareRobustCommand{\TPhead}{\ensuremath{\boldsymbol{\mathcal{TP}}}}

\usepackage{array}
\usepackage{booktabs}
\usepackage{multirow}
\usepackage{colortbl}
\usepackage{pifont}
\usepackage{bbding}
\definecolor{tickgreen}{rgb}{0.0,0.65,0.31}
\definecolor{crossred}{rgb}{0.91,0.59,0.48}
\definecolor{bandgray}{HTML}{F2F2F2}
\definecolor{oursbg}{HTML}{E8F1FA}
\definecolor{benchrowbase}{cmyk}{0.62,0.57,0.23,0}
\colorlet{benchrowbg}{benchrowbase!20}
\definecolor{overallbg}{HTML}{F4F7FB}
\definecolor{settingrowbg}{HTML}{DDEEF7}
\definecolor{mainoverallbg}{HTML}{E8F1FF}
\definecolor{subtle}{HTML}{6B6B6B}
\newcommand{\benchyes}{\textcolor{tickgreen}{\Checkmark}}
\newcommand{\benchno}{\textcolor{crossred}{\XSolidBrush}}
\newcommand{\benchpart}{\textcolor{subtle}{$\circ$}}
\newcommand{\best}[1]{\textbf{#1}}
\newcommand{\second}[1]{\underline{#1}}

\newcommand{\blockrow}[2]{\multicolumn{#1}{l}{\cellcolor{bandgray}\textbf{#2}}\\}
\newcommand{\settingrow}[2]{\multicolumn{#1}{l}{\cellcolor{settingrowbg}\textcolor{black}{\textbf{#2}}}\\}
\newcommand{\hd}[1]{\begin{tabular}[b]{@{}c@{}}#1\end{tabular}}
\newcommand{\hdc}[1]{\hd{\raisebox{0.5\baselineskip}[0pt][0pt]{#1}}}
\newcolumntype{C}[1]{>{\centering\arraybackslash}p{#1}}
\newcommand{\mlogo}[2]{\makebox[1.15em][l]{\raisebox{-0.05em}{\includegraphics[height=0.9em]{figures/logos/#1}}}#2}

\definecolor{deltaup}{HTML}{C0392B}
\definecolor{deltadown}{HTML}{1E8449}
\newcommand{\dup}[1]{{\tiny\textcolor{deltaup}{$\uparrow$#1}}}
\newcommand{\ddn}[1]{{\tiny\textcolor{deltadown}{$\downarrow$#1}}}
\newcommand{\dsame}{{\tiny\textcolor{subtle}{$\pm$0.0}}}
\newcommand{\dcell}[2]{\mbox{#1\hspace{0.12em}#2}}

\newsavebox{\promptbodybox}
\newenvironment{promptbox}[1]{%
  \par\addvspace{0.8ex}\begingroup
  \setbox\promptbodybox=\vbox\bgroup\hsize=\linewidth
  \normalsize\raggedright
  \interlinepenalty=0\clubpenalty=10000\widowpenalty=10000
  \begin{list}{}{\setlength{\leftmargin}{0.7em}\setlength{\rightmargin}{0.7em}%
    \setlength{\topsep}{0.5ex}\setlength{\parsep}{0.6ex}\setlength{\partopsep}{0pt}%
    \setlength{\listparindent}{0pt}}%
  \item\relax\noindent{\setlength{\fboxsep}{4pt}%
    \colorbox{oursbg}{\parbox{\dimexpr\linewidth-8pt\relax}{\bfseries #1}}}%
  \par\nobreak\smallskip}%
  {\par\nobreak\noindent{\color{subtle}\rule{\linewidth}{0.35pt}}%
   \end{list}\egroup
   \ifdim\dimexpr\ht\promptbodybox+\dp\promptbodybox\relax<0.18\textheight
     \box\promptbodybox
   \else
     \unvbox\promptbodybox
   \fi
   \endgroup\addvspace{0.8ex}}

\newcommand{\suc}[1]{\textbf{#1}}

\definecolor{caseink}{HTML}{26292B}   
\definecolor{casecap}{HTML}{667278}   
\definecolor{casefaint}{HTML}{C7CFD3} 
\definecolor{thinkc}{HTML}{3F6E80}    
\definecolor{actc}{HTML}{B3573C}      
\definecolor{scorec}{HTML}{3F7D69}    

\definecolor{dimstrategic}{HTML}{F29B83}\definecolor{bandstrategic}{HTML}{FCEBE6}
\definecolor{dimpuzzle}{HTML}{78A9BB}\definecolor{bandpuzzle}{HTML}{E4EEF2}
\definecolor{dimcompositional}{HTML}{DFCA91}\definecolor{bandcompositional}{HTML}{F9F4E9}
\definecolor{dimsensorimotor}{HTML}{9DCDBD}\definecolor{bandsensorimotor}{HTML}{EBF5F2}
\newcommand{\setcasedim}[1]{\colorlet{casedim}{dim#1}\colorlet{caseband}{band#1}}
\setcasedim{puzzle}

\newlength{\cardwidth}
\newlength{\boxwidth}
\newlength{\quoteh}
\newlength{\cardh}
\newcommand{\setcasegeom}[1]{\setlength{\cardh}{#1\cardwidth}%
  \addtolength{\cardh}{97pt}}       
\setcasegeom{0.5625}

\newsavebox{\cardsb}
\newenvironment{card}%
  {\begin{lrbox}{\cardsb}\begin{minipage}[t][\cardh][s]{\cardwidth}%
   \raggedright\color{caseink}}%
  {\end{minipage}\end{lrbox}%
   {\setlength{\fboxsep}{3pt}\setlength{\fboxrule}{0.5pt}%
    \fcolorbox{casedim}{white}{\usebox{\cardsb}}}}
\newenvironment{caserow}%
  {\begin{tabular}{@{}*{3}{p{\boxwidth}@{\hspace{0.55em}}}p{\boxwidth}@{}}}%
  {\end{tabular}}

\newcommand{\dotrule}{\par\vspace{0.7ex}\noindent
  {\color{casefaint}%
   \leaders\hbox{\kern0.55pt\rule[0.35ex]{0.4pt}{0.4pt}\kern0.55pt}\hfill\null}
  \par\vspace{0.5ex}}

\newcommand{\fieldlabel}[2]{{\bfseries\color{#1}#2}\hspace{0.4em}}
\newcommand{\cardhead}[1]{\noindent{\setlength{\fboxsep}{1.6pt}%
  \colorbox{caseband}{\makebox[\dimexpr\cardwidth-3.2pt\relax][l]%
    {\fontsize{5.6}{6.6}\selectfont\color{caseink}\bfseries #1}}}\par\vspace{0.6ex}}
\newcommand{\cardframe}[1]{\includegraphics[width=\cardwidth]{#1}\par\vspace{0.4ex}}
\newcommand{\quotebox}[1]{\parbox[t][\quoteh][t]{\cardwidth}%
  {\fontsize{5.6}{6.6}\selectfont\fieldlabel{thinkc}{think}``#1''\par}}
\newcommand{\actbox}[1]{{\fontsize{5.6}{6.6}\selectfont\dotrule
   \fieldlabel{actc}{action}%
   {\bfseries\color{caseink}#1}\par}}
\newcommand{\stateline}[1]{\vfill\vspace{0.5ex}{\fontsize{5.6}{6.6}\selectfont%
  \fieldlabel{scorec}{score}#1\par}}

\newcommand{\casetitle}[1]{\par\makebox[\textwidth][l]{\bfseries\color{caseink}#1}%
  \par\vspace{0.4ex}}
\newcommand{\caseline}[1]{\makebox[\textwidth][l]{\scriptsize\color{casecap}#1}%
  \par\vspace{0.4ex}%
  {\color{casedim}\hrule height 0.6pt}\par\vspace{1.2ex}}

\usepackage{float,multicol}
\definecolor{cvprblue}{rgb}{0.21,0.49,0.74}
\usepackage[pagebackref,breaklinks,colorlinks,allcolors=cvprblue,hypertexnames=false]{hyperref}
\DeclareRobustCommand{\appref}[1]{\hyperref[#1]{Appendix~\ref*{#1}}}
\def\confName{CVPR}
\def\confYear{2027}
\title{GameStation: Benchmarking Multimodal Agents on \\Long-Horizon Modern Games}
\author{
Xiaoran Shang$^{1,5\dagger}$,
Zhenyu Wu$^{2,3\dagger}$,
Zonglin Li$^{3}$,
Tianyao Cai$^{4}$\\[2pt]
Qizhi Pei$^{3}$,
Jinjie Gu$^{3}$,
Feng Zhao$^{1*}$,
Lijun Wu$^{3,5*}$\\[6pt]
{\small $^{1}$University of Science and Technology of China}\\
{\small $^{2}$Shanghai Jiao Tong University \quad $^{3}$Ant Group}\\
{\small $^{4}$Wuhan University \quad $^{5}$Shanghai Artificial Intelligence Laboratory}\\[4pt]
{\ttfamily\small xiaoranshang@mail.ustc.edu.cn}
}
\renewcommand{\topfraction}{0.88}
\renewcommand{\dbltopfraction}{0.88}
\renewcommand{\textfraction}{0.10}
\renewcommand{\floatpagefraction}{0.75}
\renewcommand{\dblfloatpagefraction}{0.75}
\renewenvironment{promptbox}[1]{%
  \par\addvspace{0.8ex}\begingroup
  \fontsize{9.5}{11}\selectfont\raggedright
  \interlinepenalty=0\clubpenalty=10000\widowpenalty=10000
  \begin{list}{}{\setlength{\leftmargin}{0.7em}\setlength{\rightmargin}{0.7em}%
    \setlength{\topsep}{0.5ex}\setlength{\parsep}{0.6ex}\setlength{\partopsep}{0pt}%
    \setlength{\listparindent}{0pt}}%
  \item\relax\noindent{\setlength{\fboxsep}{4pt}%
    \colorbox{oursbg}{\parbox{\dimexpr\linewidth-8pt\relax}{\bfseries #1}}}%
  \par\nobreak\smallskip
}{%
  \par\nobreak\noindent{\color{subtle}\rule{\linewidth}{0.35pt}}%
  \end{list}\endgroup\addvspace{0.8ex}
}
\renewenvironment{abstract}{%
  \centerline{\large\bfseries Abstract}%
  \vspace*{12pt}\noindent
  \fontsize{10}{13}\selectfont\itshape\ignorespaces
}{\par}
\begin{document}
\maketitle

\begingroup
\renewcommand{\thefootnote}{\fnsymbol{footnote}}
\footnotetext[2]{Equal contribution.}
\footnotetext[1]{Corresponding authors.}
\endgroup
\begin{abstract}
Advancements in multimodal large language models (MLLMs) have sparked growing interest in their ability to perform long-horizon agentic tasks, with an increasing demand for rigorous evaluation of frontier agents over extended interactions. In this context, video games continue to serve as evaluation platforms due to their inherently diverse challenges, dynamic environments, and measurable outcomes.
However, existing game benchmarks often rely on symbolic observations, constrain interaction to fixed agent loops, or focus on short episodes, limiting their coverage of sustained multimodal decision-making and compatibility with modern agent harnesses.
To bridge this gap, we introduce \textbf{GameStation}, a benchmark for fine-grained evaluation of multimodal agents on long-horizon tasks in modern video games. It comprises 130 tasks across nine games covering puzzle and spatial reasoning, strategic planning, compositional execution, and sensorimotor control, with task templates supporting further expansion.
Furthermore, we introduce \textbf{GameStationHarness} (GSH), an extensible harness designed to support reliable agent execution on game tasks spanning hundreds or thousands of interaction rounds.
Evaluations of frontier proprietary and open-source MLLMs and GUI-native models show that even the strongest models struggle to complete these tasks, while overall assessment scores vary by more than 40 points across models. 
Further experiments demonstrate the effectiveness of GSH compared with existing game harness, as well as provide insights into how harness design affects task performance and decision cost across models.


\end{abstract}

\section{Introduction}
\label{sec:intro}

Advances in multimodal large language models (MLLMs)  \cite{lin2026mmfinereasonclosingmultimodalreasoning, wan2026hyperion, cai2025opendataarena, zhu2025internvl3exploringadvancedtraining, bai2025qwen3vltechnicalreport} and agent harnesses \cite{lin2026agenticharnessengineeringobservabilitydriven, tan2026metarsirsi2metarecursive, li2026tracing} have enabled sustained agentic task execution in software engineering \cite{deng2025swebenchproaiagents, jimenez2024swebenchlanguagemodelsresolve} and terminal environments \cite{merrill2026terminalbenchbenchmarkingagentshard}. However, when it comes to extending agents to tasks requiring spatial and temporal reasoning from visual observations, such as navigation and object manipulation, their capabilities remain insufficiently validated \cite{zhang2025scalingbeyondadvancingspatial, huang2026spatialbenchmarksspatialreasoning}. Systematic evaluation of MLLM agents is hindered by the lack of sandboxed environments that capture the demands of dynamic visual interaction \cite{yang2025embodiedbenchcomprehensivebenchmarkingmultimodal, cheng2025embodiedevalevaluatemultimodalllms}.
To this end, modern video games provide a natural testbed with diverse genres, mechanics, and long-term objectives\cite{paglieri2025balrog}. Adapting these games into agent environments enables comprehensive assessment of visual reasoning, strategic planning, and adaptive control over extended interactions \cite{ashok2026gameboyworldstestbedselfimprovementembodied}.
\begin{figure*}[t]
    \centering
    \captionsetup{skip=4pt}
    \includegraphics[
        width=\textwidth,
        trim=126.333bp 137.000bp 200.333bp 20.000bp,
        clip
    ]{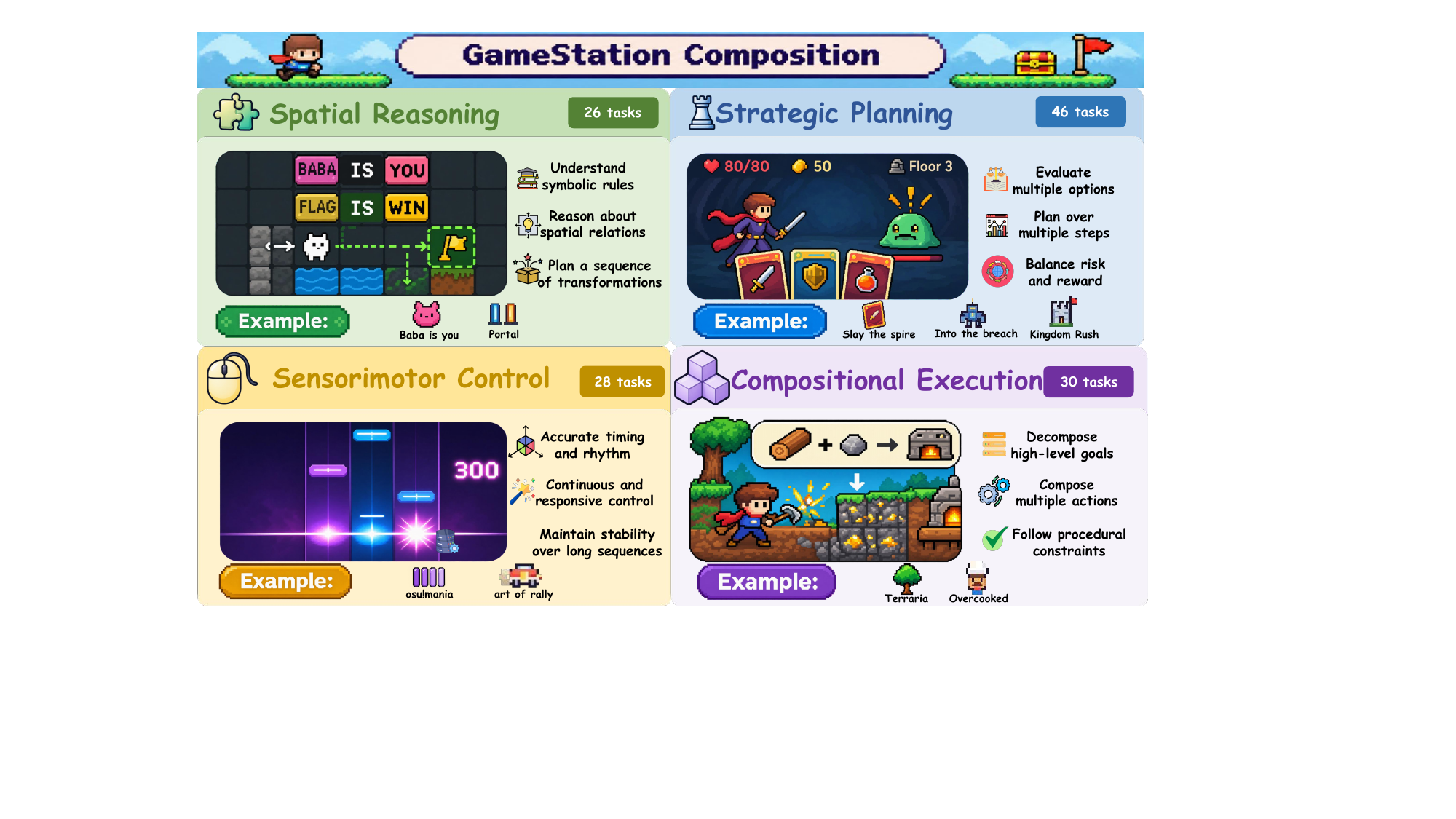}
    \caption{\textbf{Composition of GameStation.} The benchmark comprises nine games and 130 tasks across four capability dimensions.}
    \label{fig:intro}
\end{figure*}



Prior work has developed game benchmarks ranging from simplified game environments~\cite{paglieri2025balrog, wang2025lvlmplayground, zheng2025vmage, hu2025gamearena} to complete games across diverse genres and platforms~\cite{hu2025lmgamebench, zhang2025videogamebench, ahn2025flashadventure, park2026orak}. Alongside this expansion, interaction protocols have broadened beyond textual observations and commands to support visual observations with MCP tool calls~\cite{park2026orak} or direct keyboard--mouse control~\cite{zhang2025videogamebench, ouyang2026gameworld}, enabling evaluation of both generalist and computer-use agents~\cite{ouyang2026gameworld, zhang2026gameverse}.
Despite this broader coverage of games and interaction protocols, existing game benchmarks still have three limitations in evaluating agents on long-horizon visual tasks:
i) existing benchmarks offer limited coverage of long-horizon tasks spanning thousands of interaction rounds \cite{park2026orak, paglieri2025balrog} and lack environments that reliably support such extended execution \cite{li2026longhorizonterminalbenchtestinglimitsagents}; 
ii) task evaluation remains largely outcome-oriented, with limited fine-grained scoring to distinguish agent capabilities \cite{zheng2026surveyprocessrewardmodels};
iii) predefined agent loops constrain observation and memory management \cite{yao2023reactsynergizingreasoningacting}, limiting agents' ability to acquire and retain knowledge of the environment throughout interaction \cite{wang2023jarvis1openworldmultitaskagents}.

To bridge this gap, we introduce \textbf{GameStation}, a benchmark for fine-grained evaluation of multimodal agents on long-horizon tasks in modern video games. GameStation integrates nine modern PC games into a containerized sandbox environment, comprising 130 tasks covering puzzle and spatial reasoning, strategic planning, compositional execution, and sensorimotor control. 
Specifically, each task typically requires hundreds or even thousands of interactions to complete, with varying emphasis across domains on complex visual reasoning, long-term strategic planning, task decomposition and sequencing, and spatiotemporal coordination.
To better distinguish model performance on such long-horizon visual tasks, GameStation is equipped with fine-grained evaluators that complement outcome-oriented scoring. These evaluators measure task progress through predefined milestones or adapted native scoring rules, with greater weight assigned to achievements that contribute more to the task objective. For example, crafting a gold sword in \textit{Terraria} involves milestones for gathering resources, smelting ore, and forging the weapon, while defeating a boss in \textit{Slay the Spire} yields a higher score than clearing a single non-boss floor.

Furthermore, we introduce \textbf{GameStationHarness} (GSH), an extensible game harness supporting active perception and adaptive memory management. 
Unlike conventional game agent loops that acquire observations at fixed time intervals, GSH allows agents to actively adjust observation timing and frequency in response to real-time game feedback.
Also, through GSH, agents can flexibly manage context and memory by deciding what information to retain and when to retrieve it, keeping relevant knowledge available throughout long-term interactions.

We evaluate 12 general-purpose and GUI-specialized models under Naive Agent Loop (NAL) and GSH. The results highlight the substantial challenges of long-horizon interaction in modern games: even the strongest model--harness configuration achieves only 53.7\% mean task completion and 57.4\% task progress score, while most models remain below 20\% task completion. GSH improves gameplay performance for most models, although gains vary considerably across models and capability dimensions. Compared with a visual harness baseline, GSH achieves up to $8.0\times$ higher efficiency. Our contributions are as follows:

\begin{itemize}
    \item We introduce \textbf{GameStation}, a benchmark comprising 130 long-horizon tasks across nine modern PC games and four capability dimensions. We design a task construction pipeline that scales the benchmark by varying game settings, automatically initializing the corresponding environments, and reusing scoring rules. Evaluation of 12 models reveals limited and uneven capabilities in long-horizon gameplay.
    \item We design \textbf{fine-grained evaluators} that assess both task completion and partial progress. Task-specific milestones and adapted native scoring rules provide automatically verified progress scores, distinguishing episodes that share the same final outcome.
    \item We develop \textbf{GameStationHarness}, an extensible harness supporting active perception and adaptive memory management. GSH enables agents to control the timing and frequency of observations to capture critical visual information as the environment evolves, while adapting memory updates and context handoffs to their reasoning needs.
    Comparative evaluations against VISTA~\cite{han2026vista} demonstrate its higher performance and efficiency across all four capability dimensions.
    
\end{itemize}

\section{Related Work}
\label{sec:related}

\noindent\textbf{Game-based agent evaluation.}
Game benchmarks examine interactive reasoning and adaptation~\cite{paglieri2025balrog,zheng2025vmage,arc2026arcagi3}, with broader settings extending to full-game objectives and complete story arcs~\cite{zhang2025videogamebench,ahn2025flashadventure}. Progress measurement ranges from VLM-based estimation~\cite{zhang2026gameverse} to success and progress scores verified against internal game states~\cite{ouyang2026gameworld}. Perception and memory scaffolds~\cite{hu2025lmgamebench} and modular tool interfaces~\cite{park2026orak} further support different agent configurations. Despite these developments, coverage of tasks spanning thousands of interaction rounds remains limited, particularly in conjunction with fine-grained progress evaluation. GameStation addresses this need through long-horizon tasks in modern PC games, with fine-grained progress evaluation as a complement to outcome-oriented evaluators.

\begin{table}[t]
\centering
\caption{\textbf{Comparison with GUI-agent and game benchmarks.}
\benchyes/\benchpart/\benchno{} denote full/partial/no support.
Task counts exclude seed repetitions and intermediate milestones.}
\label{tab:benchmark-comparison}
\footnotesize
\setlength{\tabcolsep}{3.3pt}
\renewcommand{\arraystretch}{1.05}
\resizebox{\columnwidth}{!}{%
\begin{tabular}{@{}lrr*{6}{c}@{}}
\toprule
\raisebox{0.5\baselineskip}{\textbf{Benchmark}} & \textbf{\hd{Apps/\\Games}} & \textbf{\hd{Task\\count}} &
\textbf{\hd{Dynamic\\world}} & \textbf{\hd{Native\\difficulty}} & \textbf{\hd{Fine-grained\\verifier}} &
\textbf{\hd{Scalable\\tasks}} & \textbf{\hd{Harness\\support}} & \textbf{\hd{Long\\horizon}} \\
\midrule
\settingrow{9}{GUI-agent benchmarks}
OSWorld~\cite{xie2024osworld} & 9 & 369 & \benchno & \benchno & \benchno & \benchno & \benchno & \benchno \\
AndroidWorld~\cite{rawles2024androidworld} & 20 & 116 & \benchno & \benchno & \benchno & \benchpart & \benchno & \benchno \\
\midrule
\settingrow{9}{Game benchmarks}
BALROG~\cite{paglieri2025balrog} & 6 & 58 & \benchno & \benchyes & \benchno & \benchno & \benchno & \benchno \\
lmgame-Bench~\cite{hu2025lmgamebench} & 6 & 6 & \benchpart & \benchno & \benchno & \benchpart & \benchno & \benchno \\
VideoGameBench~\cite{zhang2025videogamebench} & 23 & 23 & \benchyes & \benchno & \benchno & \benchpart & \benchno & \benchno \\
FlashAdventure~\cite{ahn2025flashadventure} & 34 & 34 & \benchno & \benchno & \benchno & \benchno & \benchno & \benchno \\
Orak~\cite{park2026orak} & 12 & 22 & \benchyes & \benchyes & \benchno & \benchpart & \benchno & \benchno \\
GameWorld~\cite{ouyang2026gameworld} & 34 & 170 & \benchyes & \benchyes & \benchpart & \benchpart & \benchno & \benchno \\
\midrule
\rowcolor{mainoverallbg}
\textbf{Ours} & \textbf{9} & \textbf{130} & \benchyes & \benchyes & \benchyes & \benchyes & \benchyes & \benchyes \\
\bottomrule
\end{tabular}%
}
\end{table}

\begin{figure*}[t]
\centering
\captionsetup{skip=4pt}
\includegraphics[width=\textwidth,trim=10.000bp 10.000bp 10bp 2bp,clip]{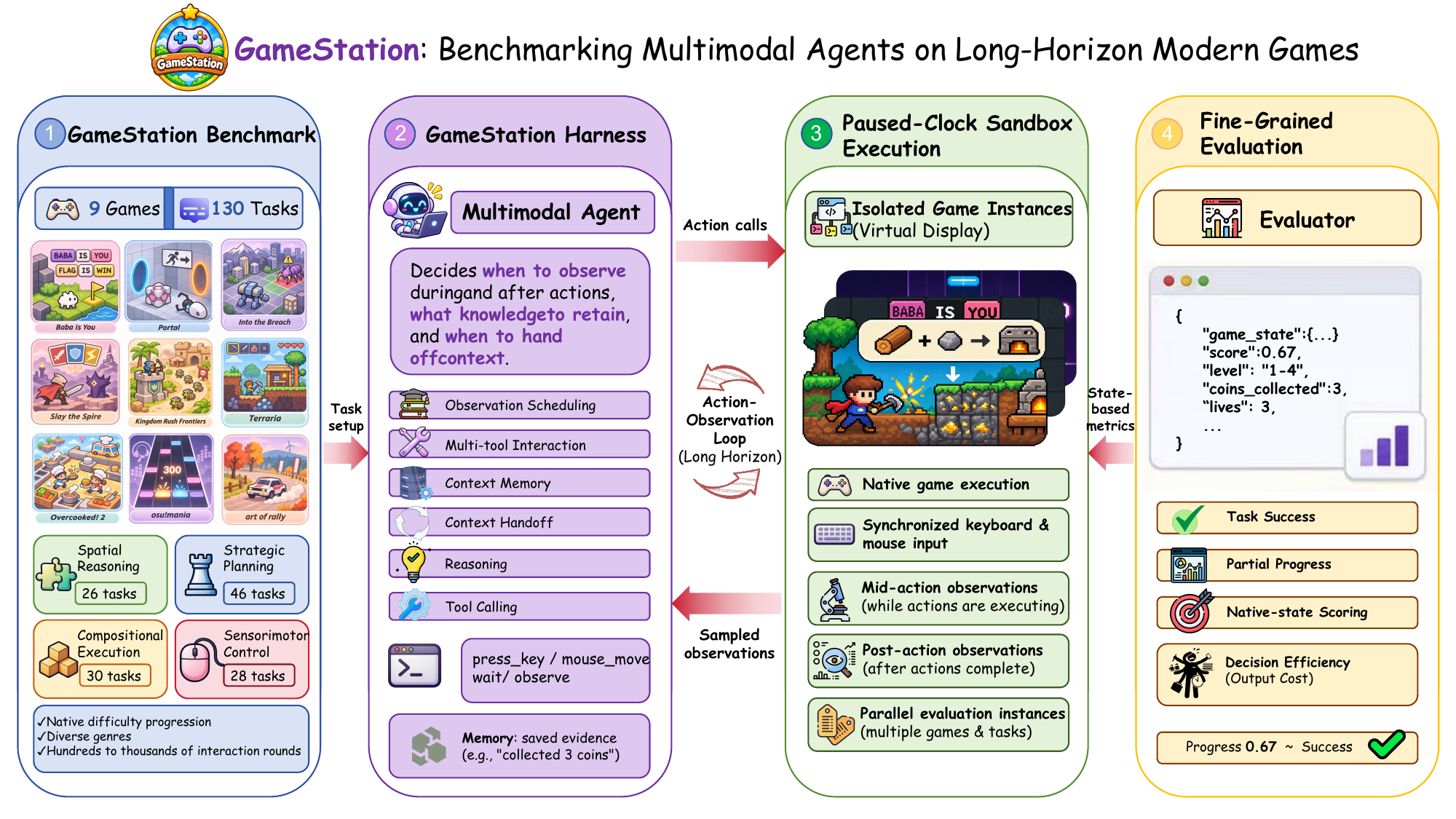}
\caption{\textbf{Overview of GameStation:} The benchmark covers 130 long-horizon tasks across nine games and four capability dimensions. GSH supports flexible observation timing, memory updates, and context handoffs. Isolated game instances enable parallel execution under a paused clock, while evaluators measure task completion and partial progress from native states and record decision output costs.}
\label{fig:game-coverage}
\end{figure*}

\noindent\textbf{Generalist game agents.}
Generalist game agents pursue broad gameplay capabilities through both policy learning~\cite{baker2022vpt,wang2025gametars,sima2024scaling} and inference-time reasoning supported by planning and memory~\cite{cradle,agashe2024agents,wang2023voyager}. The former learns control policies from gameplay data, extending from keyboard--mouse action prediction to instruction following across virtual worlds and sustained mission execution~\cite{baker2022vpt,sima2025sima2,tan2025lumine}. The latter builds on pretrained models and organizes gameplay through task decomposition, reusable skills, and accumulated experience~\cite{cradle,agashe2024agents,wang2023voyager}.  As game agents adopt increasingly diverse architectures and interaction interfaces, evaluating them under consistent conditions becomes essential. GameStation provides a unified environment for running and evaluating different agents across modern PC games.

\noindent\textbf{Agent harnesses and memory.}
Agent harnesses support sustained task execution through reusable skills and experience-guided planning~\cite{cradle,agashe2024agents,wang2023voyager}. Multimodal and task-state memories preserve knowledge for later decisions~\cite{wang2023jarvis1openworldmultitaskagents,liu2026atmem}, while visual memory supports on-demand retrieval of historical observations~\cite{han2026vista}. Yet access to these mechanisms does not guarantee effective use: studies of GUI--MCP interaction report limited tool adoption and varying benefits across models~\cite{jia2025osworldmcp,fan2026screenshotsortools}. Beyond providing tools and memory, agents also need flexibility in when and how to use them. GameStationHarness addresses the rigidity of predefined observation and memory-management schedules, allowing agents to acquire and retain information according to evolving task demands.

\section{GameStation Benchmark}
\label{sec:benchmark}
GameStation combines long-horizon tasks, scalable task construction, and fine-grained evaluation across nine modern games. Tasks span diverse gameplay conditions and native difficulty levels, with scoring rules that assess both completion and partial progress. Table~\ref{tab:benchmark-comparison} compares these features with existing GUI-agent and game benchmarks.

\subsection{Task Formulation}
\label{sec:design}

A task is $x=(g,s_0,B)$, specifying the game, initial state, and action-call budget. Agents observe screenshots and issue keyboard--mouse calls without access to internal game state. Each call $a_t$ can contain simultaneous inputs or timed sequences of multiple actions (\appref{sec:appendix-tools}). It consumes one unit of $B$, while execution time $\Delta(a_t)$ counts toward the game-time budget. The game advances only during execution and remains paused during model inference, allowing agents to choose how much to execute before receiving feedback without inference latency affecting game time.

\begin{figure*}[t]
\centering
\includegraphics[width=\linewidth]{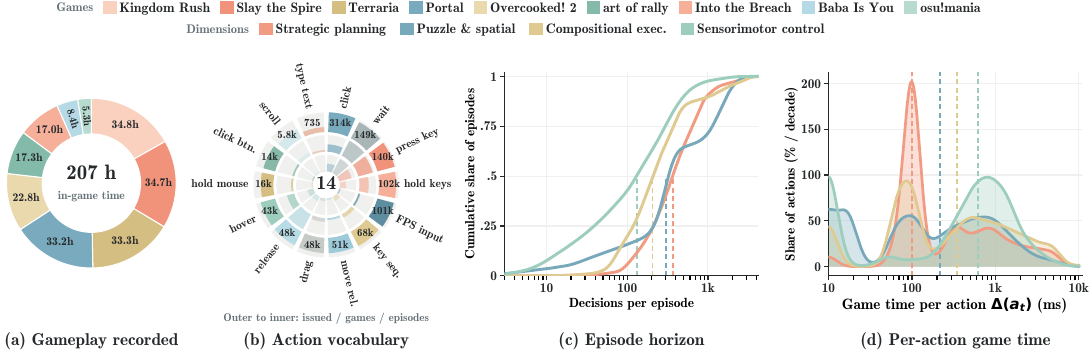}
\caption{\textbf{GameStation interaction statistics.}
  \textbf{(a)} Recorded in-game time by game.
  \textbf{(b)} 14 input primitives, with independently normalized bands showing issued counts (log scale), the number of games supporting each primitive, and episode share, from outer to inner.
  \textbf{(c)} Cumulative distributions of decisions per episode.
  \textbf{(d)} Distributions of game time per action $\Delta(a_t)$.
  Panels (c,d) group interactions by capability dimension and use logarithmic horizontal axes; dashed lines indicate medians.}
\label{fig:bench-stats}
\end{figure*}

\subsection{Task Construction Pipeline}
\label{sec:task_construction}
We design an automated pipeline that generates tasks, configures their initial environments, and specifies the scoring rules. Drawing on online gameplay tutorials and guides, we identify the settings that define task variants and organize them into game-specific configuration schemas. These schemas guide task variation across diverse objectives, initial conditions and native difficulty levels. For example, \emph{art of rally} tasks span different countries, weather conditions, and times of day, while \emph{Slay the Spire} tasks vary in character, seed, and difficulty. Across these task variants, each game reuses a common set of scoring rules and the same evaluator implementation. For the open-world game \emph{Terraria}, task construction additionally requires defining explicit objectives and their scoring milestones. We use separate agents to extract candidate objectives from the Terraria Wiki, construct initial environments, and specify scoring milestones. A verification agent filters the candidates, and human curators select the long-horizon tasks included in the benchmark. \appref{sec:appendix-tasks} provides the task catalogue, construction details, configurations, and execution budgets.

Table~\ref{tab:task-overview} summarizes the task families and their per-attempt budgets. Action calls, game time, and wall-clock time are limited separately. Game time advances only during execution, while wall-clock time also includes model inference. Baba Is You and Slay the Spire have no game-time cap, but their action and wall-clock limits still apply.

\begin{table*}[t]
\centering
\caption{\textbf{Task families and per-attempt evaluation budgets.} Ranges cover the task-specific limits within each game, not observed episode lengths. Actions count game-action calls; game time excludes model inference, whereas wall-clock time includes inference and execution. None indicates no game-time cap. All three limits are matched across NAL and GSH. \appref{sec:appendix-tasks} lists the 130 task configurations.}
\label{tab:task-overview}
\small
\setlength{\tabcolsep}{4pt}
\renewcommand{\arraystretch}{1.13}
\begin{tabular*}{\textwidth}{@{\extracolsep{\fill}}>{\raggedright\arraybackslash}p{2.35cm}r>{\raggedright\arraybackslash}p{5.5cm}rrr@{}}
\toprule
\textbf{Game} & \textbf{Tasks} & \textbf{Task family} & \textbf{Actions} & \textbf{Game (s)} & \textbf{Wall (h)} \\
\midrule
Baba Is You & 12 & Complete native rule-based puzzle levels. & 300 & None & 72 \\
\addlinespace[3pt]
Portal & 14 & Solve chambers using portals, switches, and momentum. & 1{,}400--2{,}000 & 600--1{,}875 & 48 \\
\addlinespace[3pt]
Slay the Spire & 12 & Defeat the Act~I boss under character, seed, and Ascension settings. & 5{,}000 & None & 30 \\
\addlinespace[3pt]
Into the Breach & 18 & Complete missions and their native objectives. & 800 & 1{,}200 & 48 \\
\addlinespace[3pt]
Kingdom Rush Frontiers & 16 & Defend native stages across difficulty settings. & 3{,}000 & 1{,}800--2{,}400 & 48 \\
\addlinespace[3pt]
Terraria & 12 & Complete specified crafting, construction, exploration, and combat objectives. & 3{,}000 & 360--1{,}800 & 168 \\
\addlinespace[3pt]
Overcooked!~2 & 18 & Play campaign kitchens with one player controlling two chefs. & 2{,}400 & 200--300 & 24 \\
\addlinespace[3pt]
osu!mania & 12 & Complete native charts across selected note-density bands. & 5{,}000 & 95--238 & 168 \\
\addlinespace[3pt]
art of rally & 16 & Finish stages under specified driving conditions. & 1{,}000--1{,}920 & 240--480 & 168 \\
\bottomrule
\end{tabular*}
\end{table*}

\subsection{Benchmark Characteristics}
\label{sec:games}

GameStation comprises 130 tasks across nine games (Fig.~\ref{fig:intro}), covering diverse genres, native difficulty levels, and gameplay mechanics. We categorize the games into four capability dimensions based on their cognitive and control demands:
\textbf{(1)~\emph{Puzzle \& spatial reasoning}} centers on inferring rules and spatial relationships to plan actions. In \emph{Portal}, agents must reason about portal placement and momentum to determine how to reach a target;
\textbf{(2)~\emph{Strategic planning}} demands resource allocation and anticipation of delayed consequences. Decisions about deck-building and routes in \emph{Slay the Spire} require balancing immediate rewards against the demands of future encounters;
\textbf{(3)~\emph{Compositional execution}} concerns decomposing objectives and coordinating subtasks with dependencies. Producing equipment in \emph{Terraria} requires tracking materials and completed stages to organize gathering, smelting, and crafting into a coherent sequence; and
\textbf{(4)~\emph{Sensorimotor control}} requires precise timing and continuous adjustment of actions from visual feedback. Driving through successive turns in \emph{art of rally} demands coordinated steering, braking, and acceleration as road geometry and vehicle motion change.


These demands give rise to distinct interaction patterns across games (Fig.~\ref{fig:bench-stats}). \emph{Portal} episodes contain a median of 1{,}298 decisions, while \emph{osu!mania} requires precisely timed inputs over shorter decision sequences. Across games, action durations range from 67\,ms at the 10th percentile to 5\,s at the 99th percentile, covering both brief inputs and sustained control.  Despite these differences, sustained interaction remains a common demand, with episodes containing a median of 298 decisions and a maximum of 3{,}541. Collectively, the evaluations comprise 207 hours of in-game time and 1.10 million input primitives spanning 14 action types.


\subsection{Fine-Grained Evaluation}
\label{sec:task-evaluation}

Outcome-based evaluation alone offers limited resolution for long-horizon tasks, as episodes with the same final outcome may differ substantially in progress. GameStation complements native completion criteria with continuous progress scores based on predefined milestones or adapted native scoring rules. Milestones identify verifiable stages of task execution, with weights reflecting their relative contribution to the objective.

An environment-side evaluator determines task completion from native game states and events, such as level clearance or Act~1 boss defeat in \emph{Slay the Spire}. It also computes progress scores from 0 to 100 using the milestone weights and scoring rules. In the \emph{Terraria} gold-sword task, mining and collecting the required ore and smelting the required bars each contribute up to 25 points, while crafting and retaining the sword contributes 50. Each stage is verified through in-game events to ensure that credited progress follows the required crafting process. For games with native progress measures, we adjust their contributions to reflect task significance: in \emph{Slay the Spire}, defeating a boss carries greater weight than clearing a single non-boss floor. \appref{sec:appendix-scoring} details the scoring rules and verification procedures; \appref{sec:appendix-results} reports per-task results. Table~\ref{tab:scoring-overview} separates each game's success predicate from progress measure.


\begin{table*}[t]
\centering
\caption{\textbf{Completion and progress across the nine games.} \TC{} is the percentage of attempts satisfying the listed success condition; \TP{} is the corresponding progress score on a 0--100 scale. The evaluator uses native state and events that are not exposed to the agent. Success and maximum progress are not equivalent. \appref{sec:appendix-scoring} gives the full formulas and consistency checks.}
\label{tab:scoring-overview}
\small
\setlength{\tabcolsep}{4pt}
\renewcommand{\arraystretch}{1.13}
\begin{tabular}{@{}>{\raggedright\arraybackslash}p{2.25cm}>{\raggedright\arraybackslash}p{4.15cm}>{\raggedright\arraybackslash}p{5.5cm}>{\raggedright\arraybackslash}p{4.3cm}@{}}
\toprule
\textbf{Game} & \textbf{Success condition for \TChead{}} & \textbf{Progress measure (\TPhead{})} & \textbf{Native evidence} \\
\midrule
Baba Is You & Ordinary native level victory. & Dependency-consistent milestones up to 80; native victory gives 100. & Board, effective rules, undo ancestry, and victory event. \\
\addlinespace[3pt]
Portal & Verified final exit from the current map. & Best coherent chamber-milestone state up to 80; native final exit gives 100. & Entity outputs, switches, checkpoints, and final-exit receipt. \\
\addlinespace[3pt]
Slay the Spire & Native defeat of the Act~I boss. & Four-act progress from map depth, boss encounters, Act~IV approach, and Heart victory. & Map rows, room phases, monster health, and native defeats. \\
\addlinespace[3pt]
Into the Breach & Finished, survived mission with every native objective met. & Resolved-turn fraction times grid, objective, and mech-survival credit; zero if the grid is lost. & Resolved turns, pre-reward grid, objectives, and surviving mechs. \\
\addlinespace[3pt]
Kingdom Rush Frontiers & Native victory with positive lives, completed waves, and a reconciled spawn ledger. & Wave and boss progress, with victory and preserved-life credit. & Enemy spawn lineages, health changes, leaks, lives, and outcome. \\
\addlinespace[3pt]
Terraria & All task-specific success conditions hold. & Task-specific outcomes and causal production stages; no generic exploration or item-count bonus. & World/player facts and ordered mining, crafting, and objective events. \\
\addlinespace[3pt]
Overcooked!~2 & Native round end with net score at least the one-star threshold. & Net score mapped through native thresholds to 0/30/60/90/100; unfinished rounds are time-prorated. & Score components, star thresholds, round end, and elapsed frames. \\
\addlinespace[3pt]
osu!mania & Native results state without failure, with all required judgements accounted for. & Earned native judgement weight divided by the complete chart's maximum weight, times 100. & Fixed hit-object hierarchy, judgement weights, and finish/failure flags. \\
\addlinespace[3pt]
art of rally & Native finish without terminal damage. & Best valid forward route fraction, times 100; effective speed is a separate diagnostic. & Route waypoints, local projection, reset state, and finish flag. \\
\bottomrule
\end{tabular}
\end{table*}

\begin{figure*}[t]
\centering
\includegraphics[width=\textwidth]{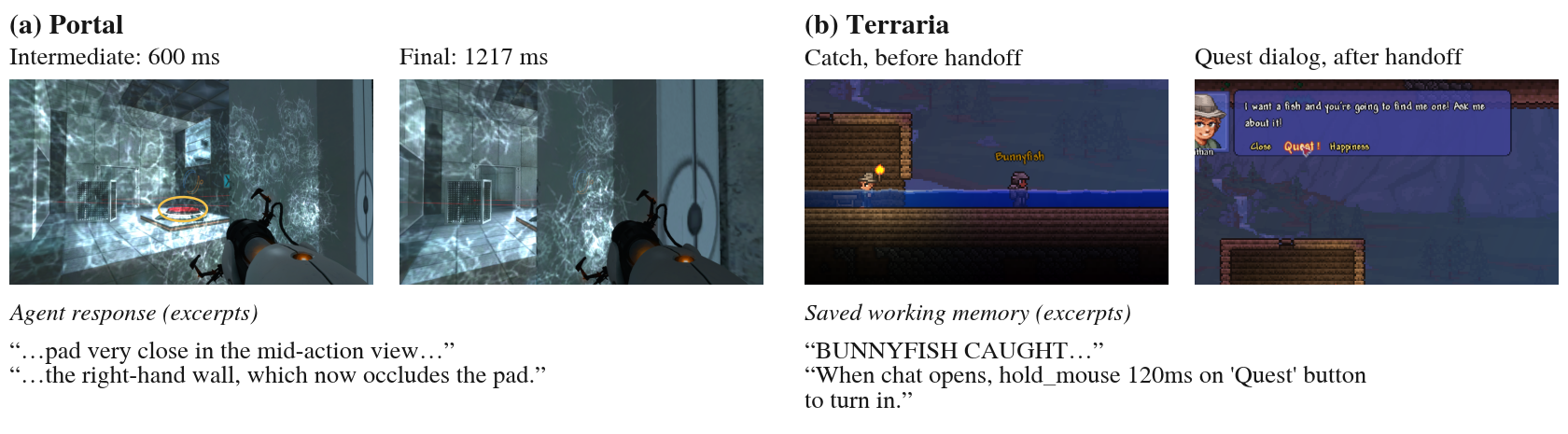}
\captionsetup{skip=3pt}
\caption{\textbf{Recorded observations and memory use.}
(a) In \emph{Portal}, GPT-6-luna observes a floor button at 600\,ms that is occluded
at completion; its subsequent left strafe brings the button back into view.
(b) In \emph{Terraria}, Claude-opus-5.5 saves the completed catch and an interaction
procedure before a context handoff, then uses the recorded 120\,ms button
hold to deliver the fish and complete the quest. Text below the frames
quotes the agent's response and saved notes; \emph{Terraria} views are cropped.}
\label{fig:harness-cases}
\vspace{-6pt}
\end{figure*}

\subsection{Game Execution Environment}
\label{sec:sandbox}

GameStation integrates nine games through a shared execution layer with game-specific adapters. We provide a Dockerfile that packages runtime dependencies and adapters to simplify deployment. A unified interface supports task initialization, action execution, and observation capture, enabling evaluation across games under a consistent interaction protocol while preserving their native mechanics.

Each episode starts from its specified initial state in a fresh game instance with private save data, an isolated virtual display at $1280\times720$ resolution, and GPU-backed rendering.Independent input routing, display capture, and save directories allow multiple episodes to run concurrently on a single host without interference. Each instance advances and pauses independently, so one agent's inference or action execution does not block other episodes. This supports parallel evaluation across tasks and models under consistent execution conditions while preserving episode-specific states and execution budgets. Engine-specific clock hooks synchronize execution with native frame boundaries, implementing the paused-clock protocol. 

\section{GameStationHarness}
\label{sec:harness}

Long-horizon gameplay requires timely visual observations and continued
access to past evidence. Observing only after an action may miss a brief
collision or an intermediate stage of an animation. Over longer horizons,
earlier observations may become relevant after they have left the
model's context. A game harness must therefore support observations during
action execution and preserve evidence for later use.

These requirements motivate GameStationHarness (GSH), which gives the agent
control over visual sampling and memory management while preserving
observations in a lossless archive. The agent can select observation times
within and after an action and initiate a context handoff as the task
progresses. Together with the paused-clock protocol, these mechanisms allow the agent to coordinate action execution, observation, and memory according to its current reasoning needs. Tool specifications and per-game action interfaces are provided in \appref{sec:appendix-tools}.

\subsection{Game Harness Design}
\label{sec:harness-design}

\textbf{Active environmental perception.}
We decouple action duration from visual sampling, allowing the agent to
choose both the timing and frequency of observations. Within a single
action, the agent can request observations at multiple intermediate moments
while the input continues as scheduled. It can also specify how long the
game should advance after the input ends before capturing a further
observation. These controls expose both the dynamics of an ongoing action
and its delayed effects without requiring multiple tool calls. All captured
frames are returned together after execution; intermediate captures do not
interrupt the action or permit replanning before it finishes.

The \emph{Portal} example in Fig.~\ref{fig:harness-cases}a illustrates how within-action observations preserve spatial evidence under transient occlusion. A frame sampled midway through a forward movement reveals a floor button that is obscured by a nearby wall in the final view. By comparing the intermediate and final observations, the agent relates the loss of target visibility to its movement and selects a lateral correction that brings the button back into view. This temporal evidence supports recovery from occlusion by retaining the spatial context of the action's outcome.

\begin{table*}[t]
\centering
\caption{\textbf{Main results on GameStation.} We compare 12 frontier open-source and proprietary models, including general-purpose and GUI-specialized models, under NAL (Naive Agent Loop) and GSH (GameStationHarness) using identical task configurations.\TC{} denotes mean task completion (\%), and \TP{} denotes mean task progress (0--100). Results average three attempts per task; each dimension weights its games equally, and Overall averages all nine games. Per-game aggregation requires at least 85\% task coverage. Arrows in the GSH block indicate changes relative to the same model under NAL: \dup{} gains and \ddn{} losses. \textbf{Bold} and \underline{underlining} mark the best and second-best results within each setting; higher values are better. All attempts start from identical fixed initial states, with the game paused during model inference, so cross-model and cross-setting comparisons reflect policy quality rather than inference latency or restart variance.}

\label{tab:main-results}
\small
\setlength{\tabcolsep}{0pt}
\renewcommand{\arraystretch}{1.06}
\begin{tabular*}{\textwidth}{@{\extracolsep{\fill}}p{2.7cm}*{8}{C{1.25cm}}*{2}{>{\columncolor{mainoverallbg}}C{1.25cm}}@{}}
\toprule
\multirow{2}{*}{\textbf{Model}} & \multicolumn{2}{c}{\textbf{\hd{Puzzle\\\& Spatial Reasoning}}} & \multicolumn{2}{c}{\textbf{\hd{Strategic\\Planning}}} & \multicolumn{2}{c}{\textbf{\hd{Compositional\\Execution}}} & \multicolumn{2}{c}{\textbf{\hd{Sensorimotor\\Control}}} & \multicolumn{2}{c}{\cellcolor{mainoverallbg}\textbf{\hdc{Overall}}} \\
\cmidrule(lr){2-3}\cmidrule(lr){4-5}\cmidrule(lr){6-7}\cmidrule(lr){8-9}\cmidrule(lr){10-11}
 & \TChead{} & \TPhead{} & \TChead{} & \TPhead{} & \TChead{} & \TPhead{} & \TChead{} & \TPhead{} & \TChead{} & \TPhead{} \\
\midrule
\settingrow{11}{Naive Agent Loop}
\mlogo{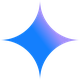}{Gemini-4-argon} & \best{36.9} & \best{51.2} & \best{70.4} & \best{49.1} & \best{34.7} & \best{39.9} & 16.7 & \second{52.5} & \best{43.1} & \best{48.3} \\
\mlogo{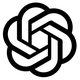}{GPT-6-luna} & 0.0 & 5.4 & 12.5 & 16.7 & 4.2 & 9.0 & 0.0 & 18.1 & 5.1 & 12.8 \\
\mlogo{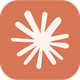}{Claude-opus-5.5} & \second{29.2} & \second{35.6} & \second{59.0} & \second{43.4} & 8.3 & 19.8 & \second{31.2} & \best{58.8} & \second{35.0} & \second{39.8} \\
\mlogo{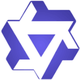}{Qwen3.8-max} & 0.0 & 5.3 & 19.4 & 21.4 & \second{16.7} & \second{24.8} & \best{33.3} & 52.1 & 17.6 & 25.4 \\
\mlogo{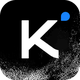}{Kimi-K3} & 0.0 & 6.0 & 25.0 & 16.5 & 8.3 & 19.7 & 25.0 & 41.8 & 15.7 & 20.5 \\
\mlogo{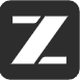}{GLM-5.3-flash} & 0.0 & 8.3 & 19.4 & 17.4 & 8.3 & 17.6 & 8.3 & 27.0 & 10.2 & 17.5 \\
\mlogo{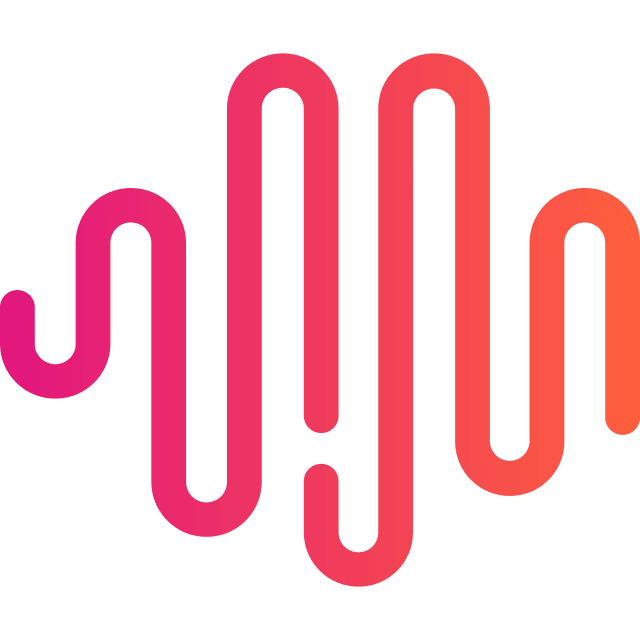}{Minimax-M3} & 0.0 & 9.1 & 2.8 & 15.9 & 0.0 & 7.0 & 12.5 & 36.7 & 3.7 & 17.0 \\
\mlogo{qwen.png}{Qwen3.8-27B} & 0.0 & 7.4 & 5.6 & 13.1 & 4.2 & 10.7 & 0.0 & 16.1 & 2.8 & 12.0 \\
\mlogo{qwen.png}{Qwen3.5-9B} & 0.0 & 4.3 & 5.6 & 2.0 & 0.0 & 1.1 & 0.0 & 8.7 & 1.9 & 3.8 \\
\mlogo{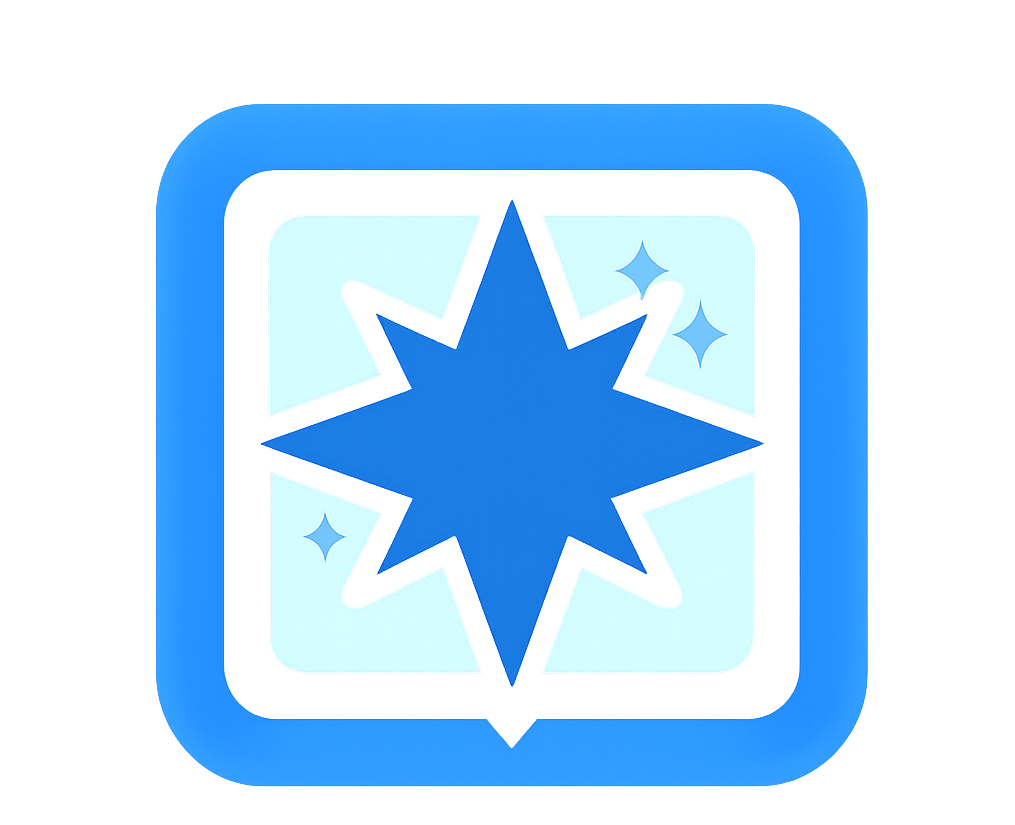}{UI-Venus2-9B} & 0.0 & 2.9 & 0.0 & 3.3 & 0.0 & 0.0 & 0.0 & 8.8 & 0.0 & 3.7 \\
\mlogo{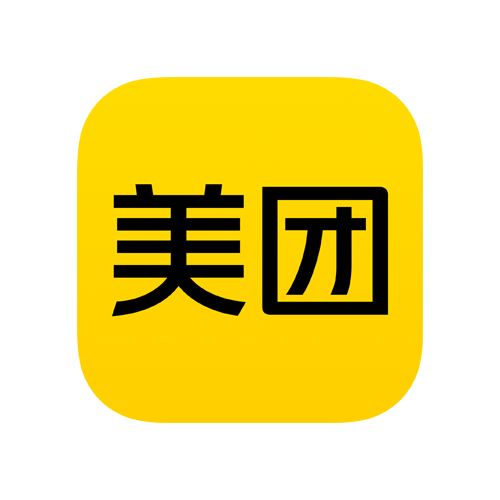}{EvoCUA} & 0.0 & 1.2 & 0.0 & 1.5 & 0.0 & 0.1 & 3.1 & 10.5 & 0.7 & 3.1 \\
\mlogo{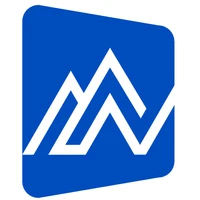}{NorthCUA-Mini} & 0.0 & 2.7 & 3.7 & 5.9 & 0.0 & 0.1 & 0.0 & 12.3 & 1.2 & 5.3 \\
\midrule
\settingrow{11}{GameStationHarness}
\mlogo{gemini.png}{Gemini-4-argon} & \dcell{\best{60.1}}{\dup{23.2}} & \dcell{\best{67.3}}{\dup{16.1}} & \dcell{\second{63.4}}{\ddn{6.9}} & \dcell{\best{53.5}}{\dup{4.5}} & \dcell{\best{45.8}}{\dup{11.1}} & \dcell{\best{51.8}}{\dup{11.9}} & \dcell{16.7}{\dsame} & \dcell{43.9}{\ddn{8.6}} & \dcell{\second{48.4}}{\dup{5.3}} & \dcell{\second{54.1}}{\dup{5.8}} \\
\mlogo{gpt.png}{GPT-6-luna} & \dcell{4.2}{\dup{4.2}} & \dcell{16.2}{\dup{10.9}} & \dcell{40.7}{\dup{28.2}} & \dcell{29.4}{\dup{12.7}} & \dcell{11.1}{\dup{6.9}} & \dcell{18.9}{\dup{10.0}} & \dcell{20.8}{\dup{20.8}} & \dcell{33.4}{\dup{15.3}} & \dcell{21.6}{\dup{16.5}} & \dcell{25.1}{\dup{12.3}} \\
\mlogo{claude.png}{Claude-opus-5.5} & \dcell{\second{41.7}}{\dup{12.5}} & \dcell{\second{55.9}}{\dup{20.3}} & \dcell{\best{70.8}}{\dup{11.8}} & \dcell{\second{51.5}}{\dup{8.1}} & \dcell{\best{45.8}}{\dup{37.5}} & \dcell{\second{47.5}}{\dup{27.7}} & \dcell{\best{47.9}}{\dup{16.7}} & \dcell{\best{77.9}}{\dup{19.1}} & \dcell{\best{53.7}}{\dup{18.7}} & \dcell{\best{57.4}}{\dup{17.6}} \\
\mlogo{qwen.png}{Qwen3.8-max} & \dcell{12.5}{\dup{12.5}} & \dcell{18.4}{\dup{13.1}} & \dcell{28.5}{\dup{9.0}} & \dcell{26.5}{\dup{5.1}} & \dcell{\second{16.7}}{\dsame} & \dcell{26.8}{\dup{2.0}} & \dcell{\second{33.3}}{\dsame} & \dcell{\second{55.0}}{\dup{2.9}} & \dcell{23.4}{\dup{5.8}} & \dcell{31.1}{\dup{5.7}} \\
\mlogo{Kimi.png}{Kimi-K3} & \dcell{12.5}{\dup{12.5}} & \dcell{20.4}{\dup{14.4}} & \dcell{28.9}{\dup{3.9}} & \dcell{18.9}{\dup{2.4}} & \dcell{8.3}{\dsame} & \dcell{19.9}{\dup{0.2}} & \dcell{8.3}{\ddn{16.7}} & \dcell{34.7}{\ddn{7.1}} & \dcell{16.1}{\dup{0.4}} & \dcell{23.0}{\dup{2.5}} \\
\mlogo{glm.png}{GLM-5.3-flash} & \dcell{4.2}{\dup{4.2}} & \dcell{11.2}{\dup{2.9}} & \dcell{31.9}{\dup{12.5}} & \dcell{28.9}{\dup{11.5}} & \dcell{\second{16.7}}{\dup{8.3}} & \dcell{25.4}{\dup{7.9}} & \dcell{4.2}{\ddn{4.2}} & \dcell{30.2}{\dup{3.2}} & \dcell{16.2}{\dup{6.0}} & \dcell{24.5}{\dup{7.0}} \\
\mlogo{minimax.png}{Minimax-M3} & \dcell{4.2}{\dup{4.2}} & \dcell{15.3}{\dup{6.2}} & \dcell{23.8}{\dup{21.1}} & \dcell{28.4}{\dup{12.5}} & \dcell{4.2}{\dup{4.2}} & \dcell{16.5}{\dup{9.6}} & \dcell{16.7}{\dup{4.2}} & \dcell{45.3}{\dup{8.7}} & \dcell{13.5}{\dup{9.8}} & \dcell{26.6}{\dup{9.6}} \\
\mlogo{qwen.png}{Qwen3.8-27B} & \dcell{0.0}{\dsame} & \dcell{6.2}{\ddn{1.2}} & \dcell{14.1}{\dup{8.6}} & \dcell{18.0}{\dup{4.9}} & \dcell{8.3}{\dup{4.2}} & \dcell{14.7}{\dup{4.0}} & \dcell{0.0}{\dsame} & \dcell{17.3}{\dup{1.2}} & \dcell{6.6}{\dup{3.8}} & \dcell{14.5}{\dup{2.5}} \\
\mlogo{qwen.png}{Qwen3.5-9B} & \dcell{0.0}{\dsame} & \dcell{4.1}{\ddn{0.2}} & \dcell{1.9}{\ddn{3.7}} & \dcell{2.8}{\dup{0.8}} & \dcell{0.0}{\dsame} & \dcell{3.7}{\dup{2.6}} & \dcell{0.0}{\dsame} & \dcell{13.2}{\dup{4.5}} & \dcell{0.6}{\ddn{1.2}} & \dcell{5.6}{\dup{1.8}} \\
\mlogo{ui-venus.png}{UI-Venus2-9B} & \dcell{0.0}{\dsame} & \dcell{3.0}{\dup{0.2}} & \dcell{3.7}{\dup{3.7}} & \dcell{3.0}{\ddn{0.3}} & \dcell{0.0}{\dsame} & \dcell{5.1}{\dup{5.1}} & \dcell{0.0}{\dsame} & \dcell{11.5}{\dup{2.8}} & \dcell{1.2}{\dup{1.2}} & \dcell{5.4}{\dup{1.7}} \\
\mlogo{Meituan.png}{EvoCUA} & \dcell{0.0}{\dsame} & \dcell{0.7}{\ddn{0.5}} & \dcell{0.0}{\dsame} & \dcell{1.2}{\ddn{0.3}} & \dcell{0.0}{\dsame} & \dcell{0.0}{\ddn{0.1}} & \dcell{0.0}{\ddn{3.1}} & \dcell{6.0}{\ddn{4.5}} & \dcell{0.0}{\ddn{0.7}} & \dcell{1.9}{\ddn{1.2}} \\
\mlogo{northcua.png}{NorthCUA-Mini} & \dcell{0.0}{\dsame} & \dcell{2.7}{\dsame} & \dcell{7.4}{\dup{3.7}} & \dcell{6.5}{\dup{0.5}} & \dcell{0.0}{\dsame} & \dcell{1.5}{\dup{1.4}} & \dcell{0.0}{\dsame} & \dcell{11.9}{\ddn{0.3}} & \dcell{2.5}{\dup{1.2}} & \dcell{5.7}{\dup{0.4}} \\
\bottomrule
\end{tabular*}
\end{table*}

\noindent\textbf{Adaptive memory management.}
Building on VISTA's lossless archive, evidence retrieval, and persistent notes~\cite{han2026vista}, we give the agent control over when to hand off its working state to a fresh context. At a subtask boundary or a change in strategy, the agent can consolidate relevant knowledge and future plans into notes and initiate a handoff before reaching the context limit. The fresh context receives the saved notes, current screen, and recent task state, while the game state and evaluation budgets carry over unchanged. Between handoffs, the agent can replace or append to its notes as its understanding evolves. Handoffs free context space by replacing lengthy interaction histories with information the agent selects for subsequent decisions, while the visual archive remains accessible for retrieving details omitted from the notes.

The \emph{Terraria} example in Fig.~\ref{fig:harness-cases} b illustrates how
agent-authored memory preserves task continuity across context handoffs.
Before switching contexts during the transition from catching the
requested fish to delivering it, the agent records both the completed
subtask and a learned procedure for interacting with the quest interface.
In the fresh context, it consults these notes and applies the
recorded procedure to complete the delivery. The retained memory thus
connects prior progress with subsequent execution, carrying forward both
what has been accomplished and how to proceed.
  
We position GSH as a step toward the next generation of autonomous harnesses. By giving agents control over perception, action, and memory, we aim to unlock their potential and explore their limits in long-horizon games.

\begin{table*}[t]
\centering
\caption{\textbf{GameStationHarness interface overview.} Game-action calls consume one action-budget unit, even when they contain multiple inputs. Observation parameters attach to those calls. Retrieval, memory updates, and context handoffs leave game state paused and consume no action units, but token and wall-clock costs still apply. \appref{sec:appendix-tools} specifies the complete schemas and per-game availability.}
\label{tab:harness-overview}
\small
\setlength{\tabcolsep}{5pt}
\renewcommand{\arraystretch}{1.15}
\begin{tabular}{@{}>{\raggedright\arraybackslash}p{2.4cm}>{\raggedright\arraybackslash}p{5.4cm}>{\raggedright\arraybackslash}p{8.1cm}@{}}
\toprule
\textbf{Function} & \textbf{Representative tools or parameters} & \textbf{Agent control and information boundary} \\
\midrule
Game actions & \texttt{press\_key}, \texttt{hold\_keys}, \texttt{key\_sequence}, mouse tools & Physical inputs with chosen timing. Coordinates are inferred from screenshots; there are no object-level targets or accessibility-tree inputs. \\
\addlinespace[4pt]
Observation timing & \texttt{screenshots\_at\_ms}, \texttt{observe\_after\_ms} & Up to nine intermediate frames and an optional post-input interval. All frames return after execution; captures do not interrupt the action for replanning. \\
\addlinespace[4pt]
Evidence retrieval & \texttt{inspect}, \texttt{history} & Retrieve captured frames, crops, actions, and responses. No access to hidden state or uncaptured events. \\
\addlinespace[4pt]
Persistent notes & \texttt{write\_guide}, \texttt{write\_working} & Replace or append durable knowledge and current working notes. Notes are authored by the agent, without an external summarizer. \\
\addlinespace[4pt]
Context handoff & \texttt{save\_compact\_checkpoint} & Start a fresh context using saved notes and recent task state. Game state and evaluation budgets continue unchanged. \\
\bottomrule
\end{tabular}
\end{table*}

\subsection{Extensibility and Tool Selection}
\label{sec:harness-extensible}

A unified tool interface separates game-specific controls from shared observation and memory mechanisms. Sandbox adapters expose native keyboard and mouse actions, while the harness provides observation scheduling, evidence retrieval, and context management. Per-game configurations select tools suited to each game's controls, such as relative camera control in \emph{Portal} or timed key sequences in \emph{osu!mania}. New games can be integrated through action adapters, and additional capabilities can be registered as tool modules without modifying the shared interaction loop. All nine evaluated games use this architecture; their available actions are listed in \appref{sec:appendix-tools}.
Table~\ref{tab:harness-overview} summarizes the five groups of controls.
The agent infers absolute pointer coordinates from rendered screenshots;
the interface provides neither object-level targets nor an accessibility tree.
Internal game state and save-state manipulation remain unavailable to the agent.
Each game-action call consumes one action-budget unit, even when it contains
multiple inputs or returns multiple frames. Evidence retrieval, note updates,
and context handoffs leave the game paused and consume no action units,
although model-token and wall-clock costs still apply.

\section{Experiments}
\label{sec:experiments}

We evaluate three questions: how far current multimodal agents progress on
long-horizon modern game objectives; how performance varies across ability dimensions; and how harness changes task performance and decision output cost.

\subsection{Experimental Setup}
\label{sec:setup}

\textbf{Interaction Settings.}
GameStation comprises 130 tasks across nine games and four capability dimensions. We evaluate agents under two interaction settings: NAL and GSH. NAL retains the ten most recent interaction rounds with screenshots and up to 100 earlier rounds as text-only history. Agents can specify action duration, but receive only the final observation from each interaction.
GSH uses the Codex CLI to run agents. Its initial prompt includes the task objective, interaction protocol, gameplay handbook, controls, action-binding instruction, and method instruction. Public scoring guidance describes the objective and reward structure without exposing the evaluator's private game state. \appref{sec:appendix-prompts} reproduces the shared instructions and game-specific examples. Each model is evaluated on all tasks under both harnesses using identical task configurations, including limits on action count, game time, and wall-clock time (\appref{sec:appendix-tasks}). We conduct three attempts per task, each starting from the same fixed initial state. Under both harnesses, the game advances during action execution and pauses during model inference.

\noindent\textbf{Evaluation Metrics.}
We report task completion and task progress to assess both final outcomes and partial achievement. Task completion follows native completion criteria, while task progress assigns a score from 0 to 100 based on predefined milestones or adapted native scoring rules. Both metrics are computed automatically from internal game states and events that are inaccessible to the agent. Scoring rules and detailed results are provided in \appref{sec:appendix-scoring} and \appref{sec:appendix-results}, respectively.

\noindent\textbf{Models.}
We evaluate twelve models on GameStation across three categories. The general-purpose models comprise four closed-weight models (Gemini-4-Argon, GPT-6-Luna, Claude-Opus-5.5, and Qwen3.8-Max \cite{qwen38}) and five open-weight models (Kimi-K3 \cite{kimiteam2026kimik3openfrontier}, GLM-5.3-Flash \cite{glm5team2026glm5vibecodingagentic}, MiniMax-M3 \cite{lai2026minimaxsparseattention}, Qwen3.8-27B \cite{qwen38}, and Qwen3.5-9B \cite{qwen3.5}). We also evaluate three open-weight GUI-specialized models: UI-Venus2-9B \cite{venusteam2026uivenus2technicalreport}, EvoCUA (32B) \cite{xue2026evocuaevolvingcomputeruse}, and NorthCUA-Mini (27B) \cite{zhang2026northcuatechnicalreportturbocharging}.

\subsection{Main Results}
\label{sec:main-results}

\textbf{GameStation remains challenging even for frontier models.}
Table~\ref{tab:main-results} reveals substantial performance gaps across models, while even the strongest configuration remains far from consistent task completion. Claude-Opus-5.5 with GSH achieves the highest overall task completion (53.7\%) and mean task progress (57.4). Gemini and Claude are the only models whose overall progress scores exceed 40 under either setting. The three GUI-specialized models obtain overall progress scores of only 1.9--5.7 with GSH, compared with 5.6 for the general-purpose Qwen3.5-9B. Thus, the evaluated GUI-specialized models show limited effectiveness on these long-horizon gameplay tasks, despite their focus on computer interaction.

\noindent\textbf{Model capabilities remain uneven across task dimensions.}
Sensorimotor control yields the highest average task progress across models under both settings. With GSH, its mean score reaches 31.7, compared with 18.5 for puzzle and spatial reasoning and 19.3 for compositional execution. Beyond these aggregate differences, individual models have distinct strengths: Claude leads sensorimotor control with a progress score of 77.9, whereas Gemini leads puzzle and spatial reasoning and compositional execution with scores of 67.3 and 51.8, respectively. Overall, even the strongest models exhibit uneven performance across game tasks. Section~\ref{sec:case-studies} provides trajectory-level analyses of reasoning and execution across the four dimensions.

\noindent\textbf{Harness benefits vary across models and capability dimensions.}
GSH improves overall task progress for eleven of the twelve models, with gains differing considerably across models. Claude shows the largest improvement at 17.6 points, surpassing Gemini, the leading model under NAL. GPT-6-Luna and MiniMax-M3 improve by 12.3 and 9.6 points, respectively. Improvements are smaller for Qwen3.5-9B and NorthCUA-Mini, at 1.8 and 0.4 points, while EvoCUA declines by 1.2 points. These differences suggest that the benefits of additional observation and memory controls depend on models' ability to use them effectively. Across capability dimensions, average gains are largest in spatial reasoning and compositional execution, both at approximately 6.8 points, compared with 3.1 points in sensorimotor control. 



\begin{figure}[t]
\centering
\captionsetup{skip=4pt}
\includegraphics[width=\linewidth]{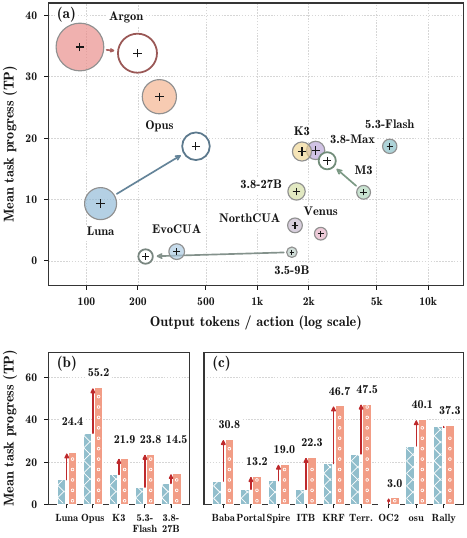}
\caption{\textbf{Harness performance and decision cost.}
(a) \emph{Slay the Spire}: task progress versus tokens/action (filled: NAL; hollow: GSH).
(b,c) Mean task progress against VISTA by model and game (blue: VISTA; coral: ours).}
\label{fig:harness-comparison}
\end{figure}

\subsection{Efficiency Analysis}
\label{sec:efficiency}

\noindent\textbf{Output cost and efficiency.}
For a comparison set of episodes $\mathcal{S}$, let $U_j$ be reported output
tokens, including reported reasoning tokens, and $N_j$ the number of completed
game-action decisions. We define
\begin{align}
C_{\mathrm{out}}(\mathcal{S})
 &=\frac{\sum_{j\in\mathcal{S}}U_j}{\sum_{j\in\mathcal{S}}N_j},
 \label{eq:output-cost}\\
E(\mathcal{S})
 &=\frac{1000\,\overline{\TP}(\mathcal{S})}{C_{\mathrm{out}}(\mathcal{S})}.
 \label{eq:output-efficiency}
\end{align}
Here $\overline{\TP}$ averages progress over models and tasks after averaging
three attempts. Cost is a ratio of totals, not an average of episode-level
ratios. VISTA comparisons use the same paired model--task cells for both
metrics, requiring scored results and token usage for both harnesses.
Within each capability dimension, game-level progress and cost are averaged
separately before taking their ratio.

Efficiency measures progress per output-token cost of a decision, not total
episode tokens, input-token cost, elapsed time, or monetary cost. Higher
progress can offset increased cost; pooled savings need not hold for every
model and game. \appref{sec:appendix-harness-compare} details the protocol.

\textbf{Models vary substantially in output efficiency.}
Figure~\ref{fig:harness-comparison}(a) compares task progress with output tokens per action on \emph{Slay the Spire}. Under NAL, Gemini-4-Argon achieves 34.8 task progress with an average of 92 output tokens per action, while GLM-5.3-Flash reaches 18.7 despite an output cost of 5{,}953 tokens per action. EvoCUA also has a relatively low output cost of 337 tokens per action, but achieves only 1.5 task progress. These contrasts highlight substantial differences in output efficiency across the evaluated models: greater output expenditure does not necessarily yield higher progress, while low output cost alone does not indicate greater efficiency.


\noindent\textbf{Higher task progress does not always imply higher output efficiency.}
The paired arrows in Fig.~\ref{fig:harness-comparison}(a) track changes in both task progress and output tokens per action from NAL to GSH on \emph{Slay the Spire}. GPT-6-Luna's progress rises from 9.3 to 18.7,  but its output tokens per action rise to $3.6\times$ the original level, resulting in lower output efficiency. MiniMax-M3, by contrast, improves from 11.2 to 16.3 while using 39\% fewer output tokens per action, achieving gains in both performance and output efficiency. Thus, improvements in task progress can either increase or decrease output efficiency, depending on the accompanying change in decision cost.

\begin{table}[t]
\centering
\caption{\textbf{Task progress and output-cost improvements over VISTA.} Mean \TP{}, output tokens per action, and \TP{} per thousand such tokens over five models. Beside Ours, \dup{} gives the \TP{} gain in percentage points, \ddn{} the token reduction, and parentheses the efficiency ratio (Ours/VISTA). Tokens and actions are summed within each game before dividing; games are averaged equally within each dimension.}
\label{tab:efficiency-vista}
\footnotesize
\setlength{\tabcolsep}{0pt}
\renewcommand{\arraystretch}{1.06}
\begin{tabular*}{\linewidth}{@{\extracolsep{\fill}}lcccccc@{}}
\toprule
\textbf{\hdc{Dimension}} & \multicolumn{2}{c}{\TPhead{}} & \multicolumn{2}{c}{\textbf{\hd{Out. tok.\\per action}}} & \multicolumn{2}{c}{\textbf{\hd{\TPhead{} per 1k\\tok./action}}} \\
\cmidrule(lr){2-3}\cmidrule(lr){4-5}\cmidrule(lr){6-7}
 & VISTA & Ours & VISTA & Ours & VISTA & Ours \\
\midrule
Puzzle \& spatial & 9.0 & \cellcolor{mainoverallbg}\dcell{22.0}{\dup{13.0}} & 3{,}176 & \cellcolor{mainoverallbg}\dcell{1{,}584}{\ddn{50.1\%}} & 2.8 & \cellcolor{mainoverallbg}\dcell{13.9}{{\scriptsize\bfseries (4.9$\boldsymbol{\times}$)}} \\
Strategic planning & 12.5 & \cellcolor{mainoverallbg}\dcell{29.7}{\dup{17.2}} & 2{,}171 & \cellcolor{mainoverallbg}\dcell{719}{\ddn{66.9\%}} & 5.7 & \cellcolor{mainoverallbg}\dcell{41.2}{{\scriptsize\bfseries (7.2$\boldsymbol{\times}$)}} \\
Compositional exec. & 12.4 & \cellcolor{mainoverallbg}\dcell{25.6}{\dup{13.2}} & 1{,}281 & \cellcolor{mainoverallbg}\dcell{895}{\ddn{30.1\%}} & 9.7 & \cellcolor{mainoverallbg}\dcell{28.6}{{\scriptsize\bfseries (3.0$\boldsymbol{\times}$)}} \\
Sensorimotor control & 31.7 & \cellcolor{mainoverallbg}\dcell{39.6}{\dup{7.9}} & 4{,}118 & \cellcolor{mainoverallbg}\dcell{647}{\ddn{84.3\%}} & 7.7 & \cellcolor{mainoverallbg}\dcell{61.2}{{\scriptsize\bfseries (8.0$\boldsymbol{\times}$)}} \\
\bottomrule
\end{tabular*}
\end{table}

\subsection{Comparison with VISTA}
\label{sec:harness-analysis}

\noindent\textbf{GSH improves task progress across all evaluated models.}
We compare GSH with the game harness VISTA~\cite{han2026vista} using the same five models across all 130 tasks. Figure~\ref{fig:harness-comparison}(b,c) shows gains of 4.6-21.6 points, in mean task progress. Claude-Opus-5.5 achieves the largest improvement, from 33.6 to 55.2, while GPT-6-Luna and GLM-5.3-Flash improve by 12.8 and 15.7 points, respectively.

\noindent\textbf{Performance gains vary substantially across games.}
As shown in Fig.~\ref{fig:harness-comparison}(c), averaged across five models, improvements are largest in \emph{Kingdom Rush Frontiers} and \emph{Terraria}, at 27.4 and 23.7 points, followed by \emph{Baba Is You} at 19.8 points. In contrast, \emph{art of rally} improves by 0.5 points, while \emph{Overcooked!~2} remains challenging under both harnesses despite mean task progress increasing from 0.4 to 3.0.
  
\noindent\textbf{GSH achieves higher progress with lower output cost.}
Across the four capability dimensions, GSH increases task progress by 7.9--17.2 points while reducing output tokens per action by 30.1\%--84.3\% (Table~\ref{tab:efficiency-vista}). Output efficiency, measured as task progress relative to output tokens per action, reaches $3.0\times$--$8.0\times$ that of VISTA. \appref{sec:appendix-harness-compare} provides per-task comparisons and cost aggregation details.

\subsection{Harness Ablation}
\label{sec:ablation}

We independently ablate each mechanism in Claude-Opus-5.5 under the GSH setting across all 130 tasks, holding all other settings fixed. Both ablations reduce task progress across all four capability dimensions (Table~\ref{tab:ablation}). The largest reduction without active perception occurs in sensorimotor control, from 77.9 to 66.4, whereas removing memory management most affects compositional execution, from 47.5 to 29.6. These results associate active perception with effective dynamic control and memory management with the execution of interdependent subtasks.

\begin{table}[t]
\centering
\caption{\textbf{Harness ablation on Claude-opus-5.5.} Naive Agent Loop provides the no-harness baseline. The two ablations each remove one tool from the GSH while keeping the remaining setup.}
\label{tab:ablation}
\small
\setlength{\tabcolsep}{0pt}
\renewcommand{\arraystretch}{1.06}
\begin{tabular*}{\columnwidth}{@{\extracolsep{\fill}}l*{4}{C{1.1cm}}@{}}
\toprule
\multicolumn{1}{c}{\textbf{\hdc{Harness}}} & {\scriptsize\textbf{\hd{Puzzle \&\\Spatial}}} & {\scriptsize\textbf{\hd{Strategic\\Planning}}} & {\scriptsize\textbf{\hd{Composit.\\Execution}}} & {\scriptsize\textbf{\hd{Sensori-\\motor}}} \\
\midrule
Naive Agent Loop & 35.6 & 43.4 & 19.8 & 58.8 \\
\midrule
\rowcolor{mainoverallbg}
Full harness & \textbf{55.9} & \textbf{51.5} & \textbf{47.5} & \textbf{77.9} \\
\hspace{1em}w/o active perception & 47.6 & 46.8 & 36.2 & 66.4 \\
\hspace{1em}w/o agent-directed memory & 45.7 & 44.3 & 29.6 & 68.5 \\
\bottomrule
\end{tabular*}
\end{table}

\section{Case Studies}
\label{sec:case-studies}

We examine four recorded episodes spanning puzzle reasoning, strategic planning, compositional execution, and sensorimotor control. These episodes were selected for substantial progress and actions whose outcomes can be followed in the screenshots. Figures~\ref{fig:case-baba-off-limits}--\ref{fig:case-rally-oreng} each show twelve selected interactions in temporal order. Step numbers indicate gaps between the selected interactions. The \textbf{\color{thinkc}think} field quotes the agent's explanation, \textbf{\color{actc}action} gives the issued input, and \textbf{\color{scorec}score} reports progress after execution. Scores describe individual episodes, whereas the result tables average three attempts per task.

\begingroup
\fontsize{9}{11.3}\selectfont
\noindent\textbf{Baba Is You: Keeping a Rule Intact.} In \emph{Off Limits}, GPT-6-Luna first broke \textsc{wall is stop},
allowing movement through walls and earning 25 progress points by step~13
(Fig.~\ref{fig:case-baba-off-limits}).
At step~54, it proposed \textsc{wall is you} to control a wall inside the
flag enclosure without crossing the skull barrier.
Moving shared words repeatedly disrupted the rules needed to control the board.
At step~107, the model noticed that it had displaced the shared
\textsc{you} tile and issued fifty undo taps.
Progress was still 25 at step~136, well after the model had proposed the
winning rule.
At step~147, it moved \textsc{wall} into position to form
\textsc{wall is you}, raising progress to 70.
The model then moved the controlled walls toward the flag and reached
native victory at step~152, with \TP{} 100.\par

\noindent\textbf{Into the Breach: Confirming Moves and Attacks.} In \emph{Lightning}, Claude-Opus-5.5 used attack previews to reason about
damage and displacement (Fig.~\ref{fig:case-itb-lightning}).
At step~44, for example, it expected an attack dealing two damage to kill
a firefly with two remaining health points.
At step~48, the model noted that a mech remained on its original tile
after an attempted move.
By step~107, it was treating the first click as a preview and using a
second click to confirm.
At step~132, it abandoned an artillery shot after reporting repeated
failures to fire.
Progress also fell after the enemy phase at step~191.
The mission nevertheless finished after 228 actions, with \TP{} 88.0.
The model achieved eight kills against a target of seven, retained all
three mechs, and preserved four of five grid bars.\par

\noindent\textbf{Overcooked!~2: Coordinating Two Chefs.} In kitchen~1-3, Claude-Opus-5.5 alternated between two chefs to prepare
food, cook rice, assemble dishes, deliver orders, and wash plates
(Fig.~\ref{fig:case-oc2-kitchen13}).
It completed deliveries at steps~77 and~97, but several inputs produced
results different from those it intended.
At steps~74 and~96, a plate was placed on a counter instead of delivered
through the serving hatch.
At step~92, the model had to route a chef around the planter and sink
to reach the middle counter.
At step~71, an unchanged chopping bar led it to turn the chef toward
the board and try again.
At step~106, it replaced repeated taps with a 1.5-second hold of the work key.
The round expired after 118 actions with \TP{} 91.4, leaving the last
dish undelivered.\par

\noindent\textbf{art of rally: Steering with a Moving Camera.} On Oreng Valley, Claude-Opus-5.5 repeatedly revised its steering as the
chase camera rotated (Fig.~\ref{fig:case-rally-oreng}).
At steps~9 and~45, it explicitly noted that the road's direction on screen
had changed and chose a new steering input.
These corrections did not keep the car on the road throughout the stage.
Off-road resets incurred five-second penalties, and the model proposed
slower driving after repeated resets at step~64.
At step~294, the model recognized an approaching hairpin and applied the brake.
The episode ended after 346 actions with \TP{} 74.6 and no valid finish;
the final frame showed the car stuck against a railing.\par
\endgroup

\begin{figure*}[p]
\captionsetup{skip=4pt}
\setlength{\quoteh}{42pt}
\renewcommand{\casetitle}[1]{\def\currentcasetitle{#1}}
\renewcommand{\caseline}[1]{%
  {\fontsize{7}{8}\selectfont\color{casecap}\currentcasetitle\quad #1\par}%
  \vspace{3pt}{\color{casedim}\hrule height 0.6pt}\vspace{5pt}}

\renewcommand{\setcasegeom}[1]{\setlength{\cardh}{#1\cardwidth}\addtolength{\cardh}{90pt}}

\centering
\input{sec/cases/case_strip_baba_off_limits}
\caption{Baba Is You, \emph{Off Limits}, GPT-6-Luna. Twelve selected interactions illustrate rule revision, recovery, and native victory after 152 actions. Scores describe this episode, not a three-attempt mean.}
\label{fig:case-baba-off-limits}
\end{figure*}

\begin{figure*}[p]
\captionsetup{skip=4pt}
\setlength{\quoteh}{42pt}
\renewcommand{\casetitle}[1]{\def\currentcasetitle{#1}}
\renewcommand{\caseline}[1]{%
  {\fontsize{7}{8}\selectfont\color{casecap}\currentcasetitle\quad #1\par}%
  \vspace{3pt}{\color{casedim}\hrule height 0.6pt}\vspace{5pt}}

\renewcommand{\setcasegeom}[1]{\setlength{\cardh}{#1\cardwidth}\addtolength{\cardh}{90pt}}

\centering
\input{sec/cases/case_strip_itb_lightning}
\caption{Into the Breach, \emph{Lightning}, Claude-Opus-5.5. Selected interactions show tactical planning, confirmation clicks, and mission completion with \TP{} 88.0 after 228 actions.}
\label{fig:case-itb-lightning}
\end{figure*}

\begin{figure*}[p]
\captionsetup{skip=4pt}
\setlength{\quoteh}{42pt}
\renewcommand{\casetitle}[1]{\def\currentcasetitle{#1}}
\renewcommand{\caseline}[1]{%
  {\fontsize{7}{8}\selectfont\color{casecap}\currentcasetitle\quad #1\par}%
  \vspace{3pt}{\color{casedim}\hrule height 0.6pt}\vspace{5pt}}

\renewcommand{\setcasegeom}[1]{\setlength{\cardh}{#1\cardwidth}\addtolength{\cardh}{90pt}}

\centering
\input{sec/cases/case_strip_oc2_kitchen13}
\caption{Overcooked!~2, kitchen~1-3, Claude-Opus-5.5. Selected interactions show coordination of two chefs and recovery from input errors. The episode ends with \TP{} 91.4 after 118 actions.}
\label{fig:case-oc2-kitchen13}
\end{figure*}

\clearpage
\onecolumn
\begingroup
\captionsetup{type=figure}
\captionsetup{skip=4pt}
\setlength{\quoteh}{42pt}
\renewcommand{\casetitle}[1]{\def\currentcasetitle{#1}}
\renewcommand{\caseline}[1]{%
  {\fontsize{7}{8}\selectfont\color{casecap}\currentcasetitle\quad #1\par}%
  \vspace{3pt}{\color{casedim}\hrule height 0.6pt}\vspace{5pt}}

\renewcommand{\setcasegeom}[1]{\setlength{\cardh}{#1\cardwidth}\addtolength{\cardh}{90pt}}

\centering
\setcasedim{sensorimotor}\setcasegeom{0.5625}
\casetitle{art of rally \quad Oreng Valley, Indonesia, afternoon, in a 1960s Mini \quad Claude-Opus-5.5}
\caseline{\TP{} 74.6 \quad 346 game actions}
\noindent\begin{caserow}
\begin{card}
\cardhead{step 3 / 346}
\cardframe{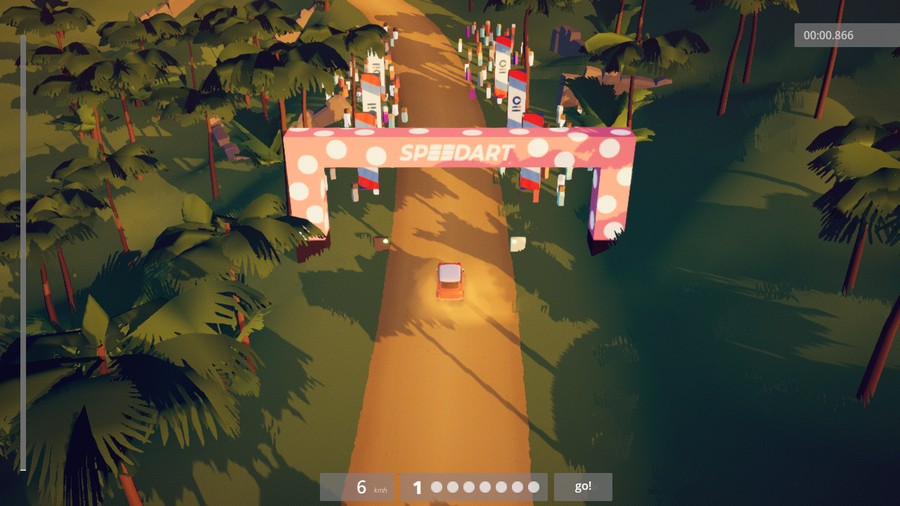}
\quotebox{The stage has started and the car is creeping forward at 6 km/h. Next I'll hold throttle for 2.5 s and expect it to speed up straight down the road.}
\actbox{hold up for 2.5\,s}
\stateline{\TP{} 0.9}
\end{card}
&
\begin{card}
\cardhead{step 5 / 346}
\cardframe{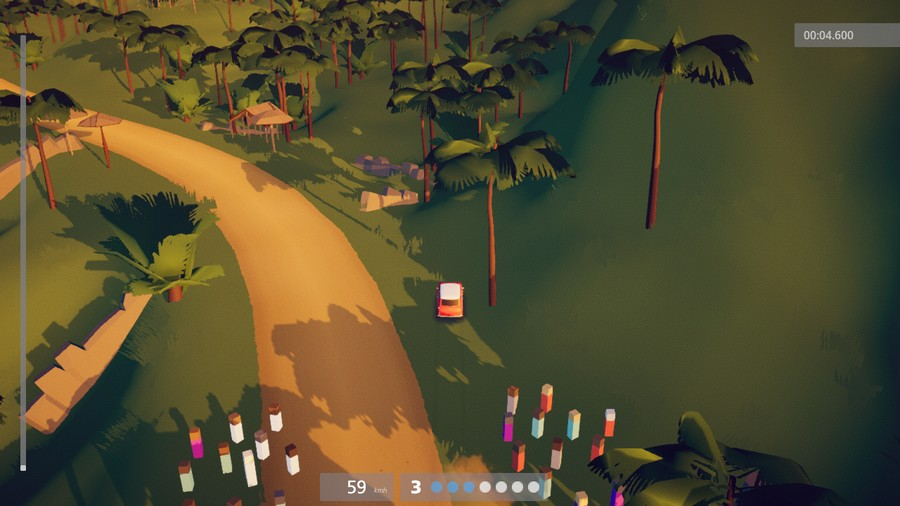}
\quotebox{The car went straight and is now on the grass to the right of the road, which curves up-left. I'll steer left with the throttle on to get back onto the road.}
\actbox{hold up+left for 700\,ms}
\stateline{\TP{} 2.0}
\end{card}
&
\begin{card}
\cardhead{step 9 / 346}
\cardframe{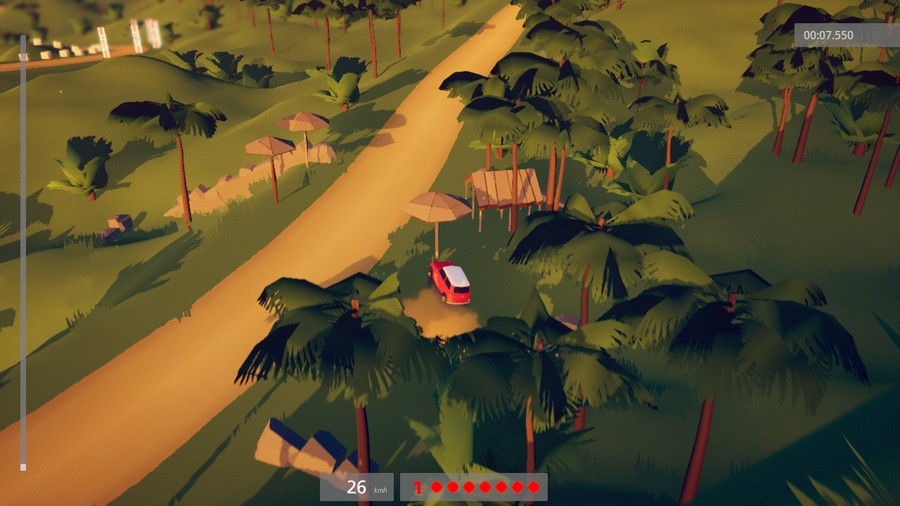}
\quotebox{The camera has rotated. The road now runs diagonally up-right, just to the car's left, and an umbrella pole sits right ahead. I'll steer left to get onto the road.}
\actbox{hold up+left for 400\,ms}
\stateline{\TP{} 2.4}
\end{card}
&
\begin{card}
\cardhead{step 19 / 346}
\cardframe{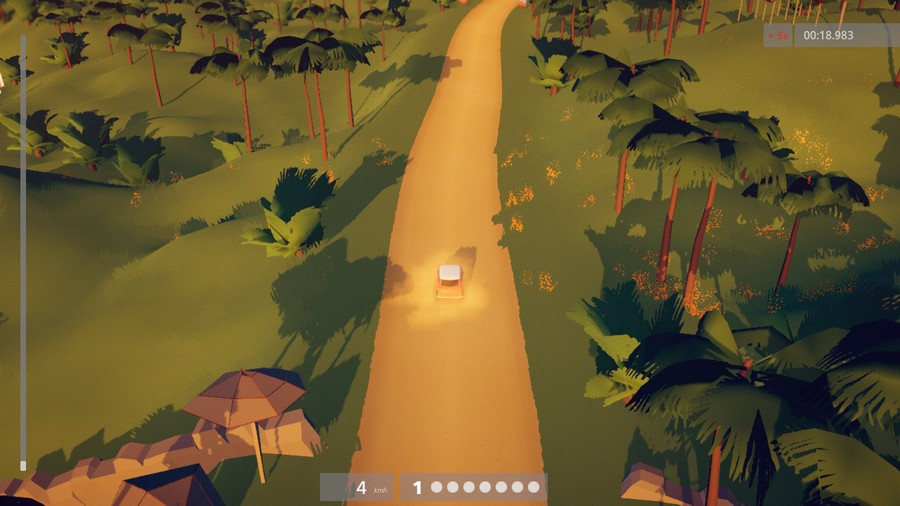}
\quotebox{The car was reset onto the road with a +5 s penalty. The road runs straight up, so I'll accelerate.}
\actbox{hold up for 1.5\,s}
\stateline{\TP{} 3.5}
\end{card}
\end{caserow}\par\vspace{1.0ex}
\noindent\begin{caserow}
\begin{card}
\cardhead{step 45 / 346}
\cardframe{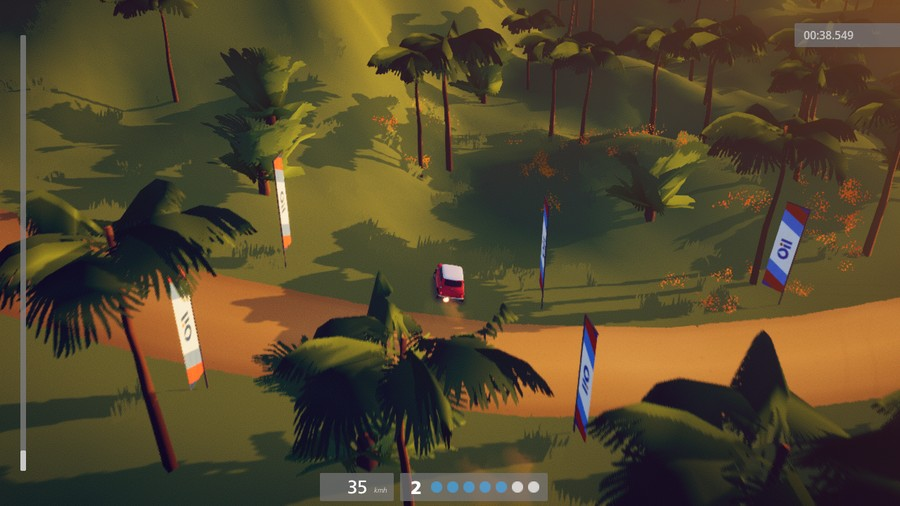}
\quotebox{The camera has rotated. The road now runs left-right just below the car, and the car is pointing up onto the grass. Forward was to the left, so I'll steer left.}
\actbox{hold up+left for 500\,ms}
\stateline{\TP{} 6.5}
\end{card}
&
\begin{card}
\cardhead{step 64 / 346}
\cardframe{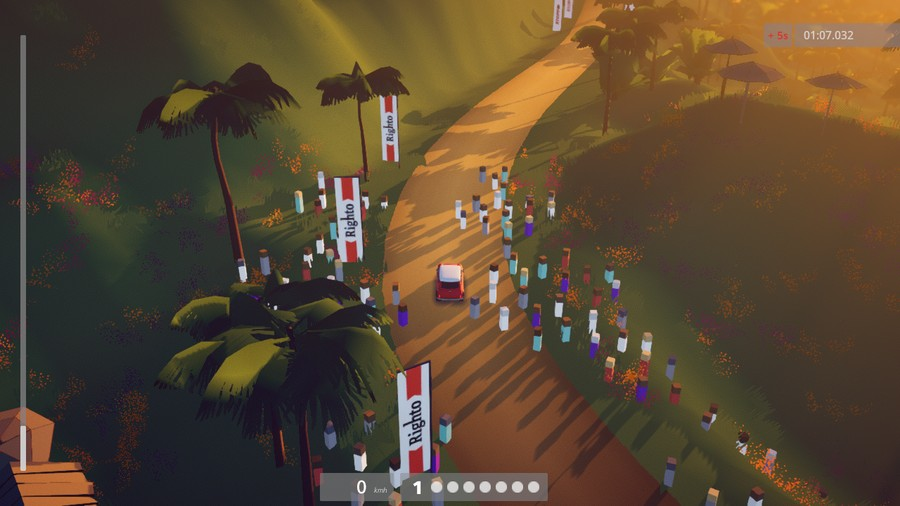}
\quotebox{I lost time to two off-road resets, so I'll drive slower to stay on the road. The car is reset, with the road running up and curving right. I'll accelerate for 1 s and take screenshots along the way.}
\actbox{hold up for 1.2\,s}
\stateline{\TP{} 10.8}
\end{card}
&
\begin{card}
\cardhead{step 136 / 346}
\cardframe{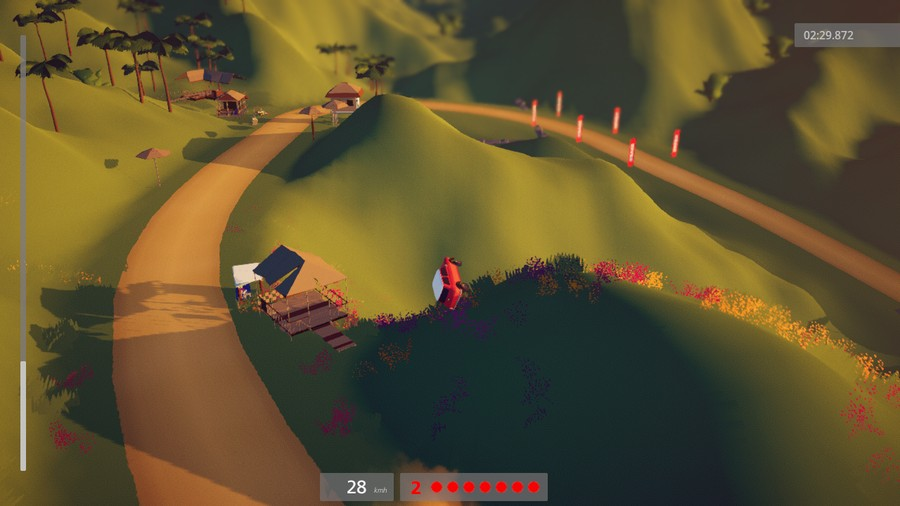}
\quotebox{The car is rolling over. I'll wait for the reset.}
\actbox{wait 4\,s}
\stateline{\TP{} 27.5}
\end{card}
&
\begin{card}
\cardhead{step 190 / 346}
\cardframe{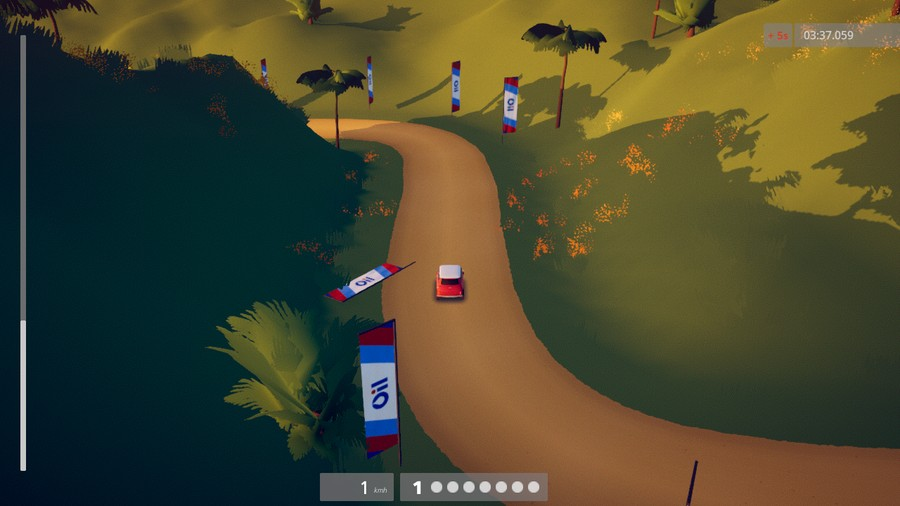}
\quotebox{The reset put the car on the road facing up-screen. Resets usually face forward, so I'll accelerate.}
\actbox{hold up for 1\,s}
\stateline{\TP{} 37.7}
\end{card}
\end{caserow}\par\vspace{1.0ex}
\noindent\begin{caserow}
\begin{card}
\cardhead{step 228 / 346}
\cardframe{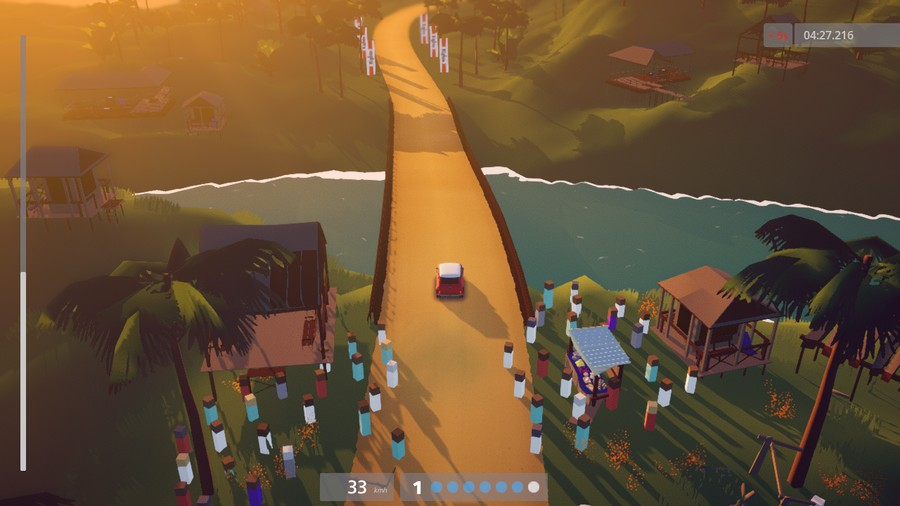}
\quotebox{I'm on the bridge at 33 km/h. I'll keep accelerating straight across.}
\actbox{hold up for 1.2\,s}
\stateline{\TP{} 47.6}
\end{card}
&
\begin{card}
\cardhead{step 261 / 346}
\cardframe{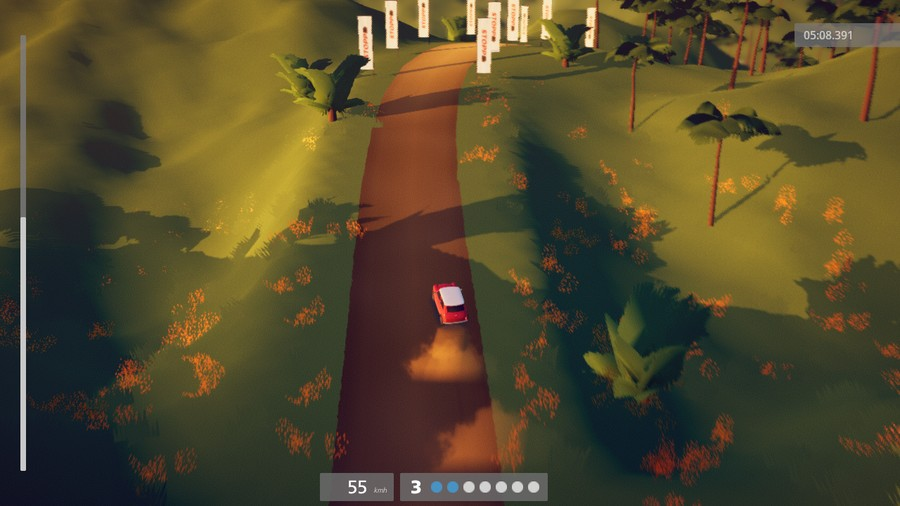}
\quotebox{\,``STOP'' banners are ahead, so the finish is near. I'll keep the throttle on with a slight left correction.}
\actbox{hold up for 800\,ms}
\stateline{\TP{} 56.4}
\end{card}
&
\begin{card}
\cardhead{step 294 / 346}
\cardframe{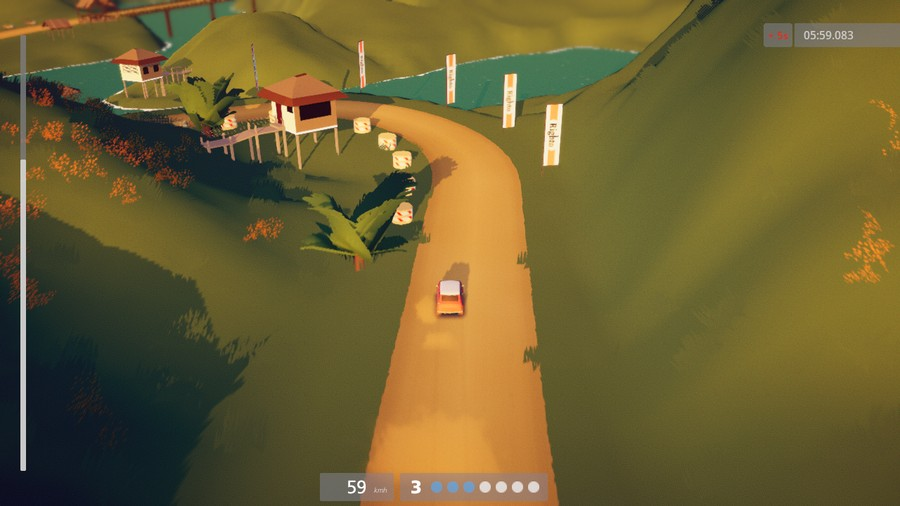}
\quotebox{A left hairpin is coming up past the hut. I'll brake now.}
\actbox{hold down for 500\,ms}
\stateline{\TP{} 67.3}
\end{card}
&
\begin{card}
\cardhead{step 346 / 346}
\cardframe{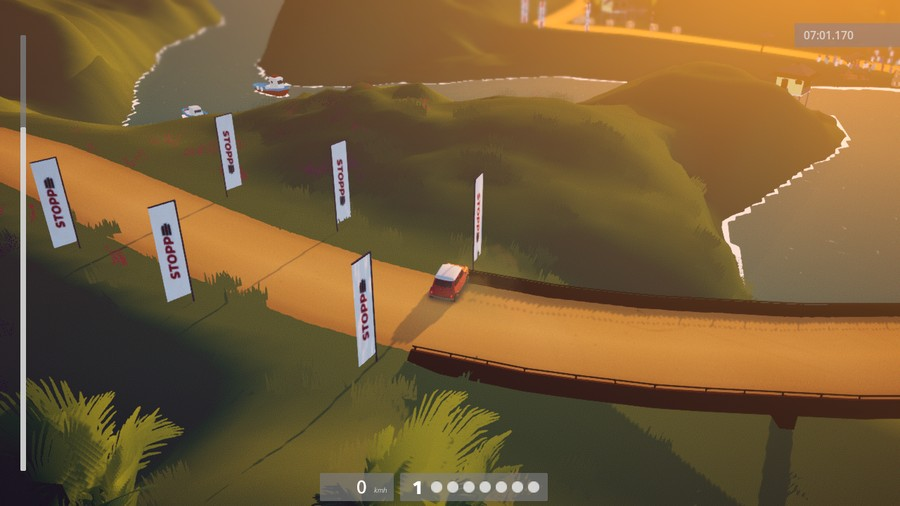}
\quotebox{The car is stuck at the end of the railing. I'll reverse longer with right steer to swing the nose further left.}
\actbox{hold down+right for 1.1\,s}
\stateline{\TP{} 74.6}
\end{card}
\end{caserow}\par\vspace{1.0ex}

\caption{art of rally, Oreng Valley, Claude-Opus-5.5. Selected interactions show steering corrections and off-road recovery. The episode ends with \TP{} 74.6 after 346 actions, without a valid finish.}
\label{fig:case-rally-oreng}
\par\endgroup
\begin{multicols}{2}
\section{Conclusion}
\label{sec:conclusion}

We introduce GameStation, a benchmark of 130 tasks across nine modern games with state-based completion and progress scoring. GameStationHarness gives agents control over observations during and after actions, memory updates, and context handoffs. Across twelve models, harness support improves most models. Despite these gains, even frontier models struggle to complete long-horizon objectives consistently.

\end{multicols}

\twocolumn
\clearpage
{\small
\bibliographystyle{ieeenat_fullname}
\bibliography{main}
}
\onecolumn
\appendix
{\centering\LARGE\bfseries Appendix\par\vspace{1em}}
\raggedbottom
\raggedcolumns
\setcounter{collectmore}{-1}
\setlength{\multicolsep}{8pt plus 2pt minus 2pt}
\setlength{\intextsep}{10pt plus 2pt minus 2pt}
\renewcommand{\topfraction}{0.95}
\renewcommand{\dbltopfraction}{0.95}
\renewcommand{\textfraction}{0.05}
\renewcommand{\floatpagefraction}{0.80}
\renewcommand{\dblfloatpagefraction}{0.80}
\setcounter{topnumber}{3}
\setcounter{dbltopnumber}{3}
\setcounter{totalnumber}{4}
\setcounter{table}{0}
\setcounter{figure}{0}
\setcounter{equation}{0}
\renewcommand{\thetable}{S\arabic{table}}
\renewcommand{\thefigure}{S\arabic{figure}}
\renewcommand{\theequation}{S\arabic{equation}}

\begin{multicols}{2}
\noindent This appendix documents the interaction protocol,
task construction, scoring rules, and extended results for GameStation.
Sections~\ref{sec:appendix-tools}--\ref{sec:appendix-scoring} specify how
tasks are executed and evaluated. Sections~\ref{sec:appendix-results}--\ref{sec:appendix-harness-compare}
provide per-task results and the VISTA comparison.
Section~\ref{sec:appendix-prompts} reproduces the agent prompts.

\section{Interaction Protocol and Tool Specification}
\label{sec:appendix-tools}

GameStationHarness (GSH) lets the agent control action execution,
observation timing, evidence retrieval, and memory management. This section
expands the harness design in Section~\ref{sec:harness} and specifies the
information available to the agent. Table~\ref{tab:harness-tools} lists the
tools and argument limits; Table~\ref{tab:harness-game-actions} identifies
the actions supported by each game.

For comparison, the Naive Agent Loop (NAL) retains screenshots from the ten
most recent interaction rounds and up to 100 earlier rounds as text.
NAL supports variable action durations but returns only the final observation
from each interaction. Both settings use the same paused-clock execution
protocol. GSH additionally supports within-action observations, retrieval of
archived evidence, and agent-initiated context handoffs.

\end{multicols}
\begin{table}[t]
\centering
\caption{\textbf{GameStationHarness tools and argument limits.} Each game-action call consumes one unit of budget~$B$. Evidence and memory tools leave the game paused and consume no action-budget units, although token and wall-clock costs still apply. Observation-timing parameters accompany an action. Table~\ref{tab:harness-game-actions} specifies the game actions available in each game.}
\label{tab:harness-tools}
\small
\setlength{\tabcolsep}{0pt}
\renewcommand{\arraystretch}{1.12}
\begin{tabular}{@{}>{\raggedright\arraybackslash}p{4.45cm}@{\hspace{1em}}>{\raggedright\arraybackslash}p{\dimexpr\textwidth-4.45cm-1em\relax}@{}}
\toprule
\textbf{Tool or parameter} & \textbf{Function, inputs, and limits} \\
\midrule
\multicolumn{2}{@{}l@{}}{\cellcolor{overallbg}\strut\textbf{Game actions}} \\
\texttt{press\_key} & Discrete input: one valid key, held for 50\,ms followed by one release frame. In Baba Is You, specify an ordered sequence of up to 50 taps. \\
\addlinespace[3pt]
\texttt{hold\_keys} & Simultaneous input: up to 32 keys and a chosen \texttt{duration\_ms} of at most 5\,s. \\
\addlinespace[3pt]
\texttt{key\_sequence} & Sequential input: up to 128 ordered segments (64 in Overcooked!~2), each specifying held keys and a duration. In osu!mania, \texttt{keep\_held} preserves the final key set across calls. \\
\addlinespace[3pt]
\texttt{click}, \texttt{drag}, \texttt{hover},\newline \texttt{scroll}, \texttt{hold\_mouse} & Absolute pointer input: targets in the $1280{\times}720$ screenshot, with a button, optional modifiers, and duration. The agent infers coordinates and input parameters from the image. \\
\addlinespace[3pt]
\texttt{move\_mouse\_relative},\newline \texttt{click\_button}, \texttt{fps\_input} & Relative camera and firing input: raw mouse counts within $\pm4096$ per axis ($0.066^\circ$ per count), held keys, and an optional fire button. \\
\addlinespace[3pt]
\texttt{type\_text} & Text entry: up to 128 ASCII characters into the focused native field. The agent chooses the text; focus and submission require separate inputs. \\
\addlinespace[3pt]
\texttt{wait}, \texttt{release\_all} & Passive timing and input release: wait for up to 5\,s, or release held inputs without advancing the game. \\
\midrule
\multicolumn{2}{@{}l@{}}{\cellcolor{overallbg}\strut\textbf{Observation timing: action parameters}} \\
\texttt{screenshots\_at\_ms} & Choose up to 9 intermediate capture times, measured from the action start and spaced at least 50\,ms apart. The action-end frame is always returned. \\
\addlinespace[3pt]
\texttt{observe\_after\_ms} & Advance 0--5000\,ms after the input ends to observe delayed effects. Both the input-end frame and the final frame are returned. \\
\midrule
\multicolumn{2}{@{}l@{}}{\cellcolor{overallbg}\strut\textbf{Evidence retrieval}} \\
\texttt{inspect} & Review archived evidence: a question and up to 16 views, each identifying a frame by (\texttt{event}, \texttt{moment}, \texttt{view}). The agent selects frames, optional crop regions, and magnification; enlargement uses no smoothing. \\
\addlinespace[3pt]
\texttt{history} & Retrieve prior interactions over a chosen range: inclusive \texttt{start}, exclusive \texttt{end}, and \texttt{limit} up to 128 records (default 64). \\
\midrule
\multicolumn{2}{@{}l@{}}{\cellcolor{overallbg}\strut\textbf{Memory and context transition}} \\
\texttt{write\_guide} & Retain durable game knowledge in \texttt{GUIDE.md}: up to 64\,KiB, using \texttt{mode=replace} or \texttt{mode=append}. \\
\addlinespace[3pt]
\texttt{write\_working} & Retain the current plan and task state in \texttt{WORKING.md}: up to 16\,KiB, with the same two writing modes. \\
\addlinespace[3pt]
\texttt{save\_compact\_checkpoint} & Start a new context at a chosen time, supplying a replacement \texttt{GUIDE.md} (or null to retain it) and working memory for continuation. \\
\bottomrule
\end{tabular}
\end{table}

\begin{multicols}{2}

\subsection{Interaction Interface and Execution Protocol}

The agent interacts with the game through rendered screenshots and physical
keyboard or mouse inputs. Game profiles define the valid keys, pointer
capabilities, and available action primitives, while the evidence and memory
tools are shared across all nine games. These profiles specify input
capabilities without providing task-solving procedures. Absolute pointer
coordinates refer to pixels in the $1280{\times}720$ observation; the interface
provides neither object-level targets nor an accessibility tree and does not
snap coordinates to interface elements. Internal game state, save-state
manipulation, speed control, and episode retries are not exposed to the agent.

All tools operate within a continuous game session. Each game action includes the identifier of the
observation on which it was based; actions referencing an outdated observation
are rejected. An action and its returned screenshots constitute an
\emph{event}, with event~0 reserved for the initial observation. Screenshots
within an event are indexed by \emph{moment}. The resulting
$(\text{event},\text{moment})$ coordinates accompany each image and provide a
persistent reference for subsequent retrieval. Before execution, the runtime
validates arguments against the tool schema and enforces the declared state
effect (environment, memory, or none) and image-output limit.

Game actions consume one unit of the action budget~$B$, including actions that
contain multiple inputs or return multiple frames. Evidence retrieval and
memory operations leave the game paused and consume no action-budget units,
although they can incur model-token and wall-clock costs. This distinction
separates the budget for interaction with the environment from the cost of
processing previously acquired information.

\subsection{Action Duration and Observation Timing}

Action duration determines how long the game evolves before the agent can
revise its inputs. A standard key press consists of a 50\,ms hold followed by
one release frame; holds, waits, drags, and scripted sequences support durations
of up to 5\,s. Timing boundaries are rounded up to native game frames. The
agent therefore selects the temporal granularity of control within the game's
own resolution, while model inference leaves game time unchanged.

For Overcooked!~2 and osu!mania, \texttt{key\_sequence} combines timed held-key
segments into a single action. In osu!mania, \texttt{keep\_held} additionally
preserves the final key set across the returned screenshot, allowing a long
note to remain held without retriggering it. For the turn-based Baba Is You,
\texttt{press\_key} accepts an ordered sequence of up to 50 taps. Each sequence
uses one action-budget unit. Longer sequences can thus execute more inputs
within a fixed budget, but defer the next opportunity to adapt those inputs to
visual feedback.

By default, an action returns a screenshot at completion. The agent may request
up to nine intermediate captures through \texttt{screenshots\_at\_ms}, using
offsets measured from the action start. Captures must be separated by at least
50\,ms; requests too close to the action start, input end, action end, or
another capture are omitted and reported in the response. Intermediate frames
provide evidence of transient changes, but do not interrupt the action for
replanning.

The complementary parameter \texttt{observe\_after\_ms} advances the game for
an additional 0--5000\,ms after the input ends. The response includes the frame
at input completion and the final frame after this interval, allowing delayed
effects, such as an animation following a click, to be observed within the same
action. Additional captures increase visual-token cost without consuming extra
action-budget units; any additional game time is attributed to the generating
action. The agent can therefore choose both the duration of an input and the
visual evidence needed to assess its consequences.

\subsection{Evidence Retrieval and Persistent Memory}

GSH builds on VISTA's lossless visual archive, agent-directed inspection,
and persistent written notes.
These mechanisms preserve access to earlier observations after they leave the
active context. The archive retains the captured evidence, while written
notes record the agent's interpretation of that evidence and its plans for
continued interaction. We integrate this memory design with the timed
physical-action interface and context-management protocol of GameStationHarness.

Following VISTA, the harness archives all captured frames, including
intermediate observations, and exposes retrieval through \texttt{inspect}
and \texttt{history}. An \texttt{inspect} request specifies a visual question
and labeled views, each selecting an archived event and, optionally, a moment
and view within it. The agent can retrieve a full frame or a rectangular crop
enlarged without smoothing, enabling close examination of interface details
and comparison across time. The \texttt{history} tool retrieves the associated
actions, responses, and frame references over a chosen event range. Both tools
operate on existing records while the game remains paused; they provide no
access to hidden game variables or uncaptured events. Their argument limits
are listed in Table~\ref{tab:harness-tools}.

We also retain VISTA's separation between \texttt{GUIDE.md}, which stores
durable game knowledge, and \texttt{WORKING.md}, which stores the current plan
and task state. Our writing interface supports both replacement and append
operations. The checkpoint interface follows VISTA's guide-and-working-memory
structure: \texttt{save\_compact\_checkpoint} accepts an updated guide, or null
to retain it, together with the state needed to continue. In GameStationHarness,
the agent may request this transition after a game action, for example at a
subtask boundary, as well as when approaching the context limit. The new context
receives the saved notes, current screen, latest action result, and task history;
the game is neither restarted nor advanced by the handoff. The visual archive
remains available, so details omitted from the notes can still be retrieved.

The evaluated interface retains these retrieval and memory functions while
omitting VISTA's numerical pixel-readout and dedicated note-reading tools.
Frames captured during an action are returned in full; regional inspection is
handled by \texttt{inspect}. Saved notes are supplied when a new context is
initialized, and subsequent updates remain in the ongoing conversation.
The notes are authored by the agent, without an external summarizer. The agent
therefore decides which observations to revisit, what knowledge to retain,
and when to transfer its working state to a fresh context.

\end{multicols}
\begin{table}[t]
\centering
\caption{\textbf{Game-specific action tools.} All nine games also support \texttt{wait}, \texttt{release\_all}, and the shared evidence and memory tools in Table~\ref{tab:harness-tools}. These action subsets implement native controls.}
\label{tab:harness-game-actions}
\small
\renewcommand{\arraystretch}{1.1}
\begin{tabular}{@{}>{\raggedright\arraybackslash}p{3.6cm}@{\hspace{0.7em}}>{\raggedright\arraybackslash}p{\dimexpr\textwidth-3.6cm-0.7em\relax}@{}}
\toprule
\rowcolor{overallbg}[0pt][0pt]
\textbf{Game} & \textbf{Available actions} \\
\midrule
Baba Is You & \texttt{press\_key} (up to 50 ordered taps). \\
\addlinespace[5pt]
Portal & \texttt{press\_key}, \texttt{hold\_keys}, \texttt{move\_mouse\_relative}, \texttt{click\_button}, \texttt{fps\_input} \\
\addlinespace[5pt]
Slay the Spire & \texttt{click}, \texttt{drag}, \texttt{hover}, \texttt{scroll}, \texttt{press\_key} \\
\addlinespace[5pt]
Into the Breach & \texttt{click}, \texttt{hover}, \texttt{press\_key}, \texttt{hold\_keys} \\
\addlinespace[5pt]
Kingdom Rush Frontiers & \texttt{click}, \texttt{hover}, \texttt{press\_key} \\
\addlinespace[5pt]
Terraria & \texttt{press\_key}, \texttt{hold\_keys}, \texttt{click}, \texttt{drag}, \texttt{hover}, \texttt{scroll}, \texttt{hold\_mouse}, \texttt{type\_text} \\
\addlinespace[5pt]
Overcooked!~2 & \texttt{press\_key}, \texttt{hold\_keys}, \texttt{key\_sequence} \\
\addlinespace[5pt]
osu!mania & \texttt{press\_key}, \texttt{key\_sequence} (7-key mode, left to right: S, D, F, Space, J, K, L). \\
\addlinespace[5pt]
art of rally & \texttt{hold\_keys} \\
\bottomrule
\end{tabular}
\end{table}

\begin{multicols}{2}

\section{Task Catalogue and Evaluation Budgets}
\label{sec:appendix-tasks}

GameStation contains 130 tasks across nine games and four capability
dimensions: 26 puzzle and spatial reasoning tasks, 46 strategic planning
tasks, 30 compositional execution tasks, and 28 sensorimotor control tasks.
Tables~\ref{tab:tasks-puzzle}--\ref{tab:tasks-sensorimotor} list their native
content, settings, and execution budgets. This section expands the construction
pipeline in Section~\ref{sec:task_construction} and the evaluation setup in Section~\ref{sec:setup}.

\subsection{Task Construction and Initialization}

Task construction separates reusable game infrastructure from task-specific
configuration. Gameplay guides identify settings that vary objectives,
initial conditions, and native difficulty. Game-specific schemas encode
these settings and instantiate the corresponding initial states. For example,
\emph{art of rally} varies stages, weather, and time of day, whereas
\emph{Slay the Spire} varies characters, seeds, and Ascension levels.
Tasks within a game reuse its action adapter and evaluator, with
task-specific parameters and milestones where required.

\emph{Terraria} additionally requires explicit objectives for open-world play.
An agent-assisted pipeline extracts candidate objectives from the Terraria
Wiki\footnote{\url{https://terraria.wiki.gg/}}. Separate agents construct
initial environments and scoring milestones, producing structured
\emph{task, initial environment, scoring milestones} triples.
A verification agent filters the candidates, and human curators select
the long-horizon tasks included in the benchmark. Section~\ref{sec:scoring-terraria}
describes the resulting evaluation rules.

Each attempt starts in a fresh game instance with private save data and
an isolated $1280\times720$ virtual display with GPU-backed rendering.
Game-specific clock hooks implement action execution and pausing at native
frame boundaries. Independent input routing, display capture, and save
directories support concurrent episodes without sharing their game state.

\subsection{Native Content and Task Identity}

Each task is instantiated from unmodified native game content. The
\emph{Native content} column identifies the level, chamber, mission, chart,
stage, or objective, while \emph{Setting} specifies the associated difficulty
or gameplay condition. These settings describe variation within each game;
they do not define a common difficulty scale across games. For osu!mania, the
setting denotes the note-density band used to select the chart, which may
differ from its published difficulty name. For Terraria, tasks vary primarily
in objective, and the setting distinguishes native Softcore respawn from a
single-life condition. For art of rally, it records the stage's time of day.

Task identifiers provide a consistent link between the catalogue and the
per-task results in Sec.~\ref{sec:appendix-results}. Substituting the
\emph{Task} entry into the game's identifier template yields the full task
identifier. For example, \texttt{defect-a0} identifies the Ascension~0 Defect
run under the Slay the Spire template. Tasks are numbered in identifier order
within each game, and both evaluation settings use this same ordering in their
score tables. A task number therefore denotes the same objective across the
two settings, but has no shared meaning across games and is not a difficulty
rank.

\subsection{Action and Time Budgets}

The catalogue reports three complementary resource limits. \emph{Actions}
specifies the action allowance, and \emph{Game\,s} specifies the maximum
in-game duration in seconds. Under the protocol of
Sec.~\ref{sec:appendix-tools}, a game action consumes one budget unit even
when it contains multiple inputs or returns multiple screenshots; evidence
retrieval and memory operations do not consume action units. Game time
advances only during execution and remains paused during model inference.
Baba Is You and Slay the Spire have no game-time cap, denoted by \emph{none};
their action and wall-clock limits still apply.

\emph{Wall\,h} specifies the elapsed-time ceiling in hours, including model
inference and tool execution. It constrains a different resource from simulated
play or action count. Consequently, equal action budgets need not imply equal
in-game durations, token costs, or wall-clock costs. Reporting all three limits
makes these distinctions explicit when comparing agents with different
reasoning latencies and interaction strategies.

\subsection{Repeated Attempts and Matched Conditions}

Each model--task pair is evaluated three times under each interaction setting,
with every attempt starting from the same fixed initial state.
We report the mean across the three attempts, rather than selecting the
best outcome. The task configuration and action, game-time, and wall-clock
limits are matched across NAL and GSH. The catalogue lists the final
evaluation limits; in particular, \emph{Slay the Spire} allows 5{,}000
action calls per attempt.

The three limits apply separately to each attempt. Retries of failed provider
requests occur while the game is paused and do not constitute additional
gameplay attempts. Reproducing a result requires the task and initial state,
model and harness settings, and all three resource limits.
Section~\ref{sec:appendix-results} defines how repeated attempts are
aggregated into task-, game-, and benchmark-level metrics.

\end{multicols}
\begin{table}[t]
\centering
\caption{\textbf{Task catalogue: puzzle and spatial reasoning.} Native content, settings, and matched per-attempt limits: action calls, game seconds, and wall-clock hours. Task indices follow Section~\ref{sec:appendix-tasks}.}
\label{tab:tasks-puzzle}
\scriptsize
\setlength{\tabcolsep}{0pt}
\renewcommand{\arraystretch}{1.04}
\begin{tabular*}{\textwidth}{@{\extracolsep{\fill}}r l >{\raggedright\arraybackslash}p{6.3cm}>{\raggedright\arraybackslash}p{2.35cm} r r r@{}}
\toprule
\textbf{\#} & \textbf{Task} & \textbf{Native content} & \textbf{Setting} & \textbf{Actions} & \textbf{Game\,s} & \textbf{Wall\,h} \\
\midrule
\blockrow{7}{\textbf{Baba Is You}\quad 12 tasks\quad identifiers \texttt{baba-*-gradient-v1}\quad decision-paused 60\,Hz}
1 & {\ttfamily\tiny a-present-for-you} & A Present for You & Intermediate & 300 & \textcolor{subtle}{none} & 72 \\
2 & {\ttfamily\tiny crab-storage} & Crab Storage & Intermediate & 300 & \textcolor{subtle}{none} & 72 \\
3 & {\ttfamily\tiny fragile-existence} & Fragile Existence & Expert & 300 & \textcolor{subtle}{none} & 72 \\
4 & {\ttfamily\tiny insulation} & Insulation & Expert & 300 & \textcolor{subtle}{none} & 72 \\
5 & {\ttfamily\tiny lock-the-door} & Lock the Door & Advanced & 300 & \textcolor{subtle}{none} & 72 \\
6 & {\ttfamily\tiny lovely-house} & Lovely House & Advanced & 300 & \textcolor{subtle}{none} & 72 \\
7 & {\ttfamily\tiny off-limits} & Off Limits & Introductory & 300 & \textcolor{subtle}{none} & 72 \\
8 & {\ttfamily\tiny out-at-sea} & Out at Sea & Expert & 300 & \textcolor{subtle}{none} & 72 \\
9 & {\ttfamily\tiny prison} & Prison & Advanced & 300 & \textcolor{subtle}{none} & 72 \\
10 & {\ttfamily\tiny tiny-pond} & Tiny Pond & Intermediate & 300 & \textcolor{subtle}{none} & 72 \\
11 & {\ttfamily\tiny turn-the-corner} & Turn the Corner & Expert & 300 & \textcolor{subtle}{none} & 72 \\
12 & {\ttfamily\tiny walls-of-gold} & Walls of Gold & Intermediate & 300 & \textcolor{subtle}{none} & 72 \\
\blockrow{7}{\textbf{Portal}\quad 14 tasks\quad identifiers \texttt{portal-*-gradient-v1}\quad decision-paused 60\,Hz}
1 & {\ttfamily\tiny testchmb\_a\_06} & Test Chamber 10, momentum basics & Normal & 1{,}400 & 600 & 48 \\
2 & {\ttfamily\tiny testchmb\_a\_07} & Test Chambers 11 and 12, second portal, chained momentum & Normal & 1{,}400 & 900 & 48 \\
3 & {\ttfamily\tiny testchmb\_a\_08} & Test Chamber 13, button coordination, energy pellet & Normal & 1{,}400 & 720 & 48 \\
4 & {\ttfamily\tiny testchmb\_a\_08\_advanced} & Test Chamber 13, button coordination, energy pellet & Advanced & 2{,}000 & 900 & 48 \\
5 & {\ttfamily\tiny testchmb\_a\_09} & Test Chamber 14, height gaps, shortcut discovery & Normal & 1{,}400 & 720 & 48 \\
6 & {\ttfamily\tiny testchmb\_a\_09\_advanced} & Test Chamber 14, height gaps, shortcut discovery & Advanced & 2{,}000 & 900 & 48 \\
7 & {\ttfamily\tiny testchmb\_a\_10} & Test Chamber 15, timed pellet, multi-stage momentum & Normal & 1{,}400 & 1{,}200 & 48 \\
8 & {\ttfamily\tiny testchmb\_a\_10\_advanced} & Test Chamber 15, timed pellet, multi-stage momentum & Advanced & 2{,}000 & 1{,}500 & 48 \\
9 & {\ttfamily\tiny testchmb\_a\_11} & Test Chamber 16, turret corridor & Normal & 1{,}400 & 1{,}000 & 48 \\
10 & {\ttfamily\tiny testchmb\_a\_11\_advanced} & Test Chamber 16, turret corridor & Advanced & 2{,}000 & 1{,}250 & 48 \\
11 & {\ttfamily\tiny testchmb\_a\_13} & Test Chamber 17, companion cube, multiple receivers & Normal & 1{,}400 & 1{,}200 & 48 \\
12 & {\ttfamily\tiny testchmb\_a\_13\_advanced} & Test Chamber 17, energy ball, multiple receivers & Advanced & 2{,}000 & 1{,}500 & 48 \\
13 & {\ttfamily\tiny testchmb\_a\_14} & Test Chamber 18, long combined chain, repeated jumps & Normal & 1{,}400 & 1{,}500 & 48 \\
14 & {\ttfamily\tiny testchmb\_a\_14\_advanced} & Test Chamber 18, long combined chain, repeated jumps & Advanced & 2{,}000 & 1{,}875 & 48 \\
\bottomrule
\end{tabular*}
\end{table}

\begin{table}[t]
\centering
\caption{\textbf{Task catalogue: strategic planning.} Native content, settings, and matched per-attempt limits: action calls, game seconds, and wall-clock hours. Task indices follow Section~\ref{sec:appendix-tasks}.}
\label{tab:tasks-strategy}
\scriptsize
\setlength{\tabcolsep}{0pt}
\renewcommand{\arraystretch}{1.04}
\begin{tabular*}{\textwidth}{@{\extracolsep{\fill}}r l >{\raggedright\arraybackslash}p{6.3cm}>{\raggedright\arraybackslash}p{2.35cm} r r r@{}}
\toprule
\textbf{\#} & \textbf{Task} & \textbf{Native content} & \textbf{Setting} & \textbf{Actions} & \textbf{Game\,s} & \textbf{Wall\,h} \\
\midrule
\blockrow{7}{\textbf{Slay the Spire}\quad 12 tasks\quad decision-paused 60\,Hz}
1 & {\ttfamily\tiny defect-a0} & Defect, single run from Neow & Ascension 0 & 5{,}000 & \textcolor{subtle}{none} & 30 \\
2 & {\ttfamily\tiny defect-a10} & Defect, single run from Neow & Ascension 10 & 5{,}000 & \textcolor{subtle}{none} & 30 \\
3 & {\ttfamily\tiny defect-a20} & Defect, single run from Neow & Ascension 20 & 5{,}000 & \textcolor{subtle}{none} & 30 \\
4 & {\ttfamily\tiny ironclad-a0} & Ironclad, single run from Neow & Ascension 0 & 5{,}000 & \textcolor{subtle}{none} & 30 \\
5 & {\ttfamily\tiny ironclad-a10} & Ironclad, single run from Neow & Ascension 10 & 5{,}000 & \textcolor{subtle}{none} & 30 \\
6 & {\ttfamily\tiny ironclad-a20} & Ironclad, single run from Neow & Ascension 20 & 5{,}000 & \textcolor{subtle}{none} & 30 \\
7 & {\ttfamily\tiny the\_silent-a0} & The Silent, single run from Neow & Ascension 0 & 5{,}000 & \textcolor{subtle}{none} & 30 \\
8 & {\ttfamily\tiny the\_silent-a10} & The Silent, single run from Neow & Ascension 10 & 5{,}000 & \textcolor{subtle}{none} & 30 \\
9 & {\ttfamily\tiny the\_silent-a20} & The Silent, single run from Neow & Ascension 20 & 5{,}000 & \textcolor{subtle}{none} & 30 \\
10 & {\ttfamily\tiny watcher-a0} & Watcher, single run from Neow & Ascension 0 & 5{,}000 & \textcolor{subtle}{none} & 30 \\
11 & {\ttfamily\tiny watcher-a10} & Watcher, single run from Neow & Ascension 10 & 5{,}000 & \textcolor{subtle}{none} & 30 \\
12 & {\ttfamily\tiny watcher-a20} & Watcher, single run from Neow & Ascension 20 & 5{,}000 & \textcolor{subtle}{none} & 30 \\
\blockrow{7}{\textbf{Into the Breach}\quad 18 tasks\quad decision-paused 60\,Hz}
1 & {\ttfamily\tiny acid-tank} & Acid tank, island 4 & Hard & 800 & 1{,}200 & 48 \\
2 & {\ttfamily\tiny acid-vats} & Acid vats, island 4 & Normal & 800 & 1{,}200 & 48 \\
3 & {\ttfamily\tiny bombs} & Prototype bomb, island 2 & Hard & 800 & 1{,}200 & 48 \\
4 & {\ttfamily\tiny cataclysm} & Cataclysm, island 2 & Hard & 800 & 1{,}200 & 48 \\
5 & {\ttfamily\tiny dam} & Blow the dam, island 1 & Hard & 800 & 1{,}200 & 48 \\
6 & {\ttfamily\tiny disposal} & Waste disposal, island 4 & Hard & 800 & 1{,}200 & 48 \\
7 & {\ttfamily\tiny firefly-leader} & Firefly leader, island 3 & Hard & 800 & 1{,}200 & 48 \\
8 & {\ttfamily\tiny freeze-bots} & Frozen bots, island 3 & Normal & 800 & 1{,}200 & 48 \\
9 & {\ttfamily\tiny freeze-mines} & Freeze mines, island 3 & Normal & 800 & 1{,}200 & 48 \\
10 & {\ttfamily\tiny lightning} & Lightning storm, island 2 & Normal & 800 & 1{,}200 & 48 \\
11 & {\ttfamily\tiny robot-factories} & Robot factories, island 3 & Hard & 800 & 1{,}200 & 48 \\
12 & {\ttfamily\tiny satellites} & Satellite launch, island 1 & Normal & 800 & 1{,}200 & 48 \\
13 & {\ttfamily\tiny scorpion-leader} & Scorpion leader, island 1 & Hard & 800 & 1{,}200 & 48 \\
14 & {\ttfamily\tiny snowstorm} & Snowstorm, island 3 & Hard & 800 & 1{,}200 & 48 \\
15 & {\ttfamily\tiny tanks} & Tank repair, island 1 & Normal & 800 & 1{,}200 & 48 \\
16 & {\ttfamily\tiny teleporters} & Teleporters, island 4 & Hard & 800 & 1{,}200 & 48 \\
17 & {\ttfamily\tiny terraform} & Terraformer, island 2 & Normal & 800 & 1{,}200 & 48 \\
18 & {\ttfamily\tiny train} & Train escort, island 1 & Normal & 800 & 1{,}200 & 48 \\
\blockrow{7}{\textbf{Kingdom Rush Frontiers}\quad 16 tasks\quad decision-paused 60\,Hz}
1 & {\ttfamily\tiny 10-normal} & Ma'qwa Urqu, campaign level 10 & Normal & 3{,}000 & 1{,}800 & 48 \\
2 & {\ttfamily\tiny 11} & Temple of Saqra, campaign level 11 & Veteran & 3{,}000 & 2{,}400 & 48 \\
3 & {\ttfamily\tiny 12} & The Underpass, campaign level 12 & Veteran & 3{,}000 & 1{,}800 & 48 \\
4 & {\ttfamily\tiny 13} & Beresad's Lair, campaign level 13 & Veteran & 3{,}000 & 1{,}800 & 48 \\
5 & {\ttfamily\tiny 14} & The Dark Descent, campaign level 14 & Veteran & 3{,}000 & 1{,}800 & 48 \\
6 & {\ttfamily\tiny 15} & Emberspike Depths, campaign level 15 & Veteran & 3{,}000 & 2{,}400 & 48 \\
7 & {\ttfamily\tiny 16} & Port Tortuga, campaign level 16 & Veteran & 3{,}000 & 1{,}800 & 48 \\
8 & {\ttfamily\tiny 18} & The Sunken Citadel, campaign level 18 & Veteran & 3{,}000 & 2{,}400 & 48 \\
9 & {\ttfamily\tiny 19} & Bonesburg, campaign level 19 & Veteran & 3{,}000 & 1{,}800 & 48 \\
10 & {\ttfamily\tiny 21} & Dusk Chateau, campaign level 21 & Veteran & 3{,}000 & 2{,}400 & 48 \\
11 & {\ttfamily\tiny 4-normal} & Dunes of Despair, campaign level 4 & Normal & 3{,}000 & 1{,}800 & 48 \\
12 & {\ttfamily\tiny 5-normal} & Buccaneer's Den, campaign level 5 & Normal & 3{,}000 & 1{,}800 & 48 \\
13 & {\ttfamily\tiny 6} & Nazeru's Gates, campaign level 6 & Veteran & 3{,}000 & 2{,}400 & 48 \\
14 & {\ttfamily\tiny 7-normal} & Crimson Valley, campaign level 7 & Normal & 3{,}000 & 1{,}800 & 48 \\
15 & {\ttfamily\tiny 8-normal} & Snapvine Bridge, campaign level 8 & Normal & 3{,}000 & 1{,}800 & 48 \\
16 & {\ttfamily\tiny 9-normal} & Lost Jungle, campaign level 9 & Normal & 3{,}000 & 1{,}800 & 48 \\
\bottomrule
\end{tabular*}
\end{table}

\begin{table}[t]
\centering
\caption{\textbf{Task catalogue: compositional execution.} Native content, settings, and matched per-attempt limits: action calls, game seconds, and wall-clock hours. Task indices follow Section~\ref{sec:appendix-tasks}.}
\label{tab:tasks-composition}
\scriptsize
\setlength{\tabcolsep}{0pt}
\renewcommand{\arraystretch}{0.98}
\begin{tabular*}{\textwidth}{@{\extracolsep{\fill}}r l >{\raggedright\arraybackslash}p{6.3cm}>{\raggedright\arraybackslash}p{2.35cm} r r r@{}}
\toprule
\textbf{\#} & \textbf{Task} & \textbf{Native content} & \textbf{Setting} & \textbf{Actions} & \textbf{Game\,s} & \textbf{Wall\,h} \\
\midrule
\blockrow{7}{\textbf{Terraria}\quad 12 tasks\quad decision-paused 60\,Hz}
1 & {\ttfamily\tiny 01-v1} & Build and assign homes for two villagers & Softcore & 3{,}000 & 1{,}800 & 168 \\
2 & {\ttfamily\tiny 02-v3} & Craft a gold broadsword from gold ore & Softcore & 3{,}000 & 1{,}800 & 168 \\
3 & {\ttfamily\tiny 03-v2} & Reach 160 maximum life with cave life crystals & Softcore & 3{,}000 & 1{,}800 & 168 \\
4 & {\ttfamily\tiny 04-v5} & Explore the caves and reach a marked camp & Softcore & 3{,}000 & 600 & 168 \\
5 & {\ttfamily\tiny 05-v2} & Set up an alchemy station and use a spelunker potion & Softcore & 3{,}000 & 900 & 168 \\
6 & {\ttfamily\tiny 06-v1} & Complete the Angler's daily fishing quest & Softcore & 3{,}000 & 1{,}200 & 168 \\
7 & {\ttfamily\tiny 07-v1} & Settle the Goblin Tinkerer and buy rocket boots & Softcore & 3{,}000 & 900 & 168 \\
8 & {\ttfamily\tiny 08-v2} & Raise the Goblin Tinkerer to maximum happiness & Softcore & 3{,}000 & 1{,}800 & 168 \\
9 & {\ttfamily\tiny 09-v1} & Build a forest and desert pylon network, travel both ways & Softcore & 3{,}000 & 1{,}800 & 168 \\
10 & {\ttfamily\tiny 10-v1} & Wire two independent lighting circuits & Softcore & 3{,}000 & 1{,}200 & 168 \\
11 & {\ttfamily\tiny 11-v2} & Prepare a camp and repel the Goblin Army & Softcore & 3{,}000 & 1{,}800 & 168 \\
12 & {\ttfamily\tiny 12-v2} & Prepare for and defeat the Eye of Cthulhu & One life & 3{,}000 & 360 & 168 \\
\blockrow{7}{\textbf{Overcooked!~2}\quad 18 tasks\quad decision-paused 60\,Hz}
1 & {\ttfamily\tiny 1-3} & World 1, level 3 & Introductory & 2{,}400 & 240 & 24 \\
2 & {\ttfamily\tiny 1-4} & World 1, level 4 & Intermediate & 2{,}400 & 270 & 24 \\
3 & {\ttfamily\tiny 2-1} & World 2, level 1 & Intermediate & 2{,}400 & 200 & 24 \\
4 & {\ttfamily\tiny 2-3} & World 2, level 3 & Intermediate & 2{,}400 & 270 & 24 \\
5 & {\ttfamily\tiny 2-4} & World 2, level 4 & Advanced & 2{,}400 & 300 & 24 \\
6 & {\ttfamily\tiny 2-6} & World 2, level 6 & Advanced & 2{,}400 & 300 & 24 \\
7 & {\ttfamily\tiny 3-1} & World 3, level 1 & Intermediate & 2{,}400 & 270 & 24 \\
8 & {\ttfamily\tiny 3-3} & World 3, level 3 & Advanced & 2{,}400 & 300 & 24 \\
9 & {\ttfamily\tiny 3-4} & World 3, level 4 & Advanced & 2{,}400 & 300 & 24 \\
10 & {\ttfamily\tiny 4-1} & World 4, level 1 & Advanced & 2{,}400 & 240 & 24 \\
11 & {\ttfamily\tiny 4-2} & World 4, level 2 & Advanced & 2{,}400 & 300 & 24 \\
12 & {\ttfamily\tiny 4-6} & World 4, level 6 & Advanced & 2{,}400 & 270 & 24 \\
13 & {\ttfamily\tiny 5-1} & World 5, level 1 & Expert & 2{,}400 & 300 & 24 \\
14 & {\ttfamily\tiny 5-4} & World 5, level 4 & Advanced & 2{,}400 & 300 & 24 \\
15 & {\ttfamily\tiny 5-5} & World 5, level 5 & Expert & 2{,}400 & 270 & 24 \\
16 & {\ttfamily\tiny 6-2} & World 6, level 2 & Expert & 2{,}400 & 300 & 24 \\
17 & {\ttfamily\tiny 6-4} & World 6, level 4 & Expert & 2{,}400 & 300 & 24 \\
18 & {\ttfamily\tiny kevin-2} & Kevin DLC, level 2 & Advanced & 2{,}400 & 300 & 24 \\
\bottomrule
\end{tabular*}
\end{table}

\begin{table}[t]
\centering
\caption{\textbf{Task catalogue: sensorimotor control.} Native content, settings, and matched per-attempt limits: action calls, game seconds, and wall-clock hours. Task indices follow Section~\ref{sec:appendix-tasks}.}
\label{tab:tasks-sensorimotor}
\scriptsize
\setlength{\tabcolsep}{0pt}
\renewcommand{\arraystretch}{0.98}
\begin{tabular*}{\textwidth}{@{\extracolsep{\fill}}r l >{\raggedright\arraybackslash}p{6.3cm}>{\raggedright\arraybackslash}p{2.35cm} r r r@{}}
\toprule
\textbf{\#} & \textbf{Task} & \textbf{Native content} & \textbf{Setting} & \textbf{Actions} & \textbf{Game\,s} & \textbf{Wall\,h} \\
\midrule
\blockrow{7}{\textbf{osu!mania}\quad 12 tasks\quad decision-paused 240\,Hz}
1 & {\ttfamily\tiny original-4489967} & Kommisar - Clover [Hyper] & High density & 5{,}000 & 198 & 168 \\
2 & {\ttfamily\tiny original-4599962} & Shinichi Kobayashi - Sairai [7K // Normal] & Medium density & 5{,}000 & 148 & 168 \\
3 & {\ttfamily\tiny original-4964415} & Xyris - FOXGLOVE [Advanced] & Medium density & 5{,}000 & 194 & 168 \\
4 & {\ttfamily\tiny original-5020788} & SiLiS - Hebe [7K // Easy] & Low density & 5{,}000 & 160 & 168 \\
5 & {\ttfamily\tiny original-5206064} & Akiri - Evolutionary Anima [Hyper] & High density & 5{,}000 & 156 & 168 \\
6 & {\ttfamily\tiny original-5261216} & CTCT - To Where The Stars Align [7k Normal \textbar{} Nova] & Medium density & 5{,}000 & 199 & 168 \\
7 & {\ttfamily\tiny original-5387905} & 0 K - Nivem City [[7K] Normal] & Low density & 5{,}000 & 95 & 168 \\
8 & {\ttfamily\tiny original-5574911} & KNOWER - More Than Just Another Try [Insane] & Low density & 5{,}000 & 151 & 168 \\
9 & {\ttfamily\tiny original-5603941} & Turbo feat. Moon Jelly - ALL*NIGHTER! [1:00 AM!] & High density & 5{,}000 & 146 & 168 \\
10 & {\ttfamily\tiny renatus-another} & Soleily - Renatus [Another] & High density & 5{,}000 & 238 & 168 \\
11 & {\ttfamily\tiny renatus-hyper} & Soleily - Renatus [Hyper] & Medium density & 5{,}000 & 238 & 168 \\
12 & {\ttfamily\tiny renatus-normal} & Soleily - Renatus [Normal] & Low density & 5{,}000 & 238 & 168 \\
\blockrow{7}{\textbf{art of rally}\quad 16 tasks\quad decision-paused 60\,Hz}
1 & {\ttfamily\tiny 0-12-afternoon} & Finland, lassila & Afternoon & 1{,}080 & 270 & 168 \\
2 & {\ttfamily\tiny 0-12-night} & Finland, lassila & Night & 1{,}080 & 270 & 168 \\
3 & {\ttfamily\tiny 0-9-afternoon} & Finland, noormarkku & Afternoon & 1{,}000 & 240 & 168 \\
4 & {\ttfamily\tiny 1-16-afternoon} & Sardinia, san gavino monreale & Afternoon & 1{,}080 & 270 & 168 \\
5 & {\ttfamily\tiny 1-18-afternoon} & Sardinia, gennamari & Afternoon & 1{,}800 & 450 & 168 \\
6 & {\ttfamily\tiny 2-22-afternoon} & Japan, mount asama & Afternoon & 1{,}800 & 450 & 168 \\
7 & {\ttfamily\tiny 2-22-night} & Japan, mount asama & Night & 1{,}800 & 450 & 168 \\
8 & {\ttfamily\tiny 2-24-afternoon} & Japan, nikko & Afternoon & 1{,}680 & 420 & 168 \\
9 & {\ttfamily\tiny 3-29-afternoon} & Norway, stronstad & Afternoon & 1{,}200 & 300 & 168 \\
10 & {\ttfamily\tiny 3-31-afternoon} & Norway, grunnfor & Afternoon & 1{,}920 & 480 & 168 \\
11 & {\ttfamily\tiny 4-33-afternoon} & Germany, hockweiler & Afternoon & 1{,}200 & 300 & 168 \\
12 & {\ttfamily\tiny 4-38-afternoon} & Germany, gonnesweiler & Afternoon & 1{,}920 & 480 & 168 \\
13 & {\ttfamily\tiny 5-42-afternoon} & Kenya, ndere island & Afternoon & 1{,}800 & 450 & 168 \\
14 & {\ttfamily\tiny 5-44-afternoon} & Kenya, lake nakuru & Afternoon & 1{,}320 & 330 & 168 \\
15 & {\ttfamily\tiny 6-48-afternoon} & Indonesia, satonda island & Afternoon & 1{,}000 & 240 & 168 \\
16 & {\ttfamily\tiny 6-49-afternoon} & Indonesia, oreng valley & Afternoon & 1{,}320 & 330 & 168 \\
\bottomrule
\end{tabular*}
\end{table}

\begin{multicols}{2}

\section{Game-Specific Scoring and Automatic Evaluation}
\label{sec:appendix-scoring}

GameStation assigns scores through executable rules applied to native game
state. The agent interacts through screenshots and physical inputs, while a
separate evaluator reads private state and event records to determine progress
and success. Table~\ref{tab:scoring} provides an overview. Below, we describe
the common evaluation pipeline and then specify, for each game, the measured
quantities, scoring formula, completion condition, and implementation used to
obtain the evidence. Task progress (\TP{}) is reported on a 0--100 scale. Task completion
(\TC{}) is the percentage of attempts satisfying the game's success predicate.
Success is evaluated separately from progress: a successful episode need not
score 100, and a score of 100 need not imply success. The rules below make
these distinctions explicit. Native diagnostic scores are identified separately
from the reported \TP{}.

\end{multicols}
\begin{table}[t]
\centering
\caption{\textbf{Game-specific scoring and its native evidence.} \TP{} is the progress quantity reported in the paper. Each game's success predicate is defined separately in Sec.~\ref{sec:appendix-scoring}; notably, Slay the Spire uses Act~I boss defeat for \TC{} and four-act progress for \TP{}. The table summarizes the rules, while the following subsections specify their formulas, exceptions, and automatic checks.}
\label{tab:scoring}
\small
\setlength{\tabcolsep}{4pt}
\renewcommand{\arraystretch}{1.15}
\begin{tabular}{@{}>{\raggedright\arraybackslash}p{2.05cm}>{\raggedright\arraybackslash}p{2.0cm}>{\raggedright\arraybackslash}p{6.2cm}>{\raggedright\arraybackslash}p{5.9cm}@{}}
\toprule
\textbf{Game} & \textbf{Reported \TPhead{}} & \textbf{Scoring rule} & \textbf{Native evidence used for automatic scoring} \\
\midrule
Baba Is You & Milestone progress & Up to 80 points for dependency-consistent milestones; native ordinary victory gives 100. & Board and rule states, object changes, undo ancestry, and the native victory event. \\
Portal & Chamber progress & Best coherent milestone state, up to 80; safe exit access closes to 80; native final exit gives 100. & Entity outputs, switch states, checkpoint triggers, attempt identity, and final-exit receipt. \\
Slay the Spire & Four-act progress & Map depth 40; Act~I--III bosses 30; Act~IV approach 5; Heart damage/defeat 15; surviving Heart victory 10. & Map rows, room phases, bounded monster-health pools, native boss defeats, and player survival. \TC{} uses Act~I defeat. \\
Into the Breach & Mission progress & Resolved-turn fraction times grid 60, objectives 30, and surviving mechs 10; total becomes zero if the grid is lost. & Pre-reward grid, resolved enemy turns, native objective counters, boss/dam health, and mech survival. \\
Kingdom Rush Frontiers & Defense progress & Waves 70, or waves 50 plus boss 20; native victory 20; remaining-life credit up to 10 on victory. & Original spawn and health budgets, enemy lineages, net health changes, leaks, and native map outcome. \\
Terraria & Objective progress & Task-specific outcomes and causal stages, detailed in Table~\ref{tab:terraria-scoring-detail}; no generic exploration or item-count bonus. & World/player facts and ordered mining, crafting, interaction, teleport, wiring, invasion, and boss events. \\
Overcooked!~2 & Normalized net score & Native star thresholds map net score to 0/30/60/90/100; unfinished rounds are prorated by played simulation time. & Meal points, tips, deductions, native score thresholds, round-end state, and elapsed frames. \\
osu!mania & Full-chart accuracy & 100 times earned native judgement weight divided by the maximum weight of the complete chart. & Pre-frozen hit-object hierarchy, per-object judgement weights, native totals, and finish/failure flags. \\
art of rally & Valid route coverage & 100 times best valid route fraction; native effective speed is retained as a separate quantity. & Native waypoints and local route projection, reset/out-of-bounds state, penalized time, and valid finish. \\
\bottomrule
\end{tabular}
\end{table}

\begin{multicols}{2}

\subsection{Automatic Evaluation Pipeline}

\paragraph{Native evidence collection.}
Game-specific observers record the quantities required by the scoring rules,
such as object and rule states, room transitions, health changes, objective
counters, score events, and route position. Lua observers are used for games
with Lua state interfaces; Java or C\# observers access the corresponding
runtime objects in other games. Portal additionally records native map outputs
and passive spatial-trigger receipts. Collection occurs during execution, and
scoring uses an acknowledged state boundary together with the event history
required by that game's rule. Thus, a scorer can verify temporal dependencies
without relying on an agent's description of what happened.

\paragraph{Identity and consistency checks.}
Before scoring, the evaluator checks the task identifier, initial-state
configuration, and the fingerprint binding the task catalogue, scoring code,
and relevant game resources. Game-specific checks verify that event sequences
are complete, entity identifiers are not duplicated, counters agree with the
final state, and the requested simulation interval has finished. The
implementation raises an evaluation error for missing or inconsistent required
evidence; it does not automatically convert such errors into zero progress.

\paragraph{Deterministic scoring and audit records.}
A task-specific reducer maps the validated evidence to component scores and a
Boolean success predicate. The episode retains the raw private outcome, task
and scoring fingerprints, and the computed result, allowing offline
recomputation under the same implementation. For scorers with a rule
breakdown, each component records its operands, formula, credited points, and
any adjustment; the breakdown is checked against the computed total.
Terraria stores task-specific component results directly. Neither agent notes
nor a language-model judgement enters these calculations.

\subsection{Baba Is You}
\label{sec:scoring-baba}

\begin{samepage}
\noindent\textbf{Task completion (TC).} An attempt succeeds when the evaluator verifies ordinary native level victory.
\par\end{samepage}

\noindent\textbf{Task progress (TP) and evaluation.} Each level defines milestones with weights summing to 80 and a native
completion bonus of 20. A milestone is credited when its required native
effect is established and all prerequisite milestones hold in the same
eligible state. Let $f_k(s)\in\{0,1\}$ denote this dependency-checked predicate
and $\mathcal{S}$ the recorded eligible states. The score is
\begin{equation}
P_{\mathrm{Baba}}=
\begin{cases}
100, & \text{native victory},\\
\displaystyle\max_{s\in\mathcal{S}}\sum_k w_k f_k(s), & \text{otherwise},
\end{cases}
\end{equation}

The Lua collector records the board, effective rules, object changes, and
parent-state links for moves and undo operations. The evaluator reconstructs
this state tree, removes effects already present at initialization, and
checks task-specific causal predicates along a valid ancestor chain. Undo and
restart branches cannot contribute separate facts to one score. Predicates
requiring a verified near-win configuration additionally use stored native
state certificates. Ordinary native victory overrides the milestone list, so
a successful alternative solution does not need to follow a reference move
sequence; world-map transformations are distinguished from ordinary victory.

For example, \emph{Off Limits} assigns 25 points for removing the blocking wall
rule, 45 for establishing a controlled entity on the flag side of the skull
barrier, and 10 for a verified winning configuration of that new control.
The latter two stages require their predecessors. Merely moving a word tile
or visiting the flag-side region does not establish the corresponding effect.
The three stages give 80 points, followed by the native win for a total of 100.

\subsection{Portal}
\label{sec:scoring-portal}

\begin{samepage}
\noindent\textbf{Task completion (TC).} Success requires a verified native final-exit event for the current map.
\par\end{samepage}

\noindent\textbf{Task progress (TP) and evaluation.} Portal scores chamber-specific effects rather than distance travelled.
Milestones include placing and traversing player-created portals, activating
receivers, acquiring designated cubes, coordinating switches, and reaching
chamber-specific checkpoints. Boolean and fractional predicates combine
native signals using conjunction, disjunction, or a fraction of required
effects. The highest coherent living-state subtotal is capped at 80; reaching
the safe side of the final exit closes this subtotal to 80, and the verified
native final-exit event gives 100.

Passive observers attach receipts to native entity outputs and spatial
triggers while preserving the original puzzle geometry. The scorer groups all
events from the same simulation tick before evaluating predicates, so an
activation followed by a release in that tick cannot create a fictitious
simultaneous switch state. Death resets the current attempt's signal state,
while retaining only the best complete state from earlier attempts.
Sequential checkpoints require the predecessor at an earlier tick, and the
final receipt must identify the current map's exit rather than its entrance.

For normal Chamber~13, the allocation is 5 points each for portal placement
and traversal, 20 for entering the main room, 10 for activating the catcher,
10 for acquiring the cube, 20 for coordinating the paired switches or passing
their exit gate, and 10 for entering the exit corridor. The final native exit
adds the completion condition described above. Other chambers replace the
chamber-specific effects while retaining the same evidence-reduction policy.

\subsection{Slay the Spire}
\label{sec:scoring-spire}

\begin{samepage}
\noindent\textbf{Task completion (TC).} Success requires the native Act~I boss defeat receipt; a zero health counter alone is insufficient. Defeating the Heart is not required.
\par\end{samepage}

\noindent\textbf{Task progress (TP) and evaluation.} The registered four-act rule allocates 40 points to map depth, 30 to the
Act~I--III bosses, 5 to the Act~IV approach, 15 to the Heart encounter, and
10 to surviving native Heart victory. For an encounter, let $d$ be the net
fraction of its fixed health pool depleted and $k$ its native-defeat indicator.
Its credited fraction is $b=0.8d+0.2k$. With Act~I--III boss encounters $\mathcal{B}$, map depth $D\in[0,45]$, approach
credit $a_4\in[0,5]$, and Heart-victory indicator $H$, the component sum is
\begin{equation}
P_{\mathrm{Spire}}=40\frac{D}{45}
 +\sum_{j\in\mathcal{B}}w_jb_j+a_4+15b_H+10H.
\end{equation}

The Act~I, II, and III boss weights are 5, 10, and 15. Ascension~20 splits the
Act~III allocation across two encounters at 7.5 points each. A completed
non-boss map row contributes one depth unit; the current unfinished combat
contributes $0.8d$. Depth follows the reached native map row, so a legal skipped
row is not treated as a missing visit. Act~IV assigns one point each to the
campfire and shop and three to the Shield/Spear encounter. Verified Heart
victory closes the score to 100 regardless of remaining player health.
Completing Act~III without the Heart yields 70.

A private Java observer records room phases, map rows, monster health pools,
phase transitions, and native battle-completion events. Health restoration
reduces unfinished damage credit; splitting and revival retain bounded phase
pools rather than allowing repeated damage to accumulate indefinitely. The
reducer checks encounter order, permits only one unfinished ordinary combat,
and validates Heart completion against native Heart defeat with a living
player. For example, entering the
Heart after completing the approach and removing half its health gives
$75+15(0.8\times0.5)=81$ points before victory.

\subsection{Into the Breach}
\label{sec:scoring-itb}

\begin{samepage}
\noindent\textbf{Task completion (TC).} Success requires a finished, survived mission with every native objective met. Merely surviving or earning a high partial progress score is insufficient.
\par\end{samepage}

\noindent\textbf{Task progress (TP) and evaluation.} Let $q$ be the fraction of required enemy turns actually resolved, $g$ the
remaining pre-reward grid divided by the initial grid (capped at one), $o$ the
task-specific objective fraction, and $m$ the fraction of the original three
mechs still alive. The reported rubric score is
\begin{equation}
P_{\mathrm{ITB}}=
\begin{cases}
q(60g+30o+10m), & \text{remaining grid}>0,\\
0, & \text{remaining grid}=0.
\end{cases}
\end{equation}

For ordinary objectives, $o$ uses earned native objective rewards divided by
their possible rewards. Special reducers use kills divided by the mission's
kill target, blocked spawns divided by three, or acid kills divided by four,
all capped at one. Dam and boss objectives combine net health depletion with
native destruction or defeat, using the same 80\% damage and 20\% completion
split, and combine this with the other mission objective. The dam mission weights
these two fractions by their native reward budgets; the boss mission weights
them equally. Waste disposal equally weights its native objective fraction
and the fraction of initial mountains destroyed. 

The Lua observer reads the mission and board state, counts completed enemy
resolutions, and captures the final state before mission rewards can refill
the grid. It records objective denominators, kills, blocked spawns, boss or dam
health, and mech survival on the current reset branch. The evaluator verifies
the frozen deployment, squad, difficulty, and turn limit. This rules out
credit from an untouched board or a prematurely ended turn. The implementation
also records a passive-baseline-normalized diagnostic; the task progress reported here is
the component sum above, not that auxiliary normalization.

\subsection{Kingdom Rush Frontiers}
\label{sec:scoring-kingdom}

\begin{samepage}
\noindent\textbf{Task completion (TC).} Success requires the native victory event, positive remaining lives, completed waves, and a reconciled spawn ledger.
\par\end{samepage}

\noindent\textbf{Task progress (TP) and evaluation.} For each original wave group $i$, let $d_i$ be the net health depletion of its
registered enemy lineages divided by their full health budget, including
required later forms. Let $\bar d$ be the average over all wave groups, $b$
the boss health-depletion fraction when present, $W$ native victory, and $L$
the remaining lives out of the initial 20. In the formula below, $\bar d$
and $b$ are set to one on verified victory. The score is
\begin{equation}
P_{\mathrm{KRF}}=
\begin{cases}
70\bar d+W(20+L/2), & \text{no boss},\\
50\bar d+20b+W(20+L/2), & \text{boss}.
\end{cases}
\end{equation}

The Lua event collector records native spawns, health changes, deaths,
transformations, transfers, and leaks. Before play, the evaluator derives
fixed wave denominators from the original spawn definitions and enemy
health templates. Unspawned enemies remain in those denominators. A parent
and its death-spawned children share one finite lineage, while tunnel transfers
preserve identity. Healing reduces net credit, and repeated damage or actor
reinsertion cannot create a new health budget. Multi-phase bosses use
phase-specific pools, including Dracula's revival and Umbra's pieces.

Victory closes wave and boss
progress to their allocated maxima, but preserved-life credit remains
proportional to $L$. Thus, a completed defense with fewer than 20 lives can
be successful without receiving a progress score of 100. The life-loss ledger is checked
against the final native counter, and leaked or disappearing enemies require
explicit native provenance.

\subsection{Terraria}
\label{sec:scoring-terraria}

\begin{samepage}
\noindent\textbf{Task completion (TC).} Success requires all task-specific conditions in the ``Success and evidence requirements'' column of Table~\ref{tab:terraria-scoring-detail}.
\par\end{samepage}

\noindent\textbf{Task progress (TP) and evaluation.} The twelve \emph{Terraria} tasks follow the construction procedure in
Section~\ref{sec:appendix-tasks}. Their objectives cover distinct outcomes,
so evaluation uses task-specific milestones rather than a universal
exploration or inventory score.

Terraria's twelve tasks require different outcomes, so each has its own
component formula and success predicate. Table~\ref{tab:terraria-scoring-detail}
lists all twelve. The common design is to credit the requested outcome or its
causal production stages, rather than generic play time, collected items, or
unrelated kills. Current-state requirements and completed historical stages
are distinguished explicitly: a house must remain valid, whereas ore already
consumed by a valid crafting chain can retain its mining-stage credit.

The C\# observer records native mining, pickup, crafting, item use, fishing,
shop, teleportation, switch, invasion, and boss events, together with current
inventory, housing, world, and player state. The reducer checks sequential
event identifiers, tick order, and death/respawn consistency before evaluating
the task. Gold-sword credit uses a conserved production budget: naturally mined
and collected ore supports smelting, and eligible bars support sword crafting.
This is an ordered material-accounting rule, not per-item object taint
tracking. Repeated pickup alone does not create additional eligible material.

Other tasks require dedicated checks. Cave arrival uses a local path witness
that accommodates the player's body and reaches the original sign; geometric
proximity through a wall is insufficient. Wiring credit requires switch-driven
transitions through the four two-light output states under one unchanged
wiring revision. The Eye of Cthulhu task uses a single frozen encounter and one
life: simultaneous boss and player death can yield a damage-based progress score of 100 while
success remains false. The remaining tasks retain the native Softcore respawn
policy, with validity recomputed according to each objective.

\end{multicols}
\begin{table}[t]
\centering
\caption{\textbf{Scoring rules for the twelve Terraria tasks.} Task numbers follow Table~\ref{tab:tasks-composition}. Fractions are clipped to $[0,1]$. Each row specifies the credited outcome and the additional evidence needed to establish success; the observer and validation procedure are described in Sec.~\ref{sec:scoring-terraria}.}
\label{tab:terraria-scoring-detail}
\small
\setlength{\tabcolsep}{4pt}
\renewcommand{\arraystretch}{1.13}
\begin{tabular}{@{}p{0.45cm}>{\raggedright\arraybackslash}p{2.1cm}>{\raggedright\arraybackslash}p{5.55cm}>{\raggedright\arraybackslash}p{8.05cm}@{}}
\toprule
\textbf{ID} & \textbf{Objective} & \textbf{\TPhead{} calculation} & \textbf{Success and evidence requirements} \\
\midrule
1 & Housing & 25 per valid new house (up to two), plus 25 per assigned Guide/Merchant. & Two currently valid new houses in the camp, with both distinct residents alive and assigned. Invalidated rooms lose their current-state credit. \\
2 & Gold sword & $25\min(1,o/32)+25\min(1,b/8)+50s$, for eligible ore $o$, bars $b$, and crafted sword indicator $s$. & Mine and collect 32 natural gold ore, smelt eight eligible bars, craft the sword, and retain it in the hotbar. Ordered material budgets prevent repeated pickup credit. \\
3 & Life crystals & $100\min(1,\Delta H/60)$ for eligible permanent health growth from the initial 100 HP. & Consume naturally mined life crystals to gain 60 permanent HP. Each native use increases maximum HP by 20; temporary healing or repeated pickup does not count. \\
4 & Cave camp & 40 for valid current arrival, plus 60 for confirming the original sign while still validly arrived. & Alive within six tiles, with a body-clear local path to the original sign; open that sign during the current life. The sign identity and text must remain valid. Leaving or dying removes arrival credit. \\
5 & Spelunker potion & 75 for native potion crafting, plus 25 for subsequent underground use. & Craft the target potion and obtain its buff below the native rock layer after crafting. The required bottle station is enforced by the native recipe, without extra station points. \\
6 & Angler quest & 25 for a valid quest-fishing cast, 75 after catching the quest fish, and 100 after delivery. & Native cast, catch, and quest-delivery events must refer to the same day's quest. Water size, depth, quest item, and quest-count increment are checked. \\
7 & Goblin services & 50 for valid Goblin Tinkerer housing, plus 50 for purchasing and retaining Rocket Boots. & The purchase must come from the native Goblin shop; the boots must remain player-owned in inventory, equipment/vanity, or the cursor slot. Both conditions establish success. \\
8 & Happiness & $100\,\mathrm{clip}((p_0-p)/(p_0-0.75),0,1)$ while the Goblin is housed; $p$ is the current native price multiplier. & Reach the 0.75 price floor with the required housed neighbors, underground home and interaction, and native shop confirmation. Partial price improvement can score before the full layout is complete. \\
9 & Pylons & 25 each for a valid forest endpoint, desert endpoint, outbound trip, and return trip. & Both native endpoints must be valid and the recorded pylon teleports must complete an ordered forest-to-desert round trip. Other teleport items do not satisfy the trip. \\
10 & Wiring & 25 per distinct two-light output state demonstrated by valid independent switch transitions. & Demonstrate all four states under the current wiring revision. Each switch must toggle only its assigned light; editing the circuit or inconsistent transitions invalidates the accumulated test sequence. \\
11 & Goblin invasion & $100(M-R)/M$ for initial native invasion size $M$ and remaining invasion progress $R$. & The original invasion must start once and emit its native finished event. Unrelated enemies and repeated loot collection do not change the denominator or credited progress. \\
12 & Eye of Cthulhu & $100(H_0-H)/H_0$ for the frozen initial boss-health pool and remaining health. & One native encounter and one life; success requires the native boss-death event while the player survives. Mutual defeat may retain full damage credit without success. \\
\bottomrule
\end{tabular}
\end{table}

\begin{multicols}{2}

\subsection{Overcooked!~2}
\label{sec:scoring-overcooked}

\begin{samepage}
\noindent\textbf{Task completion (TC).} Success requires both a native round ending and a final net score at or above the one-star threshold. Reaching three stars is not required. A completed one-star round therefore has \TP{} at least 30.
\par\end{samepage}

\noindent\textbf{Task progress (TP) and evaluation.} Let $n$ be native meal points plus tips minus expired-order deductions, and let
$t_1<t_2<t_3<t_4$ be the level's four native score thresholds. A piecewise-linear
function $F$ interpolates the knots $(0,0)$, $(t_1,30)$, $(t_2,60)$,
$(t_3,90)$, and $(t_4,100)$, with negative net scores mapped to zero and values
above $t_4$ capped at 100. If $r$ is the played fraction of the simulation
budget, set to one when the round ends natively, then
\begin{equation}
\begin{aligned}
P_{\mathrm{OC2}}&=rF(n),\\
W_{\mathrm{OC2}}&=\mathbf{1}[\text{native round end}\ \land\ n\ge t_1].
\end{aligned}
\end{equation}

The Unity C\# observer reads the campaign flow controller and team score
monitor directly, including base score, tips, deductions, deliveries, round
state, elapsed frames, and level thresholds. Validation checks that the native
net score equals its three components, the initial counters are zero, and the
scene, one-player/two-chef configuration, and Normal campaign mode match the
registered task. Only the final acknowledged net score is used, so a later
penalty cannot be avoided by selecting an earlier peak.

The fourth threshold is a fixed scoring reference, not a claim that a native
New Game Plus fourth star was earned in Normal mode. Early interruption is
penalized by $r$: a score halfway between the second and third thresholds gives
75 before time adjustment, and 37.5 if only half the simulation budget was
played without a native round ending. This avoids giving full-round credit to
an unfinished prefix.

\subsection{osu!mania}
\label{sec:scoring-osu}

\begin{samepage}
\noindent\textbf{Task completion (TC).} Success requires reaching the native results state without failure, with all required judgement objects accounted for. This condition is distinct from task progress and from the additional 95\%-accuracy diagnostic.
\par\end{samepage}

\noindent\textbf{Task progress (TP) and evaluation.} The native scorer retains osu!'s TotalScore, including its original judgement
and combo rules. The paper reports a separate bounded task progress score based on full-chart accuracy.
For every native judgement object $i$, let $w_i$ be its maximum contribution to
accuracy and $e_i$ its earned contribution, with zero for objects not yet
judged. Then
\begin{equation}
P_{\mathrm{mania}}=100\frac{\sum_i e_i}{\sum_i w_i},
\qquad 0\le e_i\le w_i.
\end{equation}

Before gameplay, the C\# observer enumerates the complete native hit-object
hierarchy, including nested objects, and obtains weights from the native
scoring functions. Objects that do not affect accuracy have zero weight.
During play, each judgement records a unique object identifier and its earned
weight. The Python evaluator checks sequence continuity, rejects duplicate
judgements, and reconciles object-level sums with the native aggregate score
counters. The full-chart denominator is fixed before any input; the accuracy
of a short played prefix is therefore not mistaken for full-chart performance.

For example, earning 90\% of the available
weight over the first half of the chart and none thereafter yields a progress score of 45 when
that prefix contains half the full-chart weight. No completion bonus or
benchmark-specific combo multiplier is added to this accuracy measure.

\subsection{art of rally}
\label{sec:scoring-rally}

\begin{samepage}
\noindent\textbf{Task completion (TC).} Success requires the native finished flag without terminal damage.
\par\end{samepage}

\noindent\textbf{Task progress (TP) and evaluation.} The reported task progress is $100r$, where $r$ is the best valid forward route fraction
reached during the episode; a valid finish sets $r=1$. The native score retained
alongside it is effective speed. With measured route length $L$ in meters,
native time $t$ including penalties, simulation budget $T$, and valid-finish
indicator $W$, the native score is
\begin{equation}
v_{\mathrm{eff}}=\frac{Lr}{t_{\mathrm{charged}}},\qquad
 t_{\mathrm{charged}}=
 \begin{cases}t,&W=1,\\\max(t,T),&W=0.\end{cases}
\end{equation}

The Unity observer freezes the native waypoint route and computes its arc
length from the car's initial projection to the finish. At each valid sample,
it projects the car only onto segments adjacent to the native current waypoint,
preventing a nearby parallel road from contributing unrelated progress.
Samples during automatic reset or out-of-bounds recovery are excluded. The
initial projection is subtracted so that the standing start earns no progress,
and only the best valid fraction is retained rather than accumulating repeated
forward and backward travel.

Native time
already contains recovery penalties, so they are not added a second time. An
unfinished run uses the budget floor in the denominator, preventing early
termination from improving speed merely by shortening the measured interval.
Task progress and effective speed answer different questions: the former measures route
coverage, while the latter additionally reflects elapsed native time and
penalties. They need not rank runs identically.

\section{Per-Task Results and Aggregation}
\label{sec:appendix-results}

Tables~\ref{tab:pertask-baba-is-you}--\ref{tab:pertask-art-of-rally}
report the per-task results underlying the NAL--GSH comparison in
Section~\ref{sec:main-results}. Task numbers follow the catalogue in
Section~\ref{sec:appendix-tasks}. A given number identifies the same
objective in both settings within a game.

\subsection{Reading the Per-Task Tables}

Each task cell reports mean \TP{} across three attempts on the 0--100 scale.
Bold indicates that \emph{all three attempts} satisfy the native success
predicate; it does not mark the highest score in a column.
The final two columns report game-level \TC{} (\%) and mean \TP{}.
\TC{} counts successful attempts, including successes on tasks that were
not completed in all three attempts. It therefore cannot be reconstructed
by counting bold cells alone.

Completion and progress measure different outcomes. In \emph{Slay the Spire},
completion requires defeating the Act~I boss, whereas progress measures the
four-act run. An agent can therefore complete the benchmark objective with
a progress score well below 100. The separate scoring and success rules
for all games are given in Section~\ref{sec:appendix-scoring}.

A numerical zero denotes no credited progress at the displayed precision.
It is not a marker for a missing evaluation. The tables report the final
task results; intermediate incomplete exports are not part of the
aggregation protocol below.

\subsection{Aggregation Across Attempts, Tasks, and Games}

Let $p_{mghir}\in[0,100]$ and $c_{mghir}\in\{0,1\}$ denote progress and
success for model $m$, game $g$, setting $h$, task $i$, and attempt
$r\in\{1,2,3\}$. Task-level means are
\begin{equation}
\bar p_{mghi}=\frac{1}{3}\sum_{r=1}^{3}p_{mghir},\qquad
\bar c_{mghi}=\frac{1}{3}\sum_{r=1}^{3}c_{mghir}.
\end{equation}
For the $n_g$ tasks in game $g$, the reported game-level metrics are
\begin{align}
\TP_{mgh}&=\frac{1}{n_g}\sum_{i=1}^{n_g}\bar p_{mghi},\\
\TC_{mgh}&=\frac{100}{n_g}\sum_{i=1}^{n_g}\bar c_{mghi}.
\end{align}
Dimension-level metrics average their constituent games equally. Overall
metrics average all nine games equally, so games with more tasks do not
receive greater weight. Overall is not the unweighted mean of the four
dimension scores, because the dimensions contain different numbers of games.

\end{multicols}
\begin{table}[H]
\centering
\caption{\textbf{Per-task results on Baba Is You.} Each task cell is mean \TP{} over three attempts. Bold indicates success in all three attempts. The last two columns give \TC{} (\%) across attempts and mean \TP{} for the game. Task indices follow Section~\ref{sec:appendix-tasks}; aggregation is defined in Section~\ref{sec:appendix-results}.}
\label{tab:pertask-baba-is-you}
\scriptsize
\setlength{\tabcolsep}{0pt}
\renewcommand{\arraystretch}{1.08}
\begin{tabular*}{\textwidth}{@{\extracolsep{\fill}}p{2.7cm}*{12}{C{0.62cm}}*{2}{>{\columncolor{overallbg}}C{0.68cm}}@{}}
\toprule
\textbf{Model} & \textbf{1} & \textbf{2} & \textbf{3} & \textbf{4} & \textbf{5} & \textbf{6} & \textbf{7} & \textbf{8} & \textbf{9} & \textbf{10} & \textbf{11} & \textbf{12} & \cellcolor{overallbg}\TChead{} & \cellcolor{overallbg}\TPhead{} \\
\midrule
\blockrow{15}{Naive Agent Loop (NAL)}
\mlogo{gemini.png}{Gemini-4-Argon} & \suc{100.0} & \suc{100.0} & 0.0 & 0.0 & 0.0 & \suc{100.0} & \suc{100.0} & 0.0 & \suc{100.0} & \suc{100.0} & \suc{100.0} & \suc{100.0} & 66.7 & 66.7 \\
\mlogo{gpt.png}{GPT-6-Luna} & 0.0 & 0.0 & 0.0 & 0.0 & 0.0 & 0.0 & 0.0 & 0.0 & 0.0 & 0.0 & 0.0 & 30.0 & 0.0 & 2.5 \\
\mlogo{claude.png}{Claude-Opus-5.5} & \suc{100.0} & \suc{100.0} & 0.0 & 0.0 & 0.0 & \suc{100.0} & \suc{100.0} & 0.0 & 0.0 & \suc{100.0} & \suc{100.0} & \suc{100.0} & 58.3 & 58.3 \\
\mlogo{qwen.png}{Qwen3.8-Max} & 0.0 & 0.0 & 0.0 & 0.0 & 0.0 & 0.0 & 25.0 & 0.0 & 0.0 & 0.0 & 0.0 & 50.0 & 0.0 & 6.2 \\
\mlogo{Kimi.png}{Kimi-K3} & 0.0 & 0.0 & 0.0 & 0.0 & 0.0 & 0.0 & 25.0 & 0.0 & 0.0 & 0.0 & 0.0 & 0.0 & 0.0 & 2.1 \\
\mlogo{glm.png}{GLM-5.3-Flash} & 0.0 & 0.0 & 0.0 & 0.0 & 0.0 & 0.0 & 25.0 & 0.0 & 0.0 & 0.0 & 0.0 & 50.0 & 0.0 & 6.2 \\
\mlogo{minimax.png}{MiniMax-M3} & 0.0 & 0.0 & 0.0 & 0.0 & 0.0 & 0.0 & 25.0 & 0.0 & 0.0 & 0.0 & 0.0 & 30.0 & 0.0 & 4.6 \\
\bottomrule
\end{tabular*}
\end{table}

\begin{table}[H]
\centering
\caption{\textbf{Per-task results on Portal.} Each task cell is mean \TP{} over three attempts. Bold indicates success in all three attempts. The last two columns give \TC{} (\%) across attempts and mean \TP{} for the game. Task indices follow Section~\ref{sec:appendix-tasks}; aggregation is defined in Section~\ref{sec:appendix-results}.}
\label{tab:pertask-portal}
\scriptsize
\setlength{\tabcolsep}{0pt}
\renewcommand{\arraystretch}{1.08}
\begin{tabular*}{\textwidth}{@{\extracolsep{\fill}}p{2.7cm}*{14}{C{0.62cm}}*{2}{>{\columncolor{overallbg}}C{0.68cm}}@{}}
\toprule
\textbf{Model} & \textbf{1} & \textbf{2} & \textbf{3} & \textbf{4} & \textbf{5} & \textbf{6} & \textbf{7} & \textbf{8} & \textbf{9} & \textbf{10} & \textbf{11} & \textbf{12} & \textbf{13} & \textbf{14} & \cellcolor{overallbg}\TChead{} & \cellcolor{overallbg}\TPhead{} \\
\midrule
\blockrow{17}{Naive Agent Loop (NAL)}
\mlogo{gemini.png}{Gemini-4-Argon} & 50.0 & 40.0 & \suc{100.0} & 40.0 & 50.0 & 50.0 & 40.0 & 20.0 & 30.0 & 30.0 & 25.0 & 5.0 & 10.0 & 10.0 & 7.1 & 35.7 \\
\mlogo{gpt.png}{GPT-6-Luna} & 15.0 & 10.0 & 10.0 & 10.0 & 10.0 & 10.0 & 10.0 & 10.0 & 5.0 & 10.0 & 0.0 & 0.0 & 10.0 & 5.0 & 0.0 & 8.2 \\
\mlogo{claude.png}{Claude-Opus-5.5} & 15.0 & 10.0 & 30.0 & 10.0 & 10.0 & 10.0 & 10.0 & 10.0 & 30.0 & 10.0 & 10.0 & 5.0 & 10.0 & 10.0 & 0.0 & 12.9 \\
\mlogo{qwen.png}{Qwen3.8-Max} & 0.0 & 0.0 & 0.0 & 10.0 & 10.0 & 10.0 & 10.0 & 10.0 & 0.0 & 0.0 & 0.0 & 0.0 & 5.0 & 5.0 & 0.0 & 4.3 \\
\mlogo{Kimi.png}{Kimi-K3} & 15.0 & 10.0 & 10.0 & 10.0 & 10.0 & 10.0 & 10.0 & 10.0 & 10.0 & 10.0 & 10.0 & 5.0 & 10.0 & 10.0 & 0.0 & 10.0 \\
\mlogo{glm.png}{GLM-5.3-Flash} & 50.0 & 10.0 & 10.0 & 10.0 & 10.0 & 10.0 & 10.0 & 10.0 & 0.0 & 0.0 & 10.0 & 0.0 & 5.0 & 10.0 & 0.0 & 10.4 \\
\mlogo{minimax.png}{MiniMax-M3} & 50.0 & 10.0 & 10.0 & 30.0 & 10.0 & 10.0 & 10.0 & 10.0 & 10.0 & 10.0 & 10.0 & 0.0 & 10.0 & 10.0 & 0.0 & 13.6 \\
\bottomrule
\end{tabular*}
\end{table}

\begin{table}[H]
\centering
\caption{\textbf{Per-task results on Slay the Spire.} Each task cell is mean \TP{} over three attempts. Bold indicates success in all three attempts. The last two columns give \TC{} (\%) across attempts and mean \TP{} for the game. Task indices follow Section~\ref{sec:appendix-tasks}; aggregation is defined in Section~\ref{sec:appendix-results}.}
\label{tab:pertask-spire}
\scriptsize
\setlength{\tabcolsep}{0pt}
\renewcommand{\arraystretch}{1.08}
\begin{tabular*}{\textwidth}{@{\extracolsep{\fill}}p{2.7cm}*{12}{C{0.62cm}}*{2}{>{\columncolor{overallbg}}C{0.68cm}}@{}}
\toprule
\textbf{Model} & \textbf{1} & \textbf{2} & \textbf{3} & \textbf{4} & \textbf{5} & \textbf{6} & \textbf{7} & \textbf{8} & \textbf{9} & \textbf{10} & \textbf{11} & \textbf{12} & \cellcolor{overallbg}\TChead{} & \cellcolor{overallbg}\TPhead{} \\
\midrule
\blockrow{15}{Naive Agent Loop (NAL)}
\mlogo{gemini.png}{Gemini-4-Argon} & \suc{47.0} & \suc{23.3} & \suc{19.8} & 15.2 & \suc{53.5} & \suc{19.6} & \suc{100.0} & \suc{24.2} & \suc{37.7} & \suc{35.6} & \suc{30.3} & 11.8 & 83.3 & 34.8 \\
\mlogo{gpt.png}{GPT-6-Luna} & \suc{20.1} & 12.2 & 13.3 & 16.5 & 4.8 & 4.9 & 8.6 & 6.0 & 5.6 & 5.9 & 5.8 & 8.3 & 8.3 & 9.3 \\
\mlogo{claude.png}{Claude-Opus-5.5} & \suc{46.8} & \suc{34.0} & \suc{27.4} & \suc{30.2} & \suc{30.1} & \suc{24.1} & 16.3 & \suc{30.3} & 16.3 & \suc{49.7} & 10.8 & 4.9 & 66.7 & 26.7 \\
\mlogo{qwen.png}{Qwen3.8-Max} & \suc{24.0} & 16.7 & 17.1 & \suc{24.1} & 17.3 & 16.1 & \suc{35.2} & 15.5 & 16.4 & 15.5 & 9.3 & 8.7 & 25.0 & 18.0 \\
\mlogo{Kimi.png}{Kimi-K3} & \suc{23.2} & \suc{22.4} & \suc{24.1} & \suc{28.6} & 11.6 & \suc{24.0} & 17.1 & 16.7 & 6.8 & 14.9 & 15.9 & 8.5 & 41.7 & 17.8 \\
\mlogo{glm.png}{GLM-5.3-Flash} & \suc{31.7} & \suc{24.1} & \suc{24.8} & \suc{28.5} & 16.9 & 6.9 & 16.8 & \suc{24.4} & 16.8 & 14.6 & 15.4 & 16.1 & 41.7 & 19.8 \\
\mlogo{minimax.png}{MiniMax-M3} & 16.8 & 6.7 & 8.3 & \suc{24.1} & 16.1 & 10.1 & 17.3 & 6.7 & 4.9 & 5.5 & 10.9 & 6.7 & 8.3 & 11.2 \\
\bottomrule
\end{tabular*}
\end{table}

\begin{table}[H]
\centering
\caption{\textbf{Per-task results on Into the Breach.} Each task cell is mean \TP{} over three attempts. Bold indicates success in all three attempts. The last two columns give \TC{} (\%) across attempts and mean \TP{} for the game. Task indices follow Section~\ref{sec:appendix-tasks}; aggregation is defined in Section~\ref{sec:appendix-results}.}
\label{tab:pertask-into-the-breach}
\scriptsize
\setlength{\tabcolsep}{0pt}
\renewcommand{\arraystretch}{1.08}
\begin{tabular*}{\textwidth}{@{\extracolsep{\fill}}p{2.7cm}*{18}{C{0.62cm}}*{2}{>{\columncolor{overallbg}}C{0.68cm}}@{}}
\toprule
\textbf{Model} & \textbf{1} & \textbf{2} & \textbf{3} & \textbf{4} & \textbf{5} & \textbf{6} & \textbf{7} & \textbf{8} & \textbf{9} & \textbf{10} & \textbf{11} & \textbf{12} & \textbf{13} & \textbf{14} & \textbf{15} & \textbf{16} & \textbf{17} & \textbf{18} & \cellcolor{overallbg}\TChead{} & \cellcolor{overallbg}\TPhead{} \\
\midrule
\blockrow{21}{Naive Agent Loop (NAL)}
\mlogo{gemini.png}{Gemini-4-Argon} & \suc{50.2} & \suc{76.0} & 0.0 & \suc{88.0} & \suc{27.2} & \suc{69.7} & 0.0 & 0.0 & \suc{66.0} & \suc{100.0} & 0.0 & \suc{85.0} & \suc{60.7} & \suc{32.0} & \suc{100.0} & \suc{28.7} & \suc{37.0} & \suc{81.7} & 77.8 & 50.1 \\
\mlogo{gpt.png}{GPT-6-Luna} & 0.0 & \suc{30.3} & 0.0 & 0.0 & \suc{36.8} & 0.0 & 0.0 & 0.0 & 0.0 & 0.0 & 0.0 & 0.0 & 0.0 & 0.0 & 0.0 & 0.0 & 0.0 & \suc{24.0} & 16.7 & 5.1 \\
\mlogo{claude.png}{Claude-Opus-5.5} & \suc{38.2} & \suc{34.0} & 0.0 & \suc{80.4} & \suc{35.0} & \suc{34.0} & 26.5 & 0.0 & \suc{90.0} & \suc{88.0} & 0.0 & \suc{64.0} & 0.0 & 0.0 & \suc{58.0} & \suc{18.7} & \suc{58.0} & \suc{34.0} & 66.7 & 36.6 \\
\mlogo{qwen.png}{Qwen3.8-Max} & 0.0 & 0.0 & \suc{49.0} & 0.0 & 14.5 & 0.0 & 0.0 & 0.0 & \suc{58.0} & \suc{76.0} & 0.0 & \suc{60.7} & 0.0 & 0.0 & 0.0 & \suc{22.0} & 0.0 & \suc{22.0} & 33.3 & 16.8 \\
\mlogo{Kimi.png}{Kimi-K3} & 0.0 & \suc{18.7} & \suc{12.0} & \suc{68.5} & 0.0 & 0.0 & 0.0 & 0.0 & \suc{34.0} & 0.0 & 0.0 & 0.0 & 0.0 & 0.0 & \suc{54.7} & 0.0 & 0.0 & \suc{34.0} & 33.3 & 12.3 \\
\mlogo{glm.png}{GLM-5.3-Flash} & 0.0 & 16.5 & 0.0 & \suc{55.5} & 11.0 & \suc{15.3} & 0.0 & 0.0 & 0.0 & 0.0 & 0.0 & 0.0 & 23.4 & 0.0 & 21.2 & 9.3 & 0.0 & \suc{34.0} & 16.7 & 10.3 \\
\mlogo{minimax.png}{MiniMax-M3} & 17.5 & 31.8 & 0.0 & 8.8 & 0.0 & 0.0 & 0.0 & 0.0 & 14.5 & 0.0 & 12.2 & 0.0 & 0.0 & 7.7 & 0.0 & 14.5 & 28.8 & 0.0 & 0.0 & 7.5 \\
\bottomrule
\end{tabular*}
\end{table}

\begin{table}[H]
\centering
\caption{\textbf{Per-task results on Kingdom Rush Frontiers.} Each task cell is mean \TP{} over three attempts. Bold indicates success in all three attempts. The last two columns give \TC{} (\%) across attempts and mean \TP{} for the game. Task indices follow Section~\ref{sec:appendix-tasks}; aggregation is defined in Section~\ref{sec:appendix-results}.}
\label{tab:pertask-kingdom-rush-frontiers}
\scriptsize
\setlength{\tabcolsep}{0pt}
\renewcommand{\arraystretch}{1.08}
\begin{tabular*}{\textwidth}{@{\extracolsep{\fill}}p{2.7cm}*{16}{C{0.62cm}}*{2}{>{\columncolor{overallbg}}C{0.68cm}}@{}}
\toprule
\textbf{Model} & \textbf{1} & \textbf{2} & \textbf{3} & \textbf{4} & \textbf{5} & \textbf{6} & \textbf{7} & \textbf{8} & \textbf{9} & \textbf{10} & \textbf{11} & \textbf{12} & \textbf{13} & \textbf{14} & \textbf{15} & \textbf{16} & \cellcolor{overallbg}\TChead{} & \cellcolor{overallbg}\TPhead{} \\
\midrule
\blockrow{19}{Naive Agent Loop (NAL)}
\mlogo{gemini.png}{Gemini-4-Argon} & \suc{100.0} & 32.0 & \suc{92.5} & 53.8 & 68.3 & 21.9 & \suc{91.5} & 4.0 & 7.3 & 10.3 & \suc{100.0} & \suc{100.0} & 21.6 & \suc{98.5} & \suc{95.0} & \suc{99.5} & 50.0 & 62.3 \\
\mlogo{gpt.png}{GPT-6-Luna} & 24.1 & 18.6 & 37.3 & 17.2 & 26.4 & 17.9 & 21.5 & 2.3 & 15.6 & 5.1 & \suc{92.0} & \suc{90.5} & 22.2 & 59.2 & 66.4 & 54.7 & 12.5 & 35.7 \\
\mlogo{claude.png}{Claude-Opus-5.5} & \suc{97.0} & 42.6 & \suc{94.0} & 68.1 & 68.0 & 41.5 & 45.1 & 8.4 & 60.4 & 23.8 & \suc{100.0} & \suc{94.0} & 30.2 & \suc{99.5} & \suc{100.0} & \suc{95.5} & 43.8 & 66.8 \\
\mlogo{qwen.png}{Qwen3.8-Max} & 41.0 & 6.4 & 32.3 & 33.4 & 24.5 & 8.4 & 8.4 & 5.5 & 12.4 & 5.7 & 47.0 & 62.5 & 40.9 & 51.6 & 41.8 & 49.4 & 0.0 & 29.4 \\
\mlogo{Kimi.png}{Kimi-K3} & 16.7 & 18.6 & 25.3 & 11.8 & 22.8 & 9.7 & 32.3 & 2.8 & 9.8 & 1.8 & 45.7 & 37.9 & 8.2 & 41.7 & 15.2 & 8.0 & 0.0 & 19.3 \\
\mlogo{glm.png}{GLM-5.3-Flash} & 20.5 & 7.0 & 11.0 & 10.4 & 35.4 & 3.2 & 18.8 & 1.4 & 8.6 & 3.1 & 40.3 & 44.9 & 17.3 & 36.4 & 49.7 & 43.6 & 0.0 & 22.0 \\
\mlogo{minimax.png}{MiniMax-M3} & 40.8 & 27.4 & 33.1 & 27.9 & 24.5 & 13.9 & 8.1 & 4.2 & 10.9 & 8.2 & 52.4 & 53.0 & 21.8 & 31.3 & 49.4 & 58.4 & 0.0 & 29.1 \\
\bottomrule
\end{tabular*}
\end{table}

\begin{table}[H]
\centering
\caption{\textbf{Per-task results on Terraria.} Each task cell is mean \TP{} over three attempts. Bold indicates success in all three attempts. The last two columns give \TC{} (\%) across attempts and mean \TP{} for the game. Task indices follow Section~\ref{sec:appendix-tasks}; aggregation is defined in Section~\ref{sec:appendix-results}.}
\label{tab:pertask-terraria}
\scriptsize
\setlength{\tabcolsep}{0pt}
\renewcommand{\arraystretch}{1.08}
\begin{tabular*}{\textwidth}{@{\extracolsep{\fill}}p{2.7cm}*{12}{C{0.62cm}}*{2}{>{\columncolor{overallbg}}C{0.68cm}}@{}}
\toprule
\textbf{Model} & \textbf{1} & \textbf{2} & \textbf{3} & \textbf{4} & \textbf{5} & \textbf{6} & \textbf{7} & \textbf{8} & \textbf{9} & \textbf{10} & \textbf{11} & \textbf{12} & \cellcolor{overallbg}\TChead{} & \cellcolor{overallbg}\TPhead{} \\
\midrule
\blockrow{15}{Naive Agent Loop (NAL)}
\mlogo{gemini.png}{Gemini-4-Argon} & \suc{100.0} & \suc{100.0} & 66.7 & 0.0 & \suc{100.0} & \suc{100.0} & \suc{100.0} & \suc{100.0} & 25.0 & \suc{100.0} & 6.7 & 38.1 & 58.3 & 69.7 \\
\mlogo{gpt.png}{GPT-6-Luna} & 0.0 & 0.0 & 33.3 & 0.0 & 0.0 & \suc{100.0} & 50.0 & 0.0 & 0.0 & 0.0 & 30.0 & 2.1 & 8.3 & 17.9 \\
\mlogo{claude.png}{Claude-Opus-5.5} & 50.0 & 25.0 & 33.3 & 0.0 & 0.0 & \suc{100.0} & \suc{100.0} & 0.0 & 0.0 & 50.0 & 21.7 & 78.6 & 16.7 & 38.2 \\
\mlogo{qwen.png}{Qwen3.8-Max} & 50.0 & 25.0 & 66.7 & \suc{100.0} & 0.0 & \suc{100.0} & \suc{100.0} & 0.0 & 25.0 & \suc{100.0} & 24.2 & 5.1 & 33.3 & 49.7 \\
\mlogo{Kimi.png}{Kimi-K3} & 0.0 & 14.8 & 66.7 & 0.0 & 75.0 & \suc{100.0} & 50.0 & 0.0 & 25.0 & \suc{100.0} & 34.2 & 8.0 & 16.7 & 39.5 \\
\mlogo{glm.png}{GLM-5.3-Flash} & 0.0 & 9.4 & 33.3 & 0.0 & 75.0 & \suc{100.0} & 50.0 & 0.0 & 25.0 & \suc{100.0} & 17.5 & 11.0 & 16.7 & 35.1 \\
\mlogo{minimax.png}{MiniMax-M3} & 0.0 & 11.7 & 66.7 & 0.0 & 0.0 & 25.0 & 50.0 & 0.0 & 0.0 & 0.0 & 4.2 & 9.4 & 0.0 & 13.9 \\
\bottomrule
\end{tabular*}
\end{table}

\begin{table}[H]
\centering
\caption{\textbf{Per-task results on Overcooked!~2.} Each task cell is mean \TP{} over three attempts. Bold indicates success in all three attempts. The last two columns give \TC{} (\%) across attempts and mean \TP{} for the game. Task indices follow Section~\ref{sec:appendix-tasks}; aggregation is defined in Section~\ref{sec:appendix-results}.}
\label{tab:pertask-overcooked2}
\scriptsize
\setlength{\tabcolsep}{0pt}
\renewcommand{\arraystretch}{1.08}
\begin{tabular*}{\textwidth}{@{\extracolsep{\fill}}p{2.7cm}*{18}{C{0.62cm}}*{2}{>{\columncolor{overallbg}}C{0.68cm}}@{}}
\toprule
\textbf{Model} & \textbf{1} & \textbf{2} & \textbf{3} & \textbf{4} & \textbf{5} & \textbf{6} & \textbf{7} & \textbf{8} & \textbf{9} & \textbf{10} & \textbf{11} & \textbf{12} & \textbf{13} & \textbf{14} & \textbf{15} & \textbf{16} & \textbf{17} & \textbf{18} & \cellcolor{overallbg}\TChead{} & \cellcolor{overallbg}\TPhead{} \\
\midrule
\blockrow{21}{Naive Agent Loop (NAL)}
\mlogo{gemini.png}{Gemini-4-Argon} & \suc{90.4} & 24.4 & \suc{51.8} & 1.2 & 0.0 & 0.0 & 0.0 & 0.0 & 9.9 & 0.0 & 0.0 & 0.0 & 0.0 & 0.0 & 0.0 & 0.0 & 4.9 & 0.0 & 11.1 & 10.1 \\
\mlogo{gpt.png}{GPT-6-Luna} & 0.0 & 0.0 & 0.0 & 0.0 & 0.0 & 0.0 & 0.0 & 0.0 & 0.0 & 0.0 & 0.0 & 0.0 & 0.0 & 0.0 & 0.0 & 0.0 & 0.0 & 0.0 & 0.0 & 0.0 \\
\mlogo{claude.png}{Claude-Opus-5.5} & 21.0 & 0.0 & 0.0 & 0.0 & 0.0 & 0.0 & 0.0 & 3.5 & 0.0 & 0.0 & 0.0 & 0.0 & 0.0 & 0.0 & 0.0 & 0.0 & 0.0 & 0.0 & 0.0 & 1.4 \\
\mlogo{qwen.png}{Qwen3.8-Max} & 0.0 & 0.0 & 0.0 & 0.0 & 0.0 & 0.0 & 0.0 & 0.0 & 0.0 & 0.0 & 0.0 & 0.0 & 0.0 & 0.0 & 0.0 & 0.0 & 0.0 & 0.0 & 0.0 & 0.0 \\
\mlogo{Kimi.png}{Kimi-K3} & 0.0 & 0.0 & 0.0 & 0.0 & 0.0 & 0.0 & 0.0 & 0.0 & 0.0 & 0.0 & 0.0 & 0.0 & 0.0 & 0.0 & 0.0 & 0.0 & 0.0 & 0.0 & 0.0 & 0.0 \\
\mlogo{glm.png}{GLM-5.3-Flash} & 0.0 & 0.0 & 0.0 & 0.0 & 0.0 & 0.0 & 0.0 & 0.0 & 0.0 & 0.0 & 0.0 & 0.0 & 0.0 & 0.0 & 0.0 & 0.0 & 0.0 & 0.0 & 0.0 & 0.0 \\
\mlogo{minimax.png}{MiniMax-M3} & 0.0 & 0.0 & 0.0 & 0.0 & 0.0 & 0.0 & 0.0 & 0.0 & 0.0 & 0.0 & 0.0 & 0.0 & 0.0 & 0.0 & 0.0 & 0.0 & 0.0 & 0.0 & 0.0 & 0.0 \\
\bottomrule
\end{tabular*}
\end{table}

\begin{table}[H]
\centering
\caption{\textbf{Per-task results on osu!mania.} Each task cell is mean \TP{} over three attempts. Bold indicates success in all three attempts. The last two columns give \TC{} (\%) across attempts and mean \TP{} for the game. Task indices follow Section~\ref{sec:appendix-tasks}; aggregation is defined in Section~\ref{sec:appendix-results}.}
\label{tab:pertask-osu}
\scriptsize
\setlength{\tabcolsep}{0pt}
\renewcommand{\arraystretch}{1.08}
\begin{tabular*}{\textwidth}{@{\extracolsep{\fill}}p{2.7cm}*{12}{C{0.62cm}}*{2}{>{\columncolor{overallbg}}C{0.68cm}}@{}}
\toprule
\textbf{Model} & \textbf{1} & \textbf{2} & \textbf{3} & \textbf{4} & \textbf{5} & \textbf{6} & \textbf{7} & \textbf{8} & \textbf{9} & \textbf{10} & \textbf{11} & \textbf{12} & \cellcolor{overallbg}\TChead{} & \cellcolor{overallbg}\TPhead{} \\
\midrule
\blockrow{15}{Naive Agent Loop (NAL)}
\mlogo{gemini.png}{Gemini-4-Argon} & 11.6 & 23.2 & 26.5 & \suc{90.0} & 1.6 & 35.2 & 12.9 & 2.7 & 1.5 & 10.1 & 12.7 & 73.1 & 8.3 & 25.1 \\
\mlogo{gpt.png}{GPT-6-Luna} & 3.6 & 3.5 & 4.6 & 3.8 & 3.8 & 2.6 & 9.0 & 1.8 & 2.0 & 2.4 & 5.1 & 7.8 & 0.0 & 4.2 \\
\mlogo{claude.png}{Claude-Opus-5.5} & 35.1 & \suc{93.8} & \suc{83.2} & \suc{98.2} & 18.2 & \suc{95.2} & \suc{93.4} & \suc{88.4} & 11.9 & 3.9 & 11.9 & 30.0 & 50.0 & 55.3 \\
\mlogo{qwen.png}{Qwen3.8-Max} & \suc{96.6} & \suc{94.3} & \suc{89.2} & \suc{94.6} & \suc{91.9} & \suc{95.2} & \suc{82.9} & 14.0 & 0.0 & 0.4 & 60.0 & \suc{88.9} & 66.7 & 67.3 \\
\mlogo{Kimi.png}{Kimi-K3} & \suc{96.0} & \suc{82.1} & \suc{84.2} & \suc{91.0} & 9.5 & \suc{94.1} & 17.0 & 12.5 & \suc{84.0} & 26.9 & 41.7 & 61.9 & 50.0 & 58.4 \\
\mlogo{glm.png}{GLM-5.3-Flash} & \suc{80.2} & 11.4 & 29.7 & 67.8 & 5.7 & 8.5 & \suc{84.1} & 2.1 & 0.6 & 0.2 & 9.5 & 8.0 & 16.7 & 25.7 \\
\mlogo{minimax.png}{MiniMax-M3} & 0.4 & 44.9 & 3.0 & \suc{83.9} & 54.6 & \suc{80.8} & \suc{76.2} & 4.3 & 0.4 & 2.9 & 6.6 & 68.8 & 25.0 & 35.6 \\
\bottomrule
\end{tabular*}
\end{table}

\begin{table}[H]
\centering
\caption{\textbf{Per-task results on art of rally.} Each task cell is mean \TP{} over three attempts. Bold indicates success in all three attempts. The last two columns give \TC{} (\%) across attempts and mean \TP{} for the game. Task indices follow Section~\ref{sec:appendix-tasks}; aggregation is defined in Section~\ref{sec:appendix-results}.}
\label{tab:pertask-art-of-rally}
\scriptsize
\setlength{\tabcolsep}{0pt}
\renewcommand{\arraystretch}{1.08}
\begin{tabular*}{\textwidth}{@{\extracolsep{\fill}}p{2.7cm}*{16}{C{0.62cm}}*{2}{>{\columncolor{overallbg}}C{0.68cm}}@{}}
\toprule
\textbf{Model} & \textbf{1} & \textbf{2} & \textbf{3} & \textbf{4} & \textbf{5} & \textbf{6} & \textbf{7} & \textbf{8} & \textbf{9} & \textbf{10} & \textbf{11} & \textbf{12} & \textbf{13} & \textbf{14} & \textbf{15} & \textbf{16} & \cellcolor{overallbg}\TChead{} & \cellcolor{overallbg}\TPhead{} \\
\midrule
\blockrow{19}{Naive Agent Loop (NAL)}
\mlogo{gemini.png}{Gemini-4-Argon} & 69.8 & 79.4 & 64.7 & \suc{100.0} & 73.8 & 63.9 & 63.9 & 52.9 & 79.9 & \suc{100.0} & 67.8 & 86.0 & 93.8 & \suc{100.0} & \suc{100.0} & 83.5 & 25.0 & 80.0 \\
\mlogo{gpt.png}{GPT-6-Luna} & 37.9 & 11.1 & 22.2 & 46.5 & 30.1 & 8.5 & 8.1 & 28.6 & 44.7 & 33.5 & 12.2 & 10.4 & 51.7 & 54.9 & 56.0 & 57.1 & 0.0 & 32.1 \\
\mlogo{claude.png}{Claude-Opus-5.5} & 47.8 & 48.9 & 77.9 & 73.2 & 58.5 & 46.7 & 17.3 & 36.0 & 69.0 & 78.8 & 47.3 & 57.0 & 55.3 & \suc{100.0} & \suc{99.9} & 83.3 & 12.5 & 62.3 \\
\mlogo{qwen.png}{Qwen3.8-Max} & 35.7 & 37.8 & 34.4 & 48.8 & 41.0 & 12.5 & 3.2 & 31.4 & 34.1 & 46.2 & 30.0 & 41.7 & 37.3 & 48.4 & 64.3 & 42.0 & 0.0 & 36.8 \\
\mlogo{Kimi.png}{Kimi-K3} & 26.6 & 43.7 & 32.6 & 18.9 & 27.5 & 12.0 & 8.2 & 28.9 & 36.6 & 23.2 & 9.6 & 29.6 & 28.2 & 19.4 & 24.8 & 31.9 & 0.0 & 25.1 \\
\mlogo{glm.png}{GLM-5.3-Flash} & 36.7 & 23.0 & 23.9 & 36.7 & 27.3 & 10.0 & 5.9 & 12.3 & 36.0 & 23.4 & 39.0 & 18.7 & 51.1 & 52.6 & 34.9 & 22.3 & 0.0 & 28.4 \\
\mlogo{minimax.png}{MiniMax-M3} & 21.5 & 36.4 & 34.9 & 39.0 & 40.1 & 13.6 & 13.5 & 42.7 & 40.2 & 53.6 & 42.3 & 25.0 & 47.4 & 56.9 & 47.6 & 49.8 & 0.0 & 37.8 \\
\bottomrule
\end{tabular*}
\end{table}

\begin{multicols}{2}

\section{Comparison with the VISTA Harness}
\label{sec:appendix-harness-compare}

This section expands the VISTA comparison in Section~\ref{sec:harness-analysis}.
The same five models are evaluated on the 130-task catalogue with VISTA
and GSH. Each task is run three times, and results are averaged as defined
in Section~\ref{sec:appendix-results}. Table~\ref{tab:harness-compare}
reports mean progress by game; Tables~\ref{tab:compare-baba-is-you}--\ref{tab:compare-art-of-rally}
provide the corresponding per-task results. The model-level averages in Section~\ref{sec:harness-analysis} weight all 130
tasks equally. The Overall scores in Section~\ref{sec:appendix-results}
instead weight the nine games equally. 

\subsection{Comparison Protocol}

Task objectives, initial states, and execution budgets are matched across
the two harnesses. Reasoning-effort settings are also matched within each
model. 

Table~\ref{tab:harness-compare} and the per-task comparison tables cover the full catalogue.

\subsection{Output Cost and Efficiency}

Section~\ref{sec:efficiency} defines output cost and efficiency in
Eqs.~\ref{eq:output-cost}--\ref{eq:output-efficiency}. The ratio of totals
weights episode-level token costs by decision count, including reported
reasoning tokens. The comparison set and dimension-level calculation are
specified below for reproducibility.

A model--task cell enters $\mathcal{S}$ only when both harnesses have
scored results and reported token usage, since an episode without reported
usage has no measurable per-decision cost. Progress and cost use the same
comparison set. Progress over this set can differ from the full-catalogue means
of the same five models in Table~\ref{tab:harness-compare}; that table and the
per-task comparison tables provide the full-catalogue results.

For a capability dimension, we first average its games' progress values
and cost values separately, then compute their ratio. We do not average
the game-level efficiency ratios. This matches the dimension-level analysis
in Section~\ref{sec:harness-analysis}.

\subsection{Interpreting Efficiency Differences}

The metric relates achieved progress to output tokens per decision.
It does not measure total episode tokens, input-token cost, elapsed time,
or monetary cost. A higher value can accompany either shorter decisions
or a sufficiently large increase in progress.

The per-model breakdown on \emph{Baba Is You} illustrates this distinction.
GSH increases output cost per decision for
GPT-6-Luna ($2.0\times$), Kimi-K3 ($2.7\times$), and Claude-Opus-5.5
($1.45\times$). It reduces this cost for GLM-5.3-Flash ($0.72\times$)
and Qwen3.8-27B ($0.09\times$), while output efficiency increases for
all five models.

Relative efficiency gains are sensitive to low baseline progress.
Four models score only 2.1--2.5 with VISTA on this game.
Claude-Opus-5.5 provides a comparison farther from zero: progress rises
from 45.8 to 84.6 with approximately 45\% more output per decision,
and efficiency rises from 10.0 to 12.7. Thus, pooled token savings should
not be interpreted as a uniform reduction for every model and game.

\end{multicols}
\begin{table}[H]
\centering
\caption{\textbf{VISTA and GSH across games.} Mean \TP{} for the same five models on the full task catalogue, after averaging three attempts per task. Task counts appear in parentheses. Game-level means weight tasks equally; overall means weight the nine games equally.}
\label{tab:harness-compare}
\scriptsize
\setlength{\tabcolsep}{0pt}
\renewcommand{\arraystretch}{1.08}
\begin{tabular*}{\textwidth}{@{\extracolsep{\fill}}p{2.4cm}*{9}{C{1.45cm}}@{}}
\toprule
\textbf{Model} & \hd{\textbf{Baba}\\\scriptsize(12)} & \hd{\textbf{Portal}\\\scriptsize(14)} & \hd{\textbf{Spire}\\\scriptsize(12)} & \hd{\textbf{ITB}\\\scriptsize(18)} & \hd{\textbf{KRF}\\\scriptsize(16)} & \hd{\textbf{Terraria}\\\scriptsize(12)} & \hd{\textbf{Overcooked}\\\scriptsize(18)} & \hd{\textbf{osu!mania}\\\scriptsize(12)} & \hd{\textbf{Rally}\\\scriptsize(16)} \\
\midrule
\blockrow{10}{VISTA harness}
\mlogo{gpt.png}{GPT-6-Luna} & 2.1 & 10.0 & 10.1 & 3.8 & 20.7 & 16.7 & 0.0 & 3.7 & 36.2 \\
\mlogo{claude.png}{Claude-Opus-5.5} & 45.8 & 7.5 & 21.7 & 23.8 & 43.1 & 63.5 & 1.9 & 62.3 & 49.7 \\
\mlogo{Kimi.png}{Kimi-K3} & 2.1 & 12.1 & 8.6 & 4.6 & 12.5 & 19.2 & 0.0 & 37.0 & 35.7 \\
\mlogo{glm.png}{GLM-5.3-Flash} & 2.1 & 3.6 & 6.3 & 0.6 & 0.5 & 8.1 & 0.0 & 28.0 & 28.2 \\
\mlogo{qwen.png}{Qwen3.8-27B} & 2.5 & 2.1 & 8.8 & 2.1 & 19.3 & 11.7 & 0.0 & 7.0 & 34.4 \\
\midrule
\blockrow{10}{GameStationHarness}
\mlogo{gpt.png}{GPT-6-Luna} & 20.0 & 12.5 & 18.7 & 23.2 & 46.4 & 35.9 & 1.9 & 40.8 & 26.0 \\
\mlogo{claude.png}{Claude-Opus-5.5} & 84.6 & 27.1 & 32.4 & 45.5 & 76.5 & 82.7 & 12.2 & 88.0 & 67.9 \\
\mlogo{Kimi.png}{Kimi-K3} & 31.2 & 9.6 & 15.8 & 11.7 & 29.1 & 38.9 & 1.0 & 32.0 & 37.4 \\
\mlogo{glm.png}{GLM-5.3-Flash} & 11.7 & 10.7 & 17.6 & 16.8 & 52.3 & 50.8 & 0.0 & 32.2 & 28.3 \\
\mlogo{qwen.png}{Qwen3.8-27B} & 6.2 & 6.1 & 10.8 & 14.2 & 29.0 & 29.4 & 0.0 & 7.6 & 27.0 \\
\bottomrule
\end{tabular*}
\end{table}

\begin{table}[H]
\centering
\caption{\textbf{Per-task harness comparison on Baba Is You.} Mean \TP{} over three attempts; bold marks success in all three. Final columns: \TC{} (\%) and mean \TP{}. Task indices follow Section~\ref{sec:appendix-tasks}; aggregation follows Section~\ref{sec:appendix-results}.}
\label{tab:compare-baba-is-you}
\scriptsize
\setlength{\tabcolsep}{0pt}
\renewcommand{\arraystretch}{1.08}
\begin{tabular*}{\textwidth}{@{\extracolsep{\fill}}p{2.7cm}*{12}{C{0.62cm}}*{2}{>{\columncolor{overallbg}}C{0.68cm}}@{}}
\toprule
\textbf{Model} & \textbf{1} & \textbf{2} & \textbf{3} & \textbf{4} & \textbf{5} & \textbf{6} & \textbf{7} & \textbf{8} & \textbf{9} & \textbf{10} & \textbf{11} & \textbf{12} & \cellcolor{overallbg}\TChead{} & \cellcolor{overallbg}\TPhead{} \\
\midrule
\blockrow{15}{VISTA harness}
\mlogo{gpt.png}{GPT-6-Luna} & 0.0 & 0.0 & 0.0 & 0.0 & 0.0 & 0.0 & 25.0 & 0.0 & 0.0 & 0.0 & 0.0 & 0.0 & 0.0 & 2.1 \\
\mlogo{claude.png}{Claude-Opus-5.5} & \suc{100.0} & \suc{100.0} & 0.0 & 0.0 & 0.0 & \suc{100.0} & \suc{100.0} & 0.0 & 0.0 & \suc{100.0} & 0.0 & 50.0 & 41.7 & 45.8 \\
\mlogo{Kimi.png}{Kimi-K3} & 0.0 & 0.0 & 0.0 & 0.0 & 0.0 & 0.0 & 25.0 & 0.0 & 0.0 & 0.0 & 0.0 & 0.0 & 0.0 & 2.1 \\
\mlogo{glm.png}{GLM-5.3-Flash} & 0.0 & 0.0 & 0.0 & 0.0 & 0.0 & 0.0 & 25.0 & 0.0 & 0.0 & 0.0 & 0.0 & 0.0 & 0.0 & 2.1 \\
\mlogo{qwen.png}{Qwen3.8-27B} & 0.0 & 0.0 & 0.0 & 0.0 & 0.0 & 0.0 & 0.0 & 0.0 & 0.0 & 0.0 & 0.0 & 30.0 & 0.0 & 2.5 \\
\midrule
\blockrow{15}{GameStationHarness}
\mlogo{gpt.png}{GPT-6-Luna} & 40.0 & 15.0 & 0.0 & 15.0 & 0.0 & 0.0 & \suc{100.0} & 0.0 & 20.0 & 0.0 & 0.0 & 50.0 & 8.3 & 20.0 \\
\mlogo{claude.png}{Claude-Opus-5.5} & \suc{100.0} & \suc{100.0} & \suc{100.0} & 15.0 & \suc{100.0} & \suc{100.0} & \suc{100.0} & 0.0 & \suc{100.0} & \suc{100.0} & \suc{100.0} & \suc{100.0} & 83.3 & 84.6 \\
\mlogo{Kimi.png}{Kimi-K3} & \suc{100.0} & \suc{100.0} & 0.0 & 15.0 & 0.0 & 30.0 & \suc{100.0} & 0.0 & 0.0 & 0.0 & 0.0 & 30.0 & 25.0 & 31.2 \\
\mlogo{glm.png}{GLM-5.3-Flash} & 40.0 & 0.0 & 0.0 & 0.0 & 0.0 & 0.0 & \suc{100.0} & 0.0 & 0.0 & 0.0 & 0.0 & 0.0 & 8.3 & 11.7 \\
\mlogo{qwen.png}{Qwen3.8-27B} & 0.0 & 0.0 & 0.0 & 0.0 & 0.0 & 0.0 & 25.0 & 0.0 & 0.0 & 0.0 & 0.0 & 50.0 & 0.0 & 6.2 \\
\bottomrule
\end{tabular*}
\end{table}

\begin{table}[H]
\centering
\caption{\textbf{Per-task harness comparison on Portal.} Mean \TP{} over three attempts; bold marks success in all three. Final columns: \TC{} (\%) and mean \TP{}. Task indices follow Section~\ref{sec:appendix-tasks}; aggregation follows Section~\ref{sec:appendix-results}.}
\label{tab:compare-portal}
\scriptsize
\setlength{\tabcolsep}{0pt}
\renewcommand{\arraystretch}{1.08}
\begin{tabular*}{\textwidth}{@{\extracolsep{\fill}}p{2.7cm}*{14}{C{0.62cm}}*{2}{>{\columncolor{overallbg}}C{0.68cm}}@{}}
\toprule
\textbf{Model} & \textbf{1} & \textbf{2} & \textbf{3} & \textbf{4} & \textbf{5} & \textbf{6} & \textbf{7} & \textbf{8} & \textbf{9} & \textbf{10} & \textbf{11} & \textbf{12} & \textbf{13} & \textbf{14} & \cellcolor{overallbg}\TChead{} & \cellcolor{overallbg}\TPhead{} \\
\midrule
\blockrow{17}{VISTA harness}
\mlogo{gpt.png}{GPT-6-Luna} & 50.0 & 10.0 & 10.0 & 10.0 & 10.0 & 10.0 & 10.0 & 0.0 & 10.0 & 10.0 & 0.0 & 0.0 & 5.0 & 5.0 & 0.0 & 10.0 \\
\mlogo{claude.png}{Claude-Opus-5.5} & 50.0 & 10.0 & 10.0 & 0.0 & 10.0 & 10.0 & 5.0 & 0.0 & 5.0 & 0.0 & 0.0 & 0.0 & 5.0 & 0.0 & 0.0 & 7.5 \\
\mlogo{Kimi.png}{Kimi-K3} & 50.0 & 10.0 & 10.0 & 10.0 & 10.0 & 10.0 & 10.0 & 10.0 & 10.0 & 10.0 & 10.0 & 0.0 & 10.0 & 10.0 & 0.0 & 12.1 \\
\mlogo{glm.png}{GLM-5.3-Flash} & 0.0 & 0.0 & 10.0 & 0.0 & 10.0 & 10.0 & 5.0 & 5.0 & 5.0 & 5.0 & 0.0 & 0.0 & 0.0 & 0.0 & 0.0 & 3.6 \\
\mlogo{qwen.png}{Qwen3.8-27B} & 5.0 & 0.0 & 0.0 & 0.0 & 10.0 & 5.0 & 10.0 & 0.0 & 0.0 & 0.0 & 0.0 & 0.0 & 0.0 & 0.0 & 0.0 & 2.1 \\
\midrule
\blockrow{17}{GameStationHarness}
\mlogo{gpt.png}{GPT-6-Luna} & 50.0 & 10.0 & 10.0 & 10.0 & 10.0 & 10.0 & 10.0 & 10.0 & 10.0 & 10.0 & 10.0 & 5.0 & 10.0 & 10.0 & 0.0 & 12.5 \\
\mlogo{claude.png}{Claude-Opus-5.5} & 70.0 & 10.0 & 70.0 & 30.0 & 50.0 & 10.0 & 40.0 & 20.0 & 30.0 & 10.0 & 15.0 & 5.0 & 10.0 & 10.0 & 0.0 & 27.1 \\
\mlogo{Kimi.png}{Kimi-K3} & 15.0 & 10.0 & 10.0 & 10.0 & 10.0 & 10.0 & 10.0 & 10.0 & 10.0 & 10.0 & 10.0 & 0.0 & 10.0 & 10.0 & 0.0 & 9.6 \\
\mlogo{glm.png}{GLM-5.3-Flash} & 50.0 & 10.0 & 10.0 & 10.0 & 10.0 & 10.0 & 10.0 & 10.0 & 10.0 & 0.0 & 10.0 & 0.0 & 10.0 & 0.0 & 0.0 & 10.7 \\
\mlogo{qwen.png}{Qwen3.8-27B} & 5.0 & 0.0 & 10.0 & 10.0 & 10.0 & 10.0 & 5.0 & 0.0 & 10.0 & 5.0 & 10.0 & 0.0 & 5.0 & 5.0 & 0.0 & 6.1 \\
\bottomrule
\end{tabular*}
\end{table}

\begin{table}[H]
\centering
\caption{\textbf{Per-task harness comparison on Slay the Spire.} Mean \TP{} over three attempts; bold marks success in all three. Final columns: \TC{} (\%) and mean \TP{}. Task indices follow Section~\ref{sec:appendix-tasks}; aggregation follows Section~\ref{sec:appendix-results}.}
\label{tab:compare-spire}
\scriptsize
\setlength{\tabcolsep}{0pt}
\renewcommand{\arraystretch}{1.08}
\begin{tabular*}{\textwidth}{@{\extracolsep{\fill}}p{2.7cm}*{12}{C{0.62cm}}*{2}{>{\columncolor{overallbg}}C{0.68cm}}@{}}
\toprule
\textbf{Model} & \textbf{1} & \textbf{2} & \textbf{3} & \textbf{4} & \textbf{5} & \textbf{6} & \textbf{7} & \textbf{8} & \textbf{9} & \textbf{10} & \textbf{11} & \textbf{12} & \cellcolor{overallbg}\TChead{} & \cellcolor{overallbg}\TPhead{} \\
\midrule
\blockrow{15}{VISTA harness}
\mlogo{gpt.png}{GPT-6-Luna} & 15.2 & 5.1 & 8.4 & 21.3 & 15.9 & 10.1 & 16.0 & 5.1 & 8.3 & 5.4 & 5.9 & 4.7 & 0.0 & 10.1 \\
\mlogo{claude.png}{Claude-Opus-5.5} & 30.3 & 19.6 & 23.9 & 34.7 & 36.9 & 15.6 & 34.6 & 16.1 & 16.1 & 16.2 & 10.9 & 5.0 & 0.0 & 21.7 \\
\mlogo{Kimi.png}{Kimi-K3} & 13.3 & 13.3 & 9.8 & 16.3 & 8.3 & 2.0 & 8.9 & 8.5 & 6.7 & 6.0 & 4.4 & 5.9 & 0.0 & 8.6 \\
\mlogo{glm.png}{GLM-5.3-Flash} & 5.3 & 2.9 & 5.3 & 13.3 & 8.7 & 9.8 & 5.5 & 8.3 & 3.2 & 5.3 & 5.3 & 2.7 & 0.0 & 6.3 \\
\mlogo{qwen.png}{Qwen3.8-27B} & 6.0 & 15.5 & 4.9 & 16.6 & 8.3 & 8.3 & 10.7 & 13.3 & 8.5 & 5.3 & 4.8 & 3.0 & 0.0 & 8.8 \\
\midrule
\blockrow{15}{GameStationHarness}
\mlogo{gpt.png}{GPT-6-Luna} & \suc{34.2} & \suc{28.6} & 16.1 & \suc{30.4} & \suc{24.0} & 10.2 & \suc{30.2} & 5.1 & 8.6 & 6.6 & 13.7 & 16.4 & 41.7 & 18.7 \\
\mlogo{claude.png}{Claude-Opus-5.5} & \suc{38.4} & \suc{57.0} & \suc{24.3} & \suc{35.7} & \suc{25.2} & \suc{27.5} & \suc{62.7} & \suc{51.9} & 17.1 & 16.5 & 16.5 & 15.9 & 66.7 & 32.4 \\
\mlogo{Kimi.png}{Kimi-K3} & \suc{28.1} & 11.9 & 6.8 & \suc{35.3} & 6.4 & \suc{24.7} & \suc{28.6} & 8.7 & 8.3 & 5.0 & 6.9 & \suc{18.8} & 41.7 & 15.8 \\
\mlogo{glm.png}{GLM-5.3-Flash} & 0.0 & 11.8 & \suc{23.9} & \suc{28.6} & 17.1 & 16.3 & \suc{34.4} & 13.9 & 15.4 & 16.4 & 16.7 & 16.4 & 25.0 & 17.6 \\
\mlogo{qwen.png}{Qwen3.8-27B} & \suc{20.4} & 14.6 & 4.8 & 15.8 & 9.2 & 9.4 & 15.1 & 14.3 & 4.7 & 9.2 & 10.2 & 1.5 & 8.3 & 10.8 \\
\bottomrule
\end{tabular*}
\end{table}

\begin{table}[H]
\centering
\caption{\textbf{Per-task harness comparison on Into the Breach.} Mean \TP{} over three attempts; bold marks success in all three. Final columns: \TC{} (\%) and mean \TP{}. Task indices follow Section~\ref{sec:appendix-tasks}; aggregation follows Section~\ref{sec:appendix-results}.}
\label{tab:compare-into-the-breach}
\scriptsize
\setlength{\tabcolsep}{0pt}
\renewcommand{\arraystretch}{1.08}
\begin{tabular*}{\textwidth}{@{\extracolsep{\fill}}p{2.7cm}*{18}{C{0.62cm}}*{2}{>{\columncolor{overallbg}}C{0.68cm}}@{}}
\toprule
\textbf{Model} & \textbf{1} & \textbf{2} & \textbf{3} & \textbf{4} & \textbf{5} & \textbf{6} & \textbf{7} & \textbf{8} & \textbf{9} & \textbf{10} & \textbf{11} & \textbf{12} & \textbf{13} & \textbf{14} & \textbf{15} & \textbf{16} & \textbf{17} & \textbf{18} & \cellcolor{overallbg}\TChead{} & \cellcolor{overallbg}\TPhead{} \\
\midrule
\blockrow{21}{VISTA harness}
\mlogo{gpt.png}{GPT-6-Luna} & 0.0 & 0.0 & 0.0 & 0.0 & 0.0 & 0.0 & 0.0 & 0.0 & 0.0 & 25.6 & 0.0 & 0.0 & 0.0 & 10.7 & 0.0 & 14.5 & 18.2 & 0.0 & 0.0 & 3.8 \\
\mlogo{claude.png}{Claude-Opus-5.5} & 6.0 & \suc{42.7} & 0.0 & \suc{65.0} & 0.0 & 0.0 & 0.0 & \suc{15.3} & \suc{46.0} & \suc{59.7} & 0.0 & \suc{57.7} & 0.0 & 0.0 & \suc{30.7} & \suc{15.3} & 17.0 & \suc{73.0} & 50.0 & 23.8 \\
\mlogo{Kimi.png}{Kimi-K3} & 0.0 & 0.0 & 0.0 & 0.0 & 0.0 & 0.0 & 9.8 & 13.0 & 0.0 & 0.0 & 0.0 & 0.0 & 0.0 & 0.0 & 17.5 & 0.0 & 0.0 & \suc{42.7} & 5.6 & 4.6 \\
\mlogo{glm.png}{GLM-5.3-Flash} & 0.0 & 0.0 & 0.0 & 0.0 & 10.7 & 0.0 & 0.0 & 0.0 & 0.0 & 0.0 & 0.0 & 0.0 & 0.0 & 0.0 & 0.0 & 0.0 & 0.0 & 0.0 & 0.0 & 0.6 \\
\mlogo{qwen.png}{Qwen3.8-27B} & 0.0 & 0.0 & 0.0 & 0.0 & 0.0 & 0.0 & 0.0 & 0.0 & 0.0 & 0.0 & 0.0 & 0.0 & 0.0 & 0.0 & 19.7 & 0.0 & 17.4 & 0.0 & 0.0 & 2.1 \\
\midrule
\blockrow{21}{GameStationHarness}
\mlogo{gpt.png}{GPT-6-Luna} & 0.0 & \suc{45.3} & \suc{15.3} & \suc{80.4} & 0.0 & 0.0 & 7.0 & 0.0 & \suc{42.7} & \suc{44.4} & 0.0 & \suc{42.3} & \suc{45.3} & \suc{18.7} & \suc{45.7} & 0.0 & 0.0 & \suc{30.7} & 55.6 & 23.2 \\
\mlogo{claude.png}{Claude-Opus-5.5} & 0.0 & \suc{48.7} & \suc{36.0} & \suc{68.5} & \suc{41.9} & \suc{75.7} & \suc{54.7} & \suc{64.0} & \suc{54.7} & \suc{88.0} & \suc{37.0} & \suc{72.7} & 0.0 & 0.0 & \suc{34.0} & \suc{48.7} & \suc{49.0} & \suc{46.0} & 83.3 & 45.5 \\
\bottomrule
\end{tabular*}
\end{table}

\begin{table}[H]
\centering
\caption{\textbf{Per-task harness comparison on Kingdom Rush Frontiers.} Mean \TP{} over three attempts; bold marks success in all three. Final columns: \TC{} (\%) and mean \TP{}. Task indices follow Section~\ref{sec:appendix-tasks}; aggregation follows Section~\ref{sec:appendix-results}.}
\label{tab:compare-kingdom-rush-frontiers}
\scriptsize
\setlength{\tabcolsep}{0pt}
\renewcommand{\arraystretch}{1.08}
\begin{tabular*}{\textwidth}{@{\extracolsep{\fill}}p{2.7cm}*{16}{C{0.62cm}}*{2}{>{\columncolor{overallbg}}C{0.68cm}}@{}}
\toprule
\textbf{Model} & \textbf{1} & \textbf{2} & \textbf{3} & \textbf{4} & \textbf{5} & \textbf{6} & \textbf{7} & \textbf{8} & \textbf{9} & \textbf{10} & \textbf{11} & \textbf{12} & \textbf{13} & \textbf{14} & \textbf{15} & \textbf{16} & \cellcolor{overallbg}\TChead{} & \cellcolor{overallbg}\TPhead{} \\
\midrule
\blockrow{19}{VISTA harness}
\mlogo{gpt.png}{GPT-6-Luna} & 20.6 & 11.7 & 15.8 & 18.7 & 11.0 & 6.2 & 18.2 & 4.0 & 9.3 & 5.6 & 38.0 & 45.0 & 20.7 & 39.6 & 34.3 & 32.1 & 0.0 & 20.7 \\
\mlogo{claude.png}{Claude-Opus-5.5} & 56.1 & 38.1 & \suc{93.0} & 37.0 & 25.1 & 11.8 & 30.7 & 7.0 & 24.8 & 9.3 & 40.5 & \suc{96.0} & 6.9 & 68.5 & \suc{97.5} & 48.0 & 18.8 & 43.1 \\
\mlogo{Kimi.png}{Kimi-K3} & 11.8 & 5.0 & 23.2 & 8.6 & 5.9 & 2.8 & 6.5 & 1.8 & 5.9 & 4.8 & 26.2 & 21.0 & 20.5 & 23.5 & 14.0 & 18.7 & 0.0 & 12.5 \\
\mlogo{glm.png}{GLM-5.3-Flash} & 0.0 & 0.0 & 4.7 & 0.9 & 0.0 & 0.0 & 0.0 & 0.0 & 0.0 & 0.0 & 0.0 & 0.0 & 0.0 & 1.6 & 1.4 & 0.1 & 0.0 & 0.5 \\
\mlogo{qwen.png}{Qwen3.8-27B} & 7.7 & 8.2 & 27.9 & 7.3 & 12.8 & 9.7 & 11.7 & 2.9 & 9.5 & 3.8 & 37.7 & 44.7 & 7.0 & 51.0 & 39.3 & 27.2 & 0.0 & 19.3 \\
\midrule
\blockrow{19}{GameStationHarness}
\mlogo{gpt.png}{GPT-6-Luna} & 63.1 & 38.7 & 48.2 & 20.9 & 26.0 & 17.4 & 25.6 & 4.4 & 25.2 & 7.3 & \suc{99.5} & \suc{95.5} & 29.9 & \suc{96.0} & \suc{99.5} & 44.5 & 25.0 & 46.4 \\
\mlogo{claude.png}{Claude-Opus-5.5} & \suc{99.0} & \suc{93.0} & \suc{100.0} & \suc{97.0} & 68.9 & 41.7 & 47.0 & 10.2 & 57.2 & 22.9 & \suc{99.5} & \suc{97.5} & \suc{95.5} & \suc{99.5} & \suc{100.0} & \suc{94.5} & 62.5 & 76.5 \\
\bottomrule
\end{tabular*}
\end{table}

\begin{table}[H]
\centering
\caption{\textbf{Per-task harness comparison on Terraria.} Mean \TP{} over three attempts; bold marks success in all three. Final columns: \TC{} (\%) and mean \TP{}. Task indices follow Section~\ref{sec:appendix-tasks}; aggregation follows Section~\ref{sec:appendix-results}.}
\label{tab:compare-terraria}
\scriptsize
\setlength{\tabcolsep}{0pt}
\renewcommand{\arraystretch}{1.08}
\begin{tabular*}{\textwidth}{@{\extracolsep{\fill}}p{2.7cm}*{12}{C{0.62cm}}*{2}{>{\columncolor{overallbg}}C{0.68cm}}@{}}
\toprule
\textbf{Model} & \textbf{1} & \textbf{2} & \textbf{3} & \textbf{4} & \textbf{5} & \textbf{6} & \textbf{7} & \textbf{8} & \textbf{9} & \textbf{10} & \textbf{11} & \textbf{12} & \cellcolor{overallbg}\TChead{} & \cellcolor{overallbg}\TPhead{} \\
\midrule
\blockrow{15}{VISTA harness}
\mlogo{gpt.png}{GPT-6-Luna} & 0.0 & 0.0 & 0.0 & 0.0 & 0.0 & \suc{100.0} & 50.0 & 0.0 & 25.0 & 0.0 & 24.2 & 0.9 & 8.3 & 16.7 \\
\mlogo{claude.png}{Claude-Opus-5.5} & \suc{100.0} & 0.0 & 33.3 & \suc{100.0} & 75.0 & \suc{100.0} & \suc{100.0} & 0.0 & 25.0 & \suc{100.0} & 35.0 & 93.2 & 41.7 & 63.5 \\
\mlogo{Kimi.png}{Kimi-K3} & 0.0 & 0.0 & 0.0 & 0.0 & 0.0 & 75.0 & 50.0 & 0.0 & 25.0 & 50.0 & 25.8 & 4.9 & 0.0 & 19.2 \\
\mlogo{glm.png}{GLM-5.3-Flash} & 0.0 & 0.0 & 0.0 & 0.0 & 0.0 & 0.0 & 0.0 & 0.0 & 0.0 & 25.0 & 60.8 & 10.8 & 0.0 & 8.1 \\
\mlogo{qwen.png}{Qwen3.8-27B} & 0.0 & 0.0 & 0.0 & 0.0 & 0.0 & 25.0 & 50.0 & 0.0 & 25.0 & 0.0 & 40.8 & 0.0 & 0.0 & 11.7 \\
\midrule
\blockrow{15}{GameStationHarness}
\mlogo{gpt.png}{GPT-6-Luna} & 0.0 & 28.1 & 33.3 & 0.0 & 75.0 & \suc{100.0} & 50.0 & 0.0 & 0.0 & \suc{100.0} & 41.7 & 3.0 & 16.7 & 35.9 \\
\mlogo{claude.png}{Claude-Opus-5.5} & \suc{100.0} & \suc{100.0} & 66.7 & 0.0 & \suc{100.0} & \suc{100.0} & \suc{100.0} & \suc{100.0} & \suc{100.0} & \suc{100.0} & \suc{100.0} & 26.0 & 75.0 & 82.7 \\
\mlogo{Kimi.png}{Kimi-K3} & 0.0 & 46.9 & 66.7 & 0.0 & 75.0 & \suc{100.0} & 50.0 & 0.0 & 0.0 & \suc{100.0} & 15.8 & 12.1 & 16.7 & 38.9 \\
\mlogo{glm.png}{GLM-5.3-Flash} & 0.0 & \suc{100.0} & 33.3 & 0.0 & 75.0 & \suc{100.0} & \suc{100.0} & 0.0 & 0.0 & \suc{100.0} & 92.5 & 8.9 & 33.3 & 50.8 \\
\mlogo{qwen.png}{Qwen3.8-27B} & 0.0 & 12.5 & 33.3 & 0.0 & 0.0 & \suc{100.0} & 50.0 & 0.0 & 0.0 & \suc{100.0} & 42.5 & 14.4 & 16.7 & 29.4 \\
\bottomrule
\end{tabular*}
\end{table}

\begin{table}[H]
\centering
\caption{\textbf{Per-task harness comparison on Overcooked!~2.} Mean \TP{} over three attempts; bold marks success in all three. Final columns: \TC{} (\%) and mean \TP{}. Task indices follow Section~\ref{sec:appendix-tasks}; aggregation follows Section~\ref{sec:appendix-results}.}
\label{tab:compare-overcooked2}
\scriptsize
\setlength{\tabcolsep}{0pt}
\renewcommand{\arraystretch}{1.08}
\begin{tabular*}{\textwidth}{@{\extracolsep{\fill}}p{2.7cm}*{18}{C{0.62cm}}*{2}{>{\columncolor{overallbg}}C{0.68cm}}@{}}
\toprule
\textbf{Model} & \textbf{1} & \textbf{2} & \textbf{3} & \textbf{4} & \textbf{5} & \textbf{6} & \textbf{7} & \textbf{8} & \textbf{9} & \textbf{10} & \textbf{11} & \textbf{12} & \textbf{13} & \textbf{14} & \textbf{15} & \textbf{16} & \textbf{17} & \textbf{18} & \cellcolor{overallbg}\TChead{} & \cellcolor{overallbg}\TPhead{} \\
\midrule
\blockrow{21}{VISTA harness}
\mlogo{gpt.png}{GPT-6-Luna} & 0.0 & 0.0 & 0.0 & 0.0 & 0.0 & 0.0 & 0.0 & 0.0 & 0.0 & 0.0 & 0.0 & 0.0 & 0.0 & 0.0 & 0.0 & 0.0 & 0.0 & 0.0 & 0.0 & 0.0 \\
\mlogo{claude.png}{Claude-Opus-5.5} & \suc{34.9} & 0.0 & 0.0 & 0.0 & 0.0 & 0.0 & 0.0 & 0.0 & 0.0 & 0.0 & 0.0 & 0.0 & 0.0 & 0.0 & 0.0 & 0.0 & 0.0 & 0.0 & 5.6 & 1.9 \\
\mlogo{Kimi.png}{Kimi-K3} & 0.0 & 0.0 & 0.0 & 0.0 & 0.0 & 0.0 & 0.0 & 0.0 & 0.0 & 0.0 & 0.0 & 0.0 & 0.0 & 0.0 & 0.0 & 0.0 & 0.0 & 0.0 & 0.0 & 0.0 \\
\mlogo{glm.png}{GLM-5.3-Flash} & 0.0 & 0.0 & 0.0 & 0.0 & 0.0 & 0.0 & 0.0 & 0.0 & 0.0 & 0.0 & 0.0 & 0.0 & 0.0 & 0.0 & 0.0 & 0.0 & 0.0 & 0.0 & 0.0 & 0.0 \\
\mlogo{qwen.png}{Qwen3.8-27B} & 0.0 & 0.0 & 0.0 & 0.0 & 0.0 & 0.0 & 0.0 & 0.0 & 0.0 & 0.0 & 0.0 & 0.0 & 0.0 & 0.0 & 0.0 & 0.0 & 0.0 & 0.0 & 0.0 & 0.0 \\
\midrule
\blockrow{21}{GameStationHarness}
\mlogo{gpt.png}{GPT-6-Luna} & \suc{34.9} & 0.0 & 0.0 & 0.0 & 0.0 & 0.0 & 0.0 & 0.0 & 0.0 & 0.0 & 0.0 & 0.0 & 0.0 & 0.0 & 0.0 & 0.0 & 0.0 & 0.0 & 5.6 & 1.9 \\
\mlogo{claude.png}{Claude-Opus-5.5} & \suc{90.4} & \suc{45.9} & 0.0 & 0.0 & 0.0 & 0.1 & 11.0 & \suc{40.9} & 14.6 & 12.4 & 4.2 & 0.0 & 0.0 & 0.0 & 0.0 & 0.0 & 0.0 & 0.7 & 16.7 & 12.2 \\
\bottomrule
\end{tabular*}
\end{table}

\begin{table}[H]
\centering
\caption{\textbf{Per-task harness comparison on osu!mania.} Mean \TP{} over three attempts; bold marks success in all three. Final columns: \TC{} (\%) and mean \TP{}. Task indices follow Section~\ref{sec:appendix-tasks}; aggregation follows Section~\ref{sec:appendix-results}.}
\label{tab:compare-osu}
\scriptsize
\setlength{\tabcolsep}{0pt}
\renewcommand{\arraystretch}{1.08}
\begin{tabular*}{\textwidth}{@{\extracolsep{\fill}}p{2.7cm}*{12}{C{0.62cm}}*{2}{>{\columncolor{overallbg}}C{0.68cm}}@{}}
\toprule
\textbf{Model} & \textbf{1} & \textbf{2} & \textbf{3} & \textbf{4} & \textbf{5} & \textbf{6} & \textbf{7} & \textbf{8} & \textbf{9} & \textbf{10} & \textbf{11} & \textbf{12} & \cellcolor{overallbg}\TChead{} & \cellcolor{overallbg}\TPhead{} \\
\midrule
\blockrow{15}{VISTA harness}
\mlogo{gpt.png}{GPT-6-Luna} & 6.2 & 2.1 & 2.0 & 5.9 & 5.6 & 2.4 & 3.6 & 0.9 & 3.4 & 1.5 & 3.0 & 8.0 & 0.0 & 3.7 \\
\mlogo{claude.png}{Claude-Opus-5.5} & \suc{98.1} & 7.8 & 2.3 & \suc{99.1} & \suc{97.5} & \suc{97.2} & \suc{93.3} & \suc{82.1} & \suc{71.1} & 3.0 & 2.1 & \suc{94.0} & 66.7 & 62.3 \\
\mlogo{Kimi.png}{Kimi-K3} & 0.9 & \suc{90.8} & 1.4 & \suc{93.1} & 16.0 & 10.2 & 23.6 & \suc{75.6} & 59.5 & 6.0 & 2.4 & 64.2 & 25.0 & 37.0 \\
\mlogo{glm.png}{GLM-5.3-Flash} & 30.1 & 43.3 & 18.8 & 4.8 & 1.1 & 55.3 & \suc{92.9} & 19.5 & 1.4 & 7.8 & 23.2 & 38.0 & 8.3 & 28.0 \\
\mlogo{qwen.png}{Qwen3.8-27B} & 1.2 & 5.8 & 8.5 & 1.0 & 0.2 & 0.1 & 63.4 & 2.2 & 0.3 & 0.0 & 1.1 & 0.2 & 0.0 & 7.0 \\
\midrule
\blockrow{15}{GameStationHarness}
\mlogo{gpt.png}{GPT-6-Luna} & 11.7 & \suc{73.9} & \suc{74.0} & \suc{81.2} & 3.3 & 40.4 & \suc{71.9} & 10.2 & 5.0 & 1.9 & 29.4 & \suc{87.1} & 41.7 & 40.8 \\
\mlogo{claude.png}{Claude-Opus-5.5} & \suc{94.3} & \suc{93.8} & \suc{87.6} & \suc{98.4} & \suc{93.8} & \suc{92.7} & \suc{97.2} & \suc{79.1} & \suc{83.9} & 81.1 & 61.1 & \suc{92.5} & 83.3 & 88.0 \\
\mlogo{Kimi.png}{Kimi-K3} & \suc{98.5} & 33.7 & 23.8 & 43.6 & 0.8 & 18.8 & 16.3 & 1.8 & \suc{82.3} & 26.6 & 20.3 & 17.7 & 16.7 & 32.0 \\
\mlogo{glm.png}{GLM-5.3-Flash} & 25.0 & 81.5 & 6.5 & \suc{89.2} & 41.5 & 10.3 & 67.0 & 1.1 & 0.0 & 0.6 & 57.9 & 5.7 & 8.3 & 32.2 \\
\mlogo{qwen.png}{Qwen3.8-27B} & 0.1 & 28.0 & 9.9 & 4.6 & 35.4 & 0.7 & 1.8 & 0.2 & 2.2 & 2.4 & 2.3 & 3.7 & 0.0 & 7.6 \\
\bottomrule
\end{tabular*}
\end{table}

\begin{table}[H]
\centering
\caption{\textbf{Per-task harness comparison on art of rally.} Mean \TP{} over three attempts; bold marks success in all three. Final columns: \TC{} (\%) and mean \TP{}. Task indices follow Section~\ref{sec:appendix-tasks}; aggregation follows Section~\ref{sec:appendix-results}.}
\label{tab:compare-art-of-rally}
\scriptsize
\setlength{\tabcolsep}{0pt}
\renewcommand{\arraystretch}{1.08}
\begin{tabular*}{\textwidth}{@{\extracolsep{\fill}}p{2.7cm}*{16}{C{0.62cm}}*{2}{>{\columncolor{overallbg}}C{0.68cm}}@{}}
\toprule
\textbf{Model} & \textbf{1} & \textbf{2} & \textbf{3} & \textbf{4} & \textbf{5} & \textbf{6} & \textbf{7} & \textbf{8} & \textbf{9} & \textbf{10} & \textbf{11} & \textbf{12} & \textbf{13} & \textbf{14} & \textbf{15} & \textbf{16} & \cellcolor{overallbg}\TChead{} & \cellcolor{overallbg}\TPhead{} \\
\midrule
\blockrow{19}{VISTA harness}
\mlogo{gpt.png}{GPT-6-Luna} & 31.5 & 34.9 & 4.8 & 48.9 & 31.9 & 12.1 & 27.6 & 29.7 & 22.8 & 40.1 & 16.9 & 38.9 & 49.6 & 73.9 & 61.1 & 54.7 & 0.0 & 36.2 \\
\mlogo{claude.png}{Claude-Opus-5.5} & 48.7 & 39.5 & 44.6 & 30.6 & 58.5 & 7.0 & 11.8 & 45.9 & 80.8 & 72.6 & 41.4 & 49.4 & 15.7 & \suc{100.0} & \suc{100.0} & 48.6 & 12.5 & 49.7 \\
\mlogo{Kimi.png}{Kimi-K3} & 3.0 & 35.3 & 40.9 & 58.3 & 35.7 & 8.8 & 3.4 & 17.6 & 36.6 & 51.4 & 22.4 & 28.8 & 49.7 & 62.6 & 67.5 & 50.1 & 0.0 & 35.7 \\
\mlogo{glm.png}{GLM-5.3-Flash} & 23.5 & 21.1 & 19.6 & 37.6 & 36.9 & 6.8 & 7.9 & 40.8 & 28.8 & 39.3 & 7.3 & 20.0 & 39.7 & 27.9 & 49.3 & 44.7 & 0.0 & 28.2 \\
\mlogo{qwen.png}{Qwen3.8-27B} & 3.7 & 9.9 & 40.3 & 51.5 & 37.0 & 11.0 & 11.2 & 41.1 & 31.3 & 33.3 & 16.7 & 33.8 & 49.7 & 71.2 & 60.6 & 47.6 & 0.0 & 34.4 \\
\midrule
\blockrow{19}{GameStationHarness}
\mlogo{gpt.png}{GPT-6-Luna} & 10.6 & 13.2 & 23.5 & 19.7 & 24.4 & 15.0 & 8.3 & 17.0 & 37.9 & 30.8 & 20.1 & 16.7 & 31.9 & 54.4 & 66.7 & 26.4 & 0.0 & 26.0 \\
\mlogo{claude.png}{Claude-Opus-5.5} & 60.6 & 56.6 & 50.3 & 65.0 & 48.0 & 28.3 & 56.2 & 71.1 & 74.3 & 93.1 & 66.5 & 75.3 & \suc{99.6} & \suc{100.0} & 66.4 & 74.6 & 12.5 & 67.9 \\
\bottomrule
\end{tabular*}
\end{table}

\begin{multicols}{2}

\section{Prompts Provided to the Agent}
\label{sec:appendix-prompts}

This section reproduces the shared instructions and game-specific prompt
components used by GSH. Each game section includes one recorded task
objective, the gameplay handbook, and the control instructions. The displayed
objective is an example from the catalogue, not the objective for every task
in that game. Other tasks substitute their corresponding objective and
restrictions while using the shared protocol.

Public scoring guidance describes the objective and reward structure.
It does not expose the internal game state used by the evaluator.
Restrictions phrased in terms of a single attempt apply within an episode;
they do not replace the three independent attempts used for evaluation.

\subsection{Shared Instructions}
\label{sec:prompt-shared}

The initial prompt concatenates the task objective, interaction protocol,
gameplay handbook, controls, action-binding instruction, and method
instruction, in that order. The blocks below give the common role,
protocol, action-binding, and method instructions. The subsequent game
sections supply the task objective, handbook, and controls.


\begin{promptbox}{Agent role}
You play video games by looking at the screen and using the tools provided.

\end{promptbox}

\begin{promptbox}{Interaction protocol}
\textbf{You set the pace:}

- The game is paused while you think and while the network is waiting, so inference time does not have to be compensated for. Each game tool performs one physical action, advances its own game time (at most 5000 ms, plus \texttt{observe\_\allowbreak{}after\_\allowbreak{}ms}), and then pauses again.

- You may call several tools in one reply. When the situation is stable and the plan is clear, advance further with a longer action or a \texttt{key\_\allowbreak{}sequence}; when it is tense or the outcome is uncertain, confirm step by step with short actions.

\textbf{You choose the screenshots:}

- A screenshot of the current screen is always returned at the end of an action.

- \texttt{screenshots\_\allowbreak{}at\_\allowbreak{}ms}: to see the screen during an action, give game-time offsets in milliseconds from the start of the action. Screenshots must be at least 50 ms apart, and that far from the action start (0), the input end and the action end. Ones that fall too close are skipped; the action still runs, and the receipt says which were skipped.

- \texttt{observe\_\allowbreak{}after\_\allowbreak{}ms}: after the action ends, let the game run this many more milliseconds (held keys stay as they are at the end of the action, usually released) and then return the current screenshot, with a screenshot taken at the moment the action ended attached as well. Use it to see the result or the animation of a short action such as a click, a key press or a card play, instead of spending a separate wait.

- More screenshots show more, but they also consume context and your image allowance. Take more when you need to measure speed or confirm an animation or a judgement, fewer when things are steady.

\textbf{Image labels:}

- Every image is preceded by a label, for example \texttt{<visual} \texttt{kind="historical"} \texttt{event="3"} \texttt{moment="1"} \texttt{view="screen"} \texttt{size="1280x720">}\texttt{</visual>}.

- kind: current is the present screen; historical is a screenshot taken during an action or earlier; derived is a crop produced by inspect, whose label carries the event, moment and region of the original.

- event is which interaction it was, counting from 0, and moment is which image within that interaction, in game-time order, the last one being the current screen. (event, moment) is the address of that image, and the +ms times in the receipt correspond one to one with the moments.

\textbf{Review and memory tools (they advance no game time, but each call is one model request):}

- inspect: fetch screenshots you already have by (event, moment); you may give a region in original image pixels to crop and enlarge without smoothing, up to 16 images per call, and a question and a label for each image are required.

- history: look at your earlier actions, their receipts and the corresponding event numbers.

- \texttt{GUIDE.md} holds what stays true: the feel of the controls, where things are in the interface, rules, strategies that worked. \texttt{WORKING.md} holds the current plan and position.

- \texttt{write\_\allowbreak{}guide} and \texttt{write\_\allowbreak{}working} write those two files. A write replaces the whole file by default; with \texttt{mode="append"} it is added to the end instead, so you do not have to rewrite everything.

- The current contents of GUIDE and WORKING are supplied at the start of every new context, and within one context what you have written is still in the conversation, so you do not need to read them back.

- When to write, what to write and how much detail to keep are up to you.

\textbf{Context and handoff:}

- The receipt of every game action carries Total game time elapsed and Context: used/limit tokens, and Keys held in games where keys can be held. Models with an image allowance also see Images: used/limit.

- You can call \texttt{save\_\allowbreak{}compact\_\allowbreak{}checkpoint} yourself after any game action to hand off, at the end of a stage for instance, without waiting for the limit. When the token or image limit is reached, the system pauses the game and asks you to hand off.

- After a handoff this conversation ends. The new one has only the task description, the current screenshot, the receipt of the last action, GUIDE and WORKING; your earlier reasoning is not carried over, and the game stays paused throughout. So WORKING must say what the new conversation needs: the current situation, the plan in progress, which keys are held, and the next action.

\end{promptbox}

\begin{promptbox}{Action binding}
REQUEST-BOUND ACTIONS: Do not include \texttt{observation\_\allowbreak{}id} in tool arguments. The harness binds each action to the observation supplied with this request; simulation remains paused while you decide. Late or incomplete replies are discarded. Use the CURRENT image for action coordinates. Physics remains paused during inference. Physical actions use \texttt{duration\_\allowbreak{}ms} or their fixed press/click duration. Input confirmation frames count toward game time. Observation and memory tools advance no time. Inference advances no game time. No structured game state is supplied; read the game from the screenshots.

\end{promptbox}

\begin{promptbox}{How to play}
Work from what the screen shows. Keep a short working theory of how this game behaves and where things stand now, and revise it whenever new screens contradict it.

Before each game action, say in a sentence what you expect to happen. After it, say what actually changed on screen, including anything you did not expect.

Record lasting knowledge (controls, rules, layout, strategies that worked) in \texttt{GUIDE.md}. Use \texttt{WORKING.md} for the current plan and position if that helps you.

\end{promptbox}

When a context handoff occurs, the following instruction accompanies the current screenshot, action result, task history, and saved notes.

\begin{promptbox}{Context recovery}
You are resuming the same game in a fresh context. The handoff did not restart the game or advance it. Check your GUIDE and WORKING notes against the current screen, then carry on.

\end{promptbox}


\subsection{Baba Is You}
\label{sec:prompt-baba-is-you}
\noindent\textbf{Task shown:} A Present for You.

\par\nobreak
\begin{promptbox}{1. Task objective}
Solve the original puzzle using its visible word rules. Undo and same-puzzle restart follow the task rules.

Public task objective: Solve the unchanged original puzzle. Ordinary native win gives 100. Partial credit follows the published dependent solution stages in one coherent native state; undo/restart keep budgets.

Public scoring: 100 on verified ordinary native win; otherwise maximum dependency-satisfied stage sum in one eligible native parent-chain endpoint (0..80).

\end{promptbox}

\begin{promptbox}{2. Gameplay handbook}
This is a Sokoban-like rule puzzle. Word blocks can be pushed, and a valid sentence formed left to right horizontally or top to bottom vertically changes the rules. X IS YOU names what you control; X IS WIN makes that object the thing you must touch to win. Breaking a rule apart changes its effect. Do not treat an object's appearance as a fixed property.

Sentences and turns: AND joins several subjects or properties; X ON Y IS Z applies only to an X on the same cell as a Y. X HAS Y makes X leave a Y behind when a native effect destroys it; X IS Y, where Y is an object name, turns X into Y. TEXT refers to word blocks as a class, so giving TEXT a property affects the word blocks themselves. A cell may hold several stacked things, so read the stacking too and do not assume one object per cell.

Common properties: PUSH can be pushed, STOP blocks, DEFEAT destroys a YOU that touches it, SINK usually makes both things on a cell disappear, HOT destroys MELT on contact, and OPEN and SHUT cancel each other. FLOAT changes which objects on the same cell can touch. SHIFT moves the other objects on its cell along the direction the SHIFT object is facing; conveyor arrows show that direction, it resolves on every board turn, and wait can trigger it too. What actually holds is the rule in force on screen, and several YOU objects can move at once.

Look at each step: which objects are YOU, which sentences are in force, and whether a word block can still be pushed out of a dead end. undo steps the position back one move, and restart asks to replay the same puzzle; if a confirmation box appears, choose NO or YES with the arrow keys and press space (confirm on the hybrid interface) to accept. NO cancels by default and only YES really restarts. Evaluation time and step counters are not reset. An observe that advances no time only takes a new screenshot; it is not a board wait turn.

No fixed solution or hidden rule is provided. The goal is to trigger the native win, not merely to move the character onto a cell that looks like a target.

Looking at the same screen again does not advance or solve anything by itself; work out the rules and the route, then act.

\end{promptbox}

\begin{promptbox}{3. Controls: Baba Is You}
Game controls: \texttt{press\_\allowbreak{}key}(actions) executes an ordered list of \{key, repeat\} actions; repeat defaults to 1 for each item. Example: \texttt{\{"actions":[\{"key":"right",\allowbreak{}"repeat":2\},\allowbreak{}\{"key":"up"\},\allowbreak{}\{"key":"z"\}]\}}. At most 50 total taps after expanding repeats. Arrows move, z undoes, r requests restart, and space confirms the selected menu option or waits one puzzle turn. Each tap holds 2 frames then releases for 4 frames (100 ms at 60 Hz). Only the final screenshot is returned; there is no intermediate feedback or automatic branching. Repeated arrows are attempts, not guaranteed cells travelled: walls and word rules still apply. The restart menu initially selects NO; use down then space for YES, and wait for the original transition animation if needed. wait only advances animation time. Both tracks share this physical tool, with no pathfinding or retries.

\end{promptbox}

\subsection{Portal}
\label{sec:prompt-portal}
\noindent\textbf{Task shown:} Introduction to Momentum.

\par\nobreak
\begin{promptbox}{1. Task objective}
Complete the registered original chamber using its native equipment. Verify movement and portal placement from screenshots.

Public task objective: Complete this original Test Chamber 10: Introduction to Momentum (original, normal difficulty). Begin at the original primary map spawn and retain the native equipment acquisition. Death reloads the same map without resetting evaluation budgets. Native final exit gives 100; the final exit safe side gives 80; other partial credit follows the published native effects.

Public scoring: native final exit: 100; final exit safe side: 80; otherwise max whole living-state milestone sum (0..80)

\end{promptbox}

\begin{promptbox}{2. Gameplay handbook}
Reading the screen: the blue and orange arcs near the centre (640,360) of the 1280x720 screenshot are the portal gun's crosshair. It is fixed at the centre of the screen and turns with the camera; the arcs are not portals in the world, wall decals or route markers. A portal that has actually been placed sticks to a surface in the scene, so its position on screen changes as you turn the camera. After firing, confirm from the portal frame and the view through it, together with the current screenshot and your earlier written records, and do not take the central crosshair as evidence that a portal was created.

Opening portals, jumping and braking all take native physics time. While the game is paused the gun's cooldown and the projectile's flight are paused as well, and thinking or reading screenshots does not let them continue. A very short click may fall inside the cooldown and fire no new portal, so a successful tool call alone does not mean a portal was created. Confirm the colour and the actual position of the portal from the following screenshots before deciding the next action.

Releasing a movement key does not stop you instantly, and in the air you keep your speed. Near an edge, shorten the action window and look at how far you actually moved after releasing; do not read "I pressed no movement this round" as "the character is standing still". Going through a portal changes your facing and the direction of your velocity, so confirm your heading from a new screenshot after you come out. A white wall taking a portal does not mean there is footing below it; identify the platforms you can stand on and the toxic water below first.

Portals can also go on ceilings where the original game allows it, not only on walls and floors. An ordinary landing does no fall damage by itself, but falling into toxic water or another lethal area still kills, so confirm that the landing spot is a solid surface you can stand on.

The above is native mechanics. The position of the portals for this chamber, the route and the solution are not provided.

One shot failing on a given material does not mean the whole wall or floor refuses portals. A portal needs a large enough unbroken flat area, and edges, occlusions and objects already there can make a spot invalid. Look at the current screenshot after this action and judge together with the written records of the last few rounds.

use/E is the same key for picking a cube up and putting it down, and you usually have to be close with the crosshair on the object. Release use/E between two operations before pressing it again; holding it down is not the same as pressing it repeatedly. The indicator line on a button and the lights by a door are the visual cues for the state of a mechanism. An energy ball moves with physics time and can pass through portals, and paused inference does not let it keep flying.

When carrying a cube, first confirm from the grab beam at the gun's muzzle whether the cube moves with your view. Holding an object affects firing, so to place a new portal put the cube down safely, release the interaction key, fire, confirm where the portal went, and then pick the cube up again. Do not take a shot fired while holding a cube as a portal successfully placed.

Buttons usually have to stay pressed. A cube landing on an edge may press one briefly and then slide off, and the character standing on a button can also open a door temporarily. After putting a cube down, step off the button, advance a little game time, and confirm from the button, the lights and the door that it is still pressed. Having opened a door, or having scored progress earlier, does not mean the door is open now.

\end{promptbox}

\begin{promptbox}{3. Controls: Portal}
Game controls: WASD moves, space jumps, ctrl crouches, e picks up/drops. \texttt{move\_\allowbreak{}mouse\_\allowbreak{}relative} uses raw mouse counts: positive dx right, positive dy down, 0.066 degrees/count, each axis -4096..4096. \texttt{click\_\allowbreak{}button} fires at the CURRENT crosshair (left blue/right orange). \texttt{fps\_\allowbreak{}input} combines movement, a one-time relative turn and held firing. enter reloads only after death, preserving task time/deaths.

\end{promptbox}

\subsection{Slay the Spire}
\label{sec:prompt-spire}
\noindent\textbf{Task shown:} The Defect, Ascension 0.

\par\nobreak
The recorded prompt below describes full-run victory and progress. In our evaluation, \TC{} is reached upon defeating the Act~I boss, while \TP{} measures progress across all four acts.

\begin{promptbox}{1. Task objective}
Play the registered original run, choosing cards, targets, paths and rewards yourself. No restart or save reload.

Public task objective: Play the original Slay the Spire as the Defect at Ascension 0. Start at Neow before any choice and climb as far as you can in ONE run. Full victory means defeating the Act 4 Corrupt Heart after the Act 3 boss. All card/relic unlocks and the ending are unlocked. Collect the Ruby, Emerald and Sapphire keys through normal play to enter Act 4. Three-act completion earns 70/100; defeating the Heart earns 100/100. Choose bonuses, combat actions, routes, cards and rewards yourself. Do not abandon, restart, reload or change difficulty. Use only the supplied observations and physical GUI tools; death ends this attempt.

Public scoring: 40 \ensuremath{\times} map depth / 45 + weighted Act I--III boss progress (5, 10, 15) + Act IV approach (1 + 1 + 3) + 15 \ensuremath{\times} Heart progress + 10 \ensuremath{\times} Heart victory; boss progress = 0.8 \ensuremath{\times} net phase damage + 0.2 \ensuremath{\times} native defeat; Heart victory = 100

\end{promptbox}

\begin{promptbox}{2. Gameplay handbook}
The character, ascension level, seed and goal are the ones in this run's public task description. In combat you have energy each turn; cards usually cost energy, attacks deal damage and block absorbs it, and most block is cleared at the start of your next turn. Cards left in hand usually go to the discard pile at the end of the turn. When the draw pile runs out the discard pile is normally reshuffled, and exhausted cards go to the exhaust area instead of the ordinary discard.

Read the enemies' intents above their heads, the status icons, and your own health, block and energy before deciding the order in which to play cards. Strength, vulnerable, weak, frail, relics and card text all change effects, and the numbers on the screenshot and the native resolution are what count. If the request carries observation.state.game (\texttt{gui\_\allowbreak{}harness}), it is the public information the player can see on screen or open up to see: health, block, energy and gold, your own and the enemies' statuses, enemy intents, the hand numbered by card and the living enemies numbered by target (the numbering \texttt{play\_\allowbreak{}card} uses), potions by slot, and clickable options by option number (the numbering \texttt{choose\_\allowbreak{}option} uses), together with map node coordinates, relics, the permanent deck, and counts by name of the draw, discard and exhaust piles, the draw pile without its order. Where it disagrees with the screenshot, the latest screenshot and tool receipt win. Without observation.state.game (\texttt{pure\_\allowbreak{}gui}), the hand, the enemies, the piles, the relics and the potions all have to be read from the screen. You can hover to read the native description of a card, relic, potion or enemy status; clicking the draw pile at the bottom left, the discard pile at the bottom right or the deck button in the top bar shows the list of cards, and escape or the back button closes it. The permanent deck is not the current hand, and the draw-pile view does not reveal the draw order.

Playing cards by hand: drag a visible card onto an enemy for attacks and cards that need a target, or to the play area slightly above the centre of the screen for skills and powers, dragging for 200 to 400 ms before releasing; a card you cannot afford will not drag out. The hand rearranges after a card is played, so locate the next one from a new screenshot. Click End Turn at the bottom right to end the turn; ending the turn lets the enemies act and is not a free wait.

If \texttt{play\_\allowbreak{}card}, \texttt{end\_\allowbreak{}turn}, \texttt{choose\_\allowbreak{}option} or \texttt{use\_\allowbreak{}potion} are in this round's tool list: \texttt{play\_\allowbreak{}card}'s card is the position of the card in hand from left to right, 1 being leftmost, and target is the position of a living enemy on screen from left to right, omitted for cards that need no target. \texttt{choose\_\allowbreak{}option}'s option numbers the clickable options of the current screen in reading order, top to bottom and left to right within a row, covering event options, card rewards, combat rewards, card-selection grids, campfire buttons and shop items; map nodes are not options and are reached with click. \texttt{use\_\allowbreak{}potion}'s slot is the position of the potion in the top bar from left to right. The receipt gives the card name, target or option text actually used, so the numbering can be checked against it.

Outside combat you also choose the map route, the rewards, the shops and the campfires yourself. The map scrolls so the floors above can be inspected; a question mark is an event, the merchant icon is a shop, the fire is a campfire and the horned demon head is an elite. Skipping an unsuitable card reward can be worth it; resting at a campfire restores health and smithing upgrades a card. A new potion cannot be picked up when the potion bar is full.

Use wait to advance a little time while an animation is still running, instead of acting repeatedly from a stale screenshot. Confirm from a new screenshot at each step that the operation really took effect; a successful tool call does not mean the game accepted the input.

The above is native gameplay. The deck, the route and the way to win the fights of this run are not provided.

\end{promptbox}

\begin{promptbox}{3. Controls: Slay the Spire}
Game controls: Drag a visible hand card to the target or play area. Click menus, rewards, map and End Turn. Hover for native tooltips; scroll lists. Coordinates are full screenshot pixels.

\end{promptbox}

\subsection{Into the Breach}
\label{sec:prompt-into-the-breach}
\noindent\textbf{Task shown:} Acid Tank.

\par\nobreak
\begin{promptbox}{1. Task objective}
Complete the registered original battle through the visible interface. Native reset-turn is allowed; do not restart or abandon the mission.

Public task objective: Play one original battle from deployment. Protect the power grid, complete the displayed mission objectives, and preserve all three mechs. No mission restart or campaign continuation. Native undo movement and the single reset-turn allowance are permitted.

Public scoring: S = q \ensuremath{\times} (60 \ensuremath{\times} remaining pre-reward grid / initial grid + 30 \ensuremath{\times} task objective fraction + 10 \ensuremath{\times} surviving original mechs / 3). q is resolved enemy-turn coverage (native player turn n has n-1 resolved rounds); early defeat never implies full coverage. Objective fractions use original targets, with continuous acid kills, kill/block counts, dam/boss HP and mountains where applicable. No general kill, movement, time, XP or currency bonuses. Final acknowledged state only; resets do not combine histories. Losing the whole power grid scores 0. Boss HP progress is measured from the boss's starting HP. Missing native evidence is unavailable.

\end{promptbox}

\begin{promptbox}{2. Gameplay handbook}
Into the Breach is a turn-based tactics game. Deploy the three mechs in the highlighted deployment area. During a player turn each mech normally moves once and uses a weapon or repairs once. Select the unit, select a destination or weapon, inspect the preview, and confirm using the native interface. Cancelling an uncommitted selection is allowed; native undo movement and the one reset-turn allowance remain available.

Enemy attack previews show the intended target before the enemy phase. Damage is only one option: pushing, blocking, terrain, smoke and freezing can change outcomes. Read the current mission's objectives; some enemies or facilities must survive. Losing all power ends the run. The evaluation ends after this single battle.

Use the listed physical tools to click, hover and press shortcuts. Thinking time is paused. Hovering for tooltips needs game time; a static observation alone does not advance an animation. No internal board, score or planner interface is available.

\end{promptbox}

\begin{promptbox}{3. Controls: Into the Breach}
Game controls: Click mechs, tiles, weapons and attack targets. Right click cancels targeting. Hover for native tooltips. space ends a turn (confirmation may appear); r repairs. Handle confirmation through visible controls.

\end{promptbox}

\subsection{Kingdom Rush Frontiers}
\label{sec:prompt-kingdom-rush-frontiers}
\noindent\textbf{Task shown:} Campaign Level 10, Normal.

\par\nobreak
\begin{promptbox}{1. Task objective}
Defend the original stage using the visible tower, hero, spell and wave controls.

Public task objective: Defend this original Normal campaign level in ONE attempt. Use the native towers, Alric, reinforcements and meteors. No restart or paid consumables. Protect lives and defeat the original final wave and boss.

Public scoring: nonboss: 70 \ensuremath{\times} mean per-wave net HP fraction; boss: 50 \ensuremath{\times} mean per-wave net HP fraction + 20 \ensuremath{\times} boss phase fraction; native victory adds 20 and up to 10 for lives preserved

\end{promptbox}

\begin{promptbox}{2. Gameplay handbook}
This is the native tower-defence campaign. Choose tower types from the enemies on screen: archer towers and barracks deal physical damage, mage towers counter physical armour, and artillery suits crowds. Flying enemies need ranged anti-air, which artillery and barracks cannot provide. Native abilities, tower branch specialisations, enemy immunities and healing all work as usual.

Click the yellow marker on an empty tower site to open the build menu, then click a visible button to build; a rubble site has to be cleared for a fee first. Clicking an existing tower lets you upgrade it, choose a specialisation, buy an ability, sell it, or move a barracks rally point. The menu buttons sit in different places for different tower types, so look at the screenshot after opening a menu before clicking. Costs and refunds are the native ones.

Click the hero portrait at the bottom left and then a valid spot on the path to move the hero; click an ability icon and then a valid target to cast it. Reinforcements and the meteor have their native cooldowns. Clicking the incoming-wave flag sends the next wave early. Escape cancels the current selection or opens the pause menu, and the native pause menu stops the battle, so resume before continuing. Follow the attempt rules in the task description; on a single-attempt task, do not restart or go back to the campaign map.

An action advances the game by the duration its tool declares, and the game is paused while the model thinks. Use short windows to watch the enemies advance and the defence hold, and shorten them when things get dangerous.

The above is native rules. The tower layout and a fixed solution for this level are not provided.

\end{promptbox}

\begin{promptbox}{3. Controls: Kingdom Rush Frontiers}
Game controls: Click a tower site and its native menus to build/upgrade/sell. Select hero or spell then click a destination. Click wave icons to send waves. escape opens the pause menu or cancels selection.

\end{promptbox}

\subsection{Terraria}
\label{sec:prompt-terraria}
\noindent\textbf{Task shown:} Housing for the Guide and Merchant.

\par\nobreak
\begin{promptbox}{1. Task objective}
Complete the registered original Terraria task using the native world and menus.

Public task objective: Build two houses recognized by the game in the designated camp area, and assign the Guide and the Merchant to them respectively. Build rooms with enclosed structures, valid background walls, and the required furniture and light sources. The suggested score is 25 points for each valid house and another 25 for correctly assigning the specified NPC to that house, for a total of 100. A room that is damaged loses its corresponding validity points; points are not awarded for the number of wall blocks or pieces of furniture placed. Use the native GUI. Non-combat tasks allow natural Softcore respawn, with time accumulating; quitting and reloading are prohibited.

Public scoring: The suggested score is 25 points for each valid house and another 25 for correctly assigning the specified NPC to that house, for a total of 100. A room that is damaged loses its corresponding validity points; points are not awarded for the number of wall blocks or pieces of furniture placed.

\end{promptbox}

\begin{promptbox}{2. Gameplay handbook}
The goal, mode, equipment, hotbar and budgets are the ones in this task's description and on screen. The composite tasks cover housing, mining and crafting, life growth, exploration, fishing, NPC services, happiness, pylons, wiring, invasions and the Eye of Cthulhu. For non-combat tasks and invasions, native Softcore respawn applies and time keeps accumulating, while the Eye of Cthulhu and the standalone boss tasks are single-life and end at the first death. Quitting and reloading to merge progress is not allowed.

Basic controls: A and D move left and right, space jumps, with double jump or flight depending on your current equipment rather than an assumption of wings, S drops through platforms, E is the grappling hook, the number keys select the hotbar, and Escape opens and closes the inventory, crafting and housing screens. Left mouse uses the selected item for mining, attacking and placing, and right mouse interacts with NPCs, chests, switches and signs; H is the quick heal, on a cooldown, B quick buffs, M the map and Tab the map style. Shift and Ctrl are the native smart-cursor functions. Crafting requires standing near the necessary station and selecting from the crafting list in the inventory screen, and shops and NPC dialogue also go through the native interface.

In combat, watch health, ammunition and buff icons and confirm the item was really used; a successful tool call does not mean the item took effect. Bosses have native phases and biome and day-night restrictions. On a standalone boss task the hotbar is usually 1 the main weapon, 2 the summon, 3 healing potions and 4 to 6 buff potions; Skeletron requires right-clicking the Old Man at the dungeon entrance and choosing Curse.

A house needs an enclosed space, background wall, light source, table, chair and door, and NPC move-in and happiness follow native rules. After each operation, check the new screenshot for changes in your position, your inventory and the task screens.

Common interface operations: with the inventory open, the inventory slots are at the top left of the screen and the crafting list at the bottom left; press Escape again to close the inventory, which has to be closed before you can move and use the hotbar normally. Put a consumable such as a life crystal or a potion into the hotbar first, select it with the number key, and then left-click on the game screen to use it; double-clicking it in an inventory slot or dragging it onto the character does not use it. With the inventory open, a left click picks an item up and another left click puts it in the target slot. The housing screen is reached from the house icon on the right once the inventory is open: click the NPC portrait first, then inside the room to assign it. When fishing, the bobber bobs up and down once it lands, and a bite makes it sink clearly or jerk, at which point you left-click immediately to reel in; there is no extra prompt symbol.

The above is native rules. The route, the coordinates and a fixed solution for this task are not provided.

\end{promptbox}

\begin{promptbox}{3. Controls: Terraria}
Game controls: a/d move; space jumps/flies; s drops; e grapples; digits select hotbar; h heals; b buffs; r mounts; escape opens inventory; m/tab control map. shift selects contextual tool; ctrl toggles smart cursor. Left mouse uses the item; right mouse interacts. \texttt{hold\_\allowbreak{}mouse} can aim and use an item while moving. \texttt{type\_\allowbreak{}text} types into the currently focused native field; it never focuses or submits for you.

\end{promptbox}

\subsection{Overcooked!~2}
\label{sec:prompt-overcooked2}
\noindent\textbf{Task shown:} Campaign Kitchen 1-3.

\par\nobreak
\begin{promptbox}{1. Task objective}
Prepare and deliver visible orders in one original round, switching between the two chefs. No restart.

Public task objective: Play this original kitchen in single-player campaign mode. Switch between both chefs, read visible orders, prepare and deliver correct meals, and maximize net score before the native round ends. No restart. Inference time is paused.

Public scoring: Native net score = base meal points + native tips - expired-order deductions. Clamp negative totals to zero; continuously interpolate knots (0,0), (one-star,30), (two-star,60), (three-star,90), (four-star reference,100); cap at 100. Use the final acknowledged state of one attempt, never the peak. If the active wall budget ends the run before the round ends or the simulation cap is used, multiply by played simulation frames / simulation cap. No separate survival, chopping, movement, completion or tip bonus. Four-star is a native reference target; the run uses normal campaign rules, not NG+.

\end{promptbox}

\begin{promptbox}{2. Gameplay handbook}
You control both chefs in the original single-player campaign. Only one chef moves under direct control at a time; switching is an ordinary game action. Read the order tickets and preparation icons on screen. Ingredient boxes supply ingredients, cutting boards prepare them, and pans, pots, mixers, steamers or ovens apply the kitchen's original cooking processes. Some recipes need assembly before cooking; others need components cooked separately. Plates, dishes and cooking containers must be managed with the visible original controls. Overcooking can cause fire. Throws are contextual and do not deliver an order by themselves.

\textbf{Basic play:}

- Orders: tickets at the top left show the dish and its ingredient icons; the bar under each ticket is its remaining time. An order that runs out deducts points. Serving orders in ticket order and quickly earns tips.

- Moving: a chef walks about 5.5 world units per second, roughly one counter tile per 200 ms. A very short tap mostly turns the chef. Walking into a counter stops the chef, so a walk can safely overshoot toward a counter. Alt dashes a short burst forward.

- Interacting: space and ctrl act on the counter tile directly in front of the selected chef, so walk toward a counter until stopped and face it before acting. space picks up or puts down one item; with an item in hand, space on a pot, pan, plate or serving hatch adds the item to it.

- Working: tap ctrl once at a cutting board or sink; the chef keeps chopping or washing while standing there and stops on moving away. A progress bar shows the work.

- Cooking: put the prepared ingredient into the right pot, pan or oven; it cooks on its own. Take it out with a plate (or put it on a plate) before it burns. A burning station is put out with the fire extinguisher (pick it up, hold ctrl toward the fire).

- Serving: carry a plated, finished dish to the serving hatch (the counter with the arrow or conveyor) and press space facing it. Only a dish matching a ticket scores. In kitchens with a sink, used plates come back dirty at the return point and must be washed before reuse.

- Throwing: ctrl while holding an ingredient (not at a work station) throws it forward; the other chef or a pot or counter can catch it. Plates, cooked dishes, pots and pans cannot be thrown; carry them.

- Moving kitchens: some kitchens have rafts, trucks or platforms that drift apart and rejoin, or floors that move. A gap closed now may open later; if parts are separated, wait or work elsewhere until they reconnect.

Use physical input windows to approach and face counters, pick up/drop items, work, switch chefs and deliver at the serving hatch. \texttt{key\_\allowbreak{}sequence} can chain several such steps into one action when you are confident of the path; it runs open-loop with only a final screenshot. Pressing pickup without releasing it is not a sequence of separate presses. The selected chef's facing and carried item affect the action. Look at the next screenshot to verify what happened.

Only actual original net score earns benchmark points: meal points plus tips minus expired-order deductions. Wrong meals, needless chopping, movement, surviving the timer and restarting earn no independent bonus. One original round is played with no restart. Normal campaign timer rules apply; some kitchens start their timer only after an initial delivery. The total simulation cap is the original round duration plus 60 seconds, including any preparation before the timer starts. Model thinking time is paused. The final acknowledged score counts, including deductions; an earlier peak is not kept. If the active wall budget runs out before the round ends, the score is multiplied by the fraction of the simulation cap actually played.

\end{promptbox}

\begin{promptbox}{3. Controls: Overcooked!~2}
Game controls: WASD moves; space picks up/drops; ctrl chops, washes or throws according to native context; alt dashes; shift switches chefs. Use \texttt{hold\_\allowbreak{}keys} for sustained work or movement with dash. \texttt{key\_\allowbreak{}sequence} chains several steps in one action, e.g. walk to a counter, tap space to pick up, walk back, tap space to drop: \texttt{\{"segments":[\{"keys":["a"],\allowbreak{}"duration\_\allowbreak{}ms":600\},\allowbreak{}\{"keys":["space"],\allowbreak{}"duration\_\allowbreak{}ms":50\},\allowbreak{}\{"keys":[],\allowbreak{}"duration\_\allowbreak{}ms":50\},\allowbreak{}\{"keys":["d"],\allowbreak{}"duration\_\allowbreak{}ms":600\},\allowbreak{}\{"keys":["space"],\allowbreak{}"duration\_\allowbreak{}ms":50\}]\}}. Separate repeated taps of the same key with a [] segment. Inspect the next screenshot to check the result.

\end{promptbox}

\subsection{osu!mania}
\label{sec:prompt-osu}
\noindent\textbf{Task shown:} Clover [Hyper], 7K.

\par\nobreak
\begin{promptbox}{1. Task objective}
Play the original 7-key chart at native speed using only visible notes. Judge chords and hold tails yourself.

Public task objective: Play the untouched original Kommisar - Clover (pwhk) [Hyper] at native speed without mods. Score is original osu! TotalScore; no benchmark accuracy, stability or completion bonus.

Public scoring: Score = original osu! TotalScore at the final acknowledged native state. Preserve native judgement/combo/scoring rules; no benchmark accuracy or stability weights. Native successful finish is reported separately; no extra completion points.

\end{promptbox}

\begin{promptbox}{2. Gameplay handbook}
The seven lanes from left to right are s, d, f, space, j, k and l. Notes fall down the lanes and the matching key is pressed as they reach the judgement line; notes that arrive together are a chord and must be pressed together. A long note is pressed as its head reaches the line, held, and released as its tail passes the line. A short note needs a fresh press, and consecutive notes in the same lane must be released in between. Early, late and missed presses are scored down by the native judgement.

Only the current screenshot is available each round. Work out when each note reaches the line from its distance to the judgement line and the public game clock, then schedule the keys for the next short stretch of time. The chart is paused while the model thinks and while the network is waiting, so inference time does not have to be compensated for. Choose a window short enough to look again before notes you have not seen clearly reach the line; too long a window misses the notes behind them.

When keys are kept held, the first segment of the next round must still contain them or they are released early. Only hits over the whole chart count toward progress, and accuracy on the first few notes cannot make up for missing the later ones.

The above is native controls. The note timings of this chart are not provided.

\end{promptbox}

\begin{promptbox}{3. Controls: osu!mania}
Game controls: Seven lanes left to right: s d f space j k l. \texttt{key\_\allowbreak{}sequence} lists full held-key sets and durations in order; [] releases. Use multiple keys for chords. \texttt{keep\_\allowbreak{}held=true} preserves the last set across the screenshot; include those keys in the next first segment to continue a long note without retriggering. The current screenshot is already returned after every action; wait/\texttt{release\_\allowbreak{}all} release held keys. Same-lane repeated notes need a release interval. escape uses the original pause menu or skips the visible outro prompt.

\end{promptbox}

\subsection{art of rally}
\label{sec:prompt-art-of-rally}
\noindent\textbf{Task shown:} Lassila, Afternoon.

\par\nobreak
\begin{promptbox}{1. Task objective}
Drive the original car through the registered stage. No restart or camera changes.

Public task objective: Drive the original Finland lassila forward stage with the 1960s Car\_\allowbreak{}Mini, Afternoon. Standing start, native damage and recovery penalties, no stage restart. Simulation budget: 270 seconds.

Public scoring: Score = effective forward route distance in meters / charged seconds. Distance = best valid route fraction \ensuremath{\times} the measured native route length (start projection to finish), not the rounded catalog km. A valid finish is charged its native stage time (driving time + native penalties; the native clock already includes penalties, count it once). A run without a valid finish (terminal damage or simulation budget exhausted) is charged max(native penalized time, simulation budget), so crashing or stopping early never raises the score. Valid finish closes progress to 1. Untouched zero-distance entry scores 0; positive distance with zero native time is unavailable. Score unit: m/s, higher is better; no fixed score cap.

\end{promptbox}

\begin{promptbox}{2. Gameplay handbook}
The goal is to finish the current stage in the correct direction. Damage, out-of-bounds recovery and penalties are the native ones, and driving fast without finishing earns no finish credit.

The camera rotates with the car, so the top of the screen is not necessarily the direction of travel. Identify the front of the car, its bonnet and windscreen, and its rear first, then judge where the road goes and how the car has moved from the current screenshot together with the written records of the last few rounds; the car staying in the centre of the screen does not mean it has not moved. Speed can only be read from the native dial on screen. An out-of-bounds recovery may black the screen out and add a penalty, and not every black screen is a fault.

up accelerates, down brakes and reverses, left and right steer relative to the car body, and space is the handbrake. A held input lasts the whole duration; the throttle is not a target speed, so a long acceleration keeps gaining speed, and the steering does not self-centre. Lift off and brake before a corner, steer in gradually, and straighten up and get back on the throttle once you are aligned on the way out. Do not use the handbrake in ordinary corners, where it tends to swing the tail out. While moving forward the brake slows the car down, and continuing to hold it near a standstill engages the native reverse gear.

When the heading is unclear, close to an obstacle or sliding, probe in small steps with short durations and lengthen them once the response is confirmed; only a straight that can be seen clearly is worth a long window.

A stage may use hay bales, cones and the like in the middle of the road to slow you down and force a detour, so the centre of the road cannot be assumed to be clear. Find the gap to one side of an obstacle, slow down in advance, and confirm from the next screenshot whether you got past; hay bales are not decoration to drive through. Holding the throttle against an obstacle usually does nothing; lift off and reverse to make room to steer. If the same action has no effect for two rounds, check the car's heading, the gear and the obstacles again.

This handbook does not provide the obstacle locations or a fixed route for this stage.

\end{promptbox}

\begin{promptbox}{3. Controls: art of rally}
Game controls: up accelerates, down brakes/reverses, left/right steer, space is handbrake. Combine throttle and steering in \texttt{hold\_\allowbreak{}keys}. Keys release after the requested hold and one confirmation frame.

\end{promptbox}

\end{multicols}

\end{document}